\documentclass[11pt]{article}
\usepackage[letterpaper,margin=1.03in]{geometry}
\usepackage{amsmath,amssymb,amsthm,mathtools,booktabs,microtype,needspace}
\usepackage{tikz,pgfplots}
\usetikzlibrary{arrows.meta,calc}
\pgfplotsset{compat=1.17}
\usepackage{hyperref}
\usepackage{calc}
\definecolor{inkblue}{HTML}{234E70}
\definecolor{tealcurve}{HTML}{007D76}
\definecolor{rustcurve}{HTML}{A84B2F}
\definecolor{cfInk}{HTML}{263F51}
\definecolor{cfTeal}{HTML}{116F73}
\definecolor{cfBlue}{HTML}{3F5F94}
\definecolor{cfCopper}{HTML}{A84F33}
\definecolor{cfPlum}{HTML}{79577E}
\definecolor{cfGrid}{HTML}{9FBDBF}
\definecolor{cfPlane}{HTML}{F5EDDD}
\definecolor{cfPaper}{HTML}{F1F7F6}
\tikzset{
  cf picture/.style={font=\small,text=cfInk,line cap=round,line join=round,
    >={Latex[length=1.8mm,width=1.35mm]}},
  cf heading/.style={font=\sffamily\small\bfseries,text=cfInk,inner sep=1pt},
  cf label/.style={font=\small,inner sep=1.1pt},
  cf fine/.style={draw=cfGrid,line width=.32pt},
  cf ray x/.style={draw=cfTeal,line width=1.08pt},
  cf ray y/.style={draw=cfBlue,line width=1.08pt},
  cf side/.style={draw=cfCopper,line width=1.5pt},
  cf arrow/.style={draw=cfInk,-{Latex[length=1.8mm,width=1.3mm]},line width=.65pt},
  cf xpoint/.style={circle,fill=cfTeal,draw=white,line width=.45pt,
    inner sep=0pt,minimum size=4.7pt},
  cf ypoint/.style={rectangle,fill=cfBlue,draw=white,line width=.45pt,
    inner sep=0pt,minimum size=4.4pt},
  cf origin/.style={circle,fill=cfInk,draw=white,line width=.4pt,
    inner sep=0pt,minimum size=3.7pt}
}
\newcommand{\CFDrawDisk}[1]{%
  \path[fill=cfPaper] (0,0) circle[radius=1];
  \draw[cf fine,dash pattern=on .9pt off 1.65pt]
    (0,0) circle[radius={tanh((#1)/2)}];
  \draw[cfInk!65,line width=.7pt] (0,0) circle[radius=1];
}
\newcommand{\CFDrawHinge}[4]{%
  \pgfmathsetmacro{\cfHalf}{(#4)/2}
  \pgfmathsetmacro{\cfRadX}{tanh((#1)*(#2)/2)}
  \pgfmathsetmacro{\cfRadY}{tanh((#1)*(#3)/2)}
  \pgfmathsetmacro{\cfSuppX}{(1+\cfRadX*\cfRadX)/(2*\cfRadX)}
  \pgfmathsetmacro{\cfSuppY}{(1+\cfRadY*\cfRadY)/(2*\cfRadY)}
  \pgfmathsetmacro{\cfCenterX}{(\cfSuppX+\cfSuppY)/(2*cos(\cfHalf))}
  \pgfmathsetmacro{\cfCenterY}{(\cfSuppX-\cfSuppY)/(2*sin(\cfHalf))}
  \pgfmathsetmacro{\cfArcRadius}{sqrt(\cfCenterX^2+\cfCenterY^2-1)}
  \pgfmathsetmacro{\cfStart}{atan2(\cfRadX*sin(\cfHalf)-\cfCenterY,
                                    \cfRadX*cos(\cfHalf)-\cfCenterX)}
  \pgfmathsetmacro{\cfStop}{atan2(-\cfRadY*sin(\cfHalf)-\cfCenterY,
                                   \cfRadY*cos(\cfHalf)-\cfCenterX)}
  \pgfmathsetmacro{\cfSweep}{Mod(\cfStop-\cfStart+540,360)-180}
  \coordinate (cfO) at (0,0);
  \coordinate (cfX) at (\cfHalf:\cfRadX);
  \coordinate (cfY) at (-\cfHalf:\cfRadY);
  \path[fill=cfCopper!7] (cfO)--(cfX)
    arc[start angle=\cfStart,delta angle=\cfSweep,radius=\cfArcRadius]--cycle;
  \draw[cf ray x] (cfO)--(cfX);
  \draw[cf ray y] (cfO)--(cfY);
  \draw[cf side] (cfX)
    arc[start angle=\cfStart,delta angle=\cfSweep,radius=\cfArcRadius];
  \node[cf origin] at (cfO) {};
  \node[cf xpoint] at (cfX) {};
  \node[cf ypoint] at (cfY) {};
}

\hypersetup{colorlinks=true,linkcolor=inkblue,citecolor=inkblue,urlcolor=inkblue,
  pdftitle={How Pairwise Feature Geometry Drives Curvature in Hyperbolic Neural Networks},pdfauthor={Nico Alvarado}}
\newtheorem{theorem}{Theorem}[section]
\newtheorem{proposition}[theorem]{Proposition}
\newtheorem{example}[theorem]{Example}
\newtheorem{lemma}[theorem]{Lemma}
\newtheorem{corollary}[theorem]{Corollary}
\theoremstyle{definition}
\newtheorem{definition}[theorem]{Definition}
\newcommand{\R}{\mathbb R}
\newcommand{\HH}{\mathbb H}

\newcommand{\asinh}{\operatorname{arsinh}}
\newcommand{\E}{\mathcal E}
\newcommand{\T}{\mathcal T}
\newcommand{\clip}{\operatorname{clip}}
\newcommand{\norm}[1]{\lVert#1\rVert}
\newcommand{\abs}[1]{\lvert#1\rvert}
\newcommand{\ee}{\mathrm e}
\pgfplotsset{curves/.style={axis lines=left,tick align=outside,
    tick label style={font=\scriptsize},label style={font=\small},
    legend style={font=\scriptsize,draw=none,fill=white,inner sep=1pt},
    grid=major,grid style={gray!16},line join=round,scaled ticks=false}}
\allowdisplaybreaks[2]
\title{\bfseries How Pairwise Feature Geometry Drives Curvature in Hyperbolic Neural Networks}
\author{Nico Alvarado}
\date{}
\begin{document}
\maketitle
\begin{abstract}
    We study hyperbolic neural layers that adjust the log curvature magnitude in response to a pair of hidden features. The feedback compares a target $\tau$ with their geodesic distance divided by the sum of their distances from a fixed basepoint. For mean feature radius $\rho_n$ and angle $\theta_n>0$, the relevant radial scale is $\rho_n/[1-\log\sin(\theta_n/2)]$. If this scale has finite exponential
    rate $\Lambda$ and the normalized tangent distance has time average
    $\bar q$, we prove that the curvature radius has exponential rate
    $\Lambda$ clipped to $[\eta(\bar q-\tau),\eta(1-\tau)]$ along that
    trajectory, for any feedback gain $\eta>0$. A coordinatewise power activation sends a finite family of tangent features to the same limit.
    At the critical power, the observed pair merges while other pairs can remain a positive geodesic distance apart. Identifying features at zero
    limiting distance yields an ultrametric. In a two edge model where the observation also controls a layer weight, unequal gains yield exponential growth or decay of curvature magnitude under strict alternation and a power law when successive run lengths double. 
\end{abstract}

\section{Introduction}
A hyperbolic neural layer assigns both a direction and a distance from a reference point to each feature. Two features at the same radius can move closer in direction while retaining a substantial geodesic separation if the curvature becomes sufficiently negative. This raises two important questions. When the network adjusts curvature to maintain a prescribed separation? and, how much angular alignment or radial growth can the adjustment absorb over many layers?

The fixed basepoint construction in \cite{alvarado-burgos} gives a useful starting point. Its layers lift a Euclidean transformation through the exponential and logarithm maps. If each layer is given its own curvature and consecutive charts identify tangent vectors in the same length units, the intervening maps cancel exactly. Thus a sequence of curvatures can coexist with a hidden tangent trajectory that is independent of every curvature in the sequence. To obtain a dynamical equation with geometric content, we let the next curvature depend on a quantity that the current metric actually changes.

Our choice is the geodesic distance between two hidden features divided by the sum of their distances from the basepoint. The denominator is the length of a path joining the features through the basepoint. The ratio measures how much shorter the geodesic is than this path. It has no units, uses data already present in the layer, and can be evaluated on two tokens, two graph vertices, or two designated channels. We use the same ordered pair through depth when possible. The theory also allows the layer to choose the pair at each step.

The main result identifies the long run rate of curvature from two statistics of the observed feature path. The first is how fast its mean radius grows relative to the angular scale at which the two rays separate. The second is the mean Euclidean separation of the two tangent vectors after the same normalization. Together they determine a bounded interval of rates that curvature can compensate. Beyond either endpoint, the curvature update attains its limiting average speed. At the endpoints the exponential rate alone can conceal different behavior, for a simple homogeneous network, the dimensionless radius is of order $n^{-1/2}$ at one end and $n$ at the other.

A consequence is visible even when the feature magnitudes stay bounded. Apply a power activation repeatedly to $(1,0)$ and $(1,t)$, where $0<t<1$. Their first coordinates agree at every depth and their second coordinates converge to zero. Nevertheless, the network can send its curvature to $-\infty$ exponentially. We compute the exponent in terms of the activation and the gain. A second example makes the coupling reciprocal by letting the observed distance modulate a shared weight. The comparison of two gains then decides whether the dynamics select a finite curvature or admit initial conditions that lead to opposite curvature limits.

\section*{Related work}

\paragraph{Hierarchy and hyperbolic distance.}

After a suitable rescaling, a finite weighted tree admits an embedding
in the hyperbolic plane with arbitrarily small multiplicative distortion
\cite{sarkar-tree}. In learned Poincar\'e embeddings, the same geometry
can represent hierarchical relations in few dimensions \cite{nickel-poincare}. In tree constructions, increasing the radial spacing reduces distortion at the cost of additional coordinate precision \cite{sala-tradeoffs}. A converse use of the geometry appears in hyperbolic hierarchical clustering, where a continuous analogue of the lowest common ancestor allows a dendrogram to be decoded from leaf embeddings \cite{chami-hyphc}. In our power layer example, all tangent features approach the same vector. The hierarchy arises because the curvature update preserves some of their geodesic separations and sends others to zero.

\paragraph{What composes across layers.}

Gyrovector operations give hyperbolic versions of feedforward and
recurrent layers \cite{ganea}, and constructions in the Poincar\'e ball
also yield fully connected and convolutional layers \cite{shimizu-hnnpp}.
When consecutive layers use the same tangent chart, the logarithm at the
start of one layer can undo the exponential at the end of the preceding
layer \cite{liu,survey}. Lorentz-model architectures can also include
boosts, which a linear map in the tangent space at the origin cannot
express on its own \cite{fully}. Our starting point is the fixed basepoint
layer given in \cite[Definitions~2.3 and~2.7]{alvarado-burgos}, whose analysis gives conditions for stability of iterates and convergence of averages on a fixed geometry. We keep the common tangent frame so that physical lengths can be compared across layers. The distance measured after lifting the features then determines the curvature of the next layer.

\paragraph{Learning, estimating, and updating curvature.}

Curvature can be learned separately for the factors of a product embedding \cite{gu}, for graph convolution in spaces of constant curvature \cite{bachmann}, or for individual relations in a knowledge graph \cite{chami-relations}. Layerwise curvature in HGCN also exposes a scale ambiguity. In exact arithmetic, rescaling the embeddings and adjusting the Fermi--Dirac decoder can preserve the reconstructed graph across curvatures \cite[Theorem~4.1]{chami}. Under a specified latent-distance network model, distances estimated from connections between cliques can identify the latent manifold type, dimension, and curvature \cite{lubold-geometry}. Our observable has its own exact scaling symmetry. Multiplying every tangent length by $b>0$ and dividing $\kappa$ by $b^2$ preserves the normalized distance. An absolute curvature magnitude acquires meaning once the tangent length unit is fixed.

Several methods already make curvature depend on data. A few-shot task
can supply the features from which a curvature generator constructs its
embedding space \cite{gao-curvature}. In ACE-HGNN, two reinforcement-learning agents select curvature and learn node representations for a downstream graph task \cite{fu}. Temporal models can vary even the sign of curvature with graph time \cite{sun} or update it from interaction statistics and remap the current embeddings \cite{nesmaoui}. A PAC-Bayesian generalization bound also motivates a bilevel procedure that selects curvature to reduce the sharpness of the training loss \cite{fan-curvature}. The closest precedent for our update is the distortion controller of Chen and colleagues, which uses embedding distortion to regulate curvature during training \cite{chen-feedback}. Our update takes place between consecutive layers of a single forward pass. Each layer measures the geodesic distance of a selected pair relative to the length of the path through the basepoint. Accumulating the error in this ratio produces the curvature trajectory whose drift we analyze.

\paragraph{Feedback and switching.}

Adding a multiple of the current separation error to log curvature is an
instance of integral feedback \cite{astrom}. The hyperbolic cosine rule
\cite{ratcliffe} supplies the response to that update, including the
logarithmic dependence on small angles familiar from hyperbolic network
geometry \cite{krioukov}. A uniform estimate as the angle vanishes lets
us compare the recursion with reflected partial sums of the kind used in
waiting-time theory \cite{lindley}. Two further connections arise when
the observed edge changes. Contraction of iterated random maps provides
a route to a stationary shape \cite{diaconis-iterated}, and average
dwell-time bounds relate the number of switches to stability in switched
systems \cite{hespanha-dwell}. Under the gain conditions of Theorem~\ref{thm:six-switch-count}, the two edge shape remains bounded.
With unequal gains, the change in log curvature, multiplied by the sign
of the gain difference, lies between two positive multiples of the
switch count up to additive constants.

\section{A network with a curvature state}\label{sec:network}

\paragraph{Hyperbolic geometry.}

Let $M_\kappa=\HH^d_{-\kappa}$ be real hyperbolic space of sectional curvature $-\kappa$, with $d\ge2$, $\kappa>0$, and $c=\sqrt{\kappa}$. Write $X=(X_0,\mathbf X)$ and $\langle X,Z\rangle_L=-X_0Z_0+\mathbf X\cdot\mathbf Z$. We define the hyperboloid model as,  $$M_\kappa=\{X:\langle X,X\rangle_L=-1/\kappa,\ X_0>0\},$$ where $\cosh\!\big(c\,d_\kappa(X,Z)\big)=-\kappa\langle X,Z\rangle_L .$

The tangent space at $X$ is its Lorentz orthogonal complement, on
which the Lorentz form is positive definite. Fix a basepoint $o_\kappa$
and an orthonormal frame $I_\kappa:\R^d\to T_{o_\kappa}M_\kappa$.
The normal chart $\E_\kappa=\exp_{o_\kappa}\circ I_\kappa$ is a global diffeomorphism, with inverse $\E_\kappa^{-1}=I_\kappa^{-1}\circ\log_{o_\kappa}$ \cite{ratcliffe}. At the vertex $o_\kappa=(1/c,\mathbf0)$, take
$I_\kappa u=(0,u)$. For $r=\norm{u}$ the chart and its inverse are $$\E_\kappa(u)=\frac1c\left(\cosh(cr),\sinh(cr)\frac{u}{r}\right),\qquad\E_\kappa^{-1}(X)=\frac{\operatorname{arsinh}(c\norm{\mathbf X})}{c}\frac{\mathbf X}{\norm{\mathbf X}},$$ with their continuous values at $u=0$ and $X=o_\kappa$. In particular $d_\kappa(o_\kappa,\E_\kappa u)=r$.

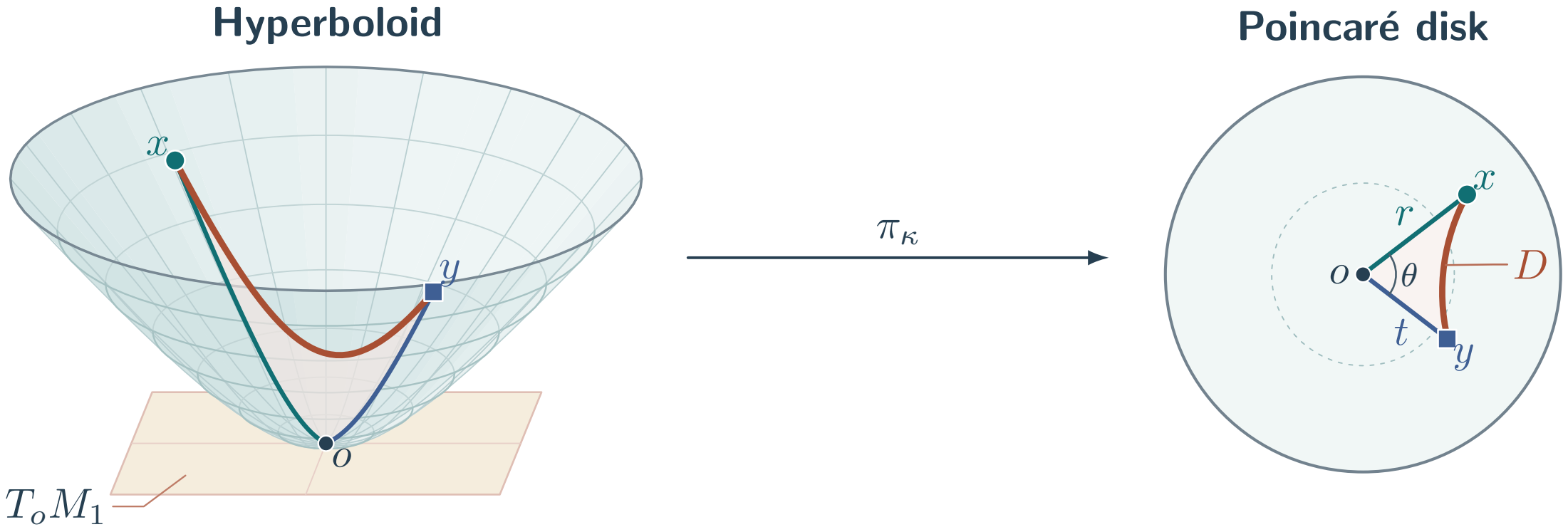
\begin{figure}[htbp]
\centering
\resizebox{.99\linewidth}{!}{%
\begin{tikzpicture}[cf picture]
  \path[use as bounding box] (0,-.28) rectangle (14.65,4.25);
  \node[cf heading] at (3.15,4.02) {Hyperboloid};
  \node[cf heading] at (11.85,4.02) {Poincar\'e disk};
  \begin{scope}[shift={(3.14,.51)},declare function={
      cfhx(\a,\p)=.93*sinh(\a)*cos(\p);
      cfhy(\a,\p)=1.10*(cosh(\a)-1)+.33*sinh(\a)*sin(\p);}]
    \path[fill=cfPlane,draw=cfCopper!37,line width=.45pt]
      (-1.81,-.43)--(1.46,-.43)--(1.81,.43)--(-1.46,.43)--cycle;
    \draw[cfCopper!27,line width=.32pt] (-1.63,0)--(1.63,0)
       (-.17,-.43)--(.17,.43);
    \foreach \az in {0,12,...,348}{
      \pgfmathtruncatemacro{\tone}{7+13*(1+cos(\az-215))/2}
      \path[fill=cfTeal!\tone!white]
        plot[domain=0:1.77,samples=12,variable=\a]
          ({cfhx(\a,\az)},{cfhy(\a,\az)})
        -- plot[domain=1.77:0,samples=12,variable=\a]
          ({cfhx(\a,\az+12)},{cfhy(\a,\az+12)}) --cycle;
    }
    \foreach \az in {0,18,...,342}{
      \draw[cfGrid!74,line width=.30pt]
       plot[domain=0:1.77,samples=17,variable=\a]
          ({cfhx(\a,\az)},{cfhy(\a,\az)});
    }
    \foreach \r in {.42,.72,.99,1.23,1.44,1.62,1.77}{
      \draw[cfGrid!65,line width=.32pt]
        plot[domain=0:180,samples=40,variable=\p]
          ({cfhx(\r,\p)},{cfhy(\r,\p)});
      \draw[cfGrid!93,line width=.41pt]
        plot[domain=180:360,samples=40,variable=\p]
          ({cfhx(\r,\p)},{cfhy(\r,\p)});
    }
    \draw[cfInk!62,line width=.6pt]
       plot[domain=0:360,samples=85,variable=\p]
          ({cfhx(1.77,\p)},{cfhy(1.77,\p)});
    \pgfmathsetmacro{\cfDX}{cosh(1.6)*cosh(1.2)-sinh(1.6)*sinh(1.2)*cos(75)}
    \pgfmathsetmacro{\cfD}{ln(\cfDX+sqrt(\cfDX^2-1))}
    \pgfmathsetmacro{\cfXX}{sinh(1.6)*cos(125)}
    \pgfmathsetmacro{\cfXY}{sinh(1.6)*sin(125)}
    \pgfmathsetmacro{\cfYX}{sinh(1.2)*cos(50)}
    \pgfmathsetmacro{\cfYY}{sinh(1.2)*sin(50)}
    \begin{scope}[declare function={
      cfwa(\t)=sinh((1-\t)*\cfD)/sinh(\cfD);
      cfwb(\t)=sinh(\t*\cfD)/sinh(\cfD);
      cfgx(\t)=.93*(cfwa(\t)*\cfXX+cfwb(\t)*\cfYX);
      cfgy(\t)=1.10*(cfwa(\t)*cosh(1.6)+cfwb(\t)*cosh(1.2)-1)
                           +.33*(cfwa(\t)*\cfXY+cfwb(\t)*\cfYY);}]
      \path[fill=cfCopper!14,fill opacity=.69]
        plot[domain=0:1.6,samples=27,variable=\a]
          ({cfhx(\a,125)},{cfhy(\a,125)})
        -- plot[domain=0:1,samples=30,variable=\t]
          ({cfgx(\t)},{cfgy(\t)})
        -- plot[domain=1.2:0,samples=23,variable=\a]
          ({cfhx(\a,50)},{cfhy(\a,50)}) --cycle;
      \draw[cf ray x] plot[domain=0:1.6,samples=30,variable=\a]
        ({cfhx(\a,125)},{cfhy(\a,125)});
      \draw[cf ray y] plot[domain=0:1.2,samples=26,variable=\a]
        ({cfhx(\a,50)},{cfhy(\a,50)});
      \draw[cf side] plot[domain=0:1,samples=37,variable=\t]
        ({cfgx(\t)},{cfgy(\t)});
    \end{scope}
    \coordinate (HX) at ({cfhx(1.6,125)},{cfhy(1.6,125)});
    \coordinate (HY) at ({cfhx(1.2,50)},{cfhy(1.2,50)});
    \node[cf xpoint] at (HX) {};
    \node[cf ypoint] at (HY) {};
    \node[cf origin] at (0,0) {};
    \node[cf label,above left,text=cfTeal] at (HX) {$x$};
    \node[cf label,above right,text=cfBlue] at (HY) {$y$};
    \node[cf label,below right] at (0,0) {$o$};
    \draw[cfCopper!74,line width=.4pt] (-1.18,-.27)--(-1.53,-.53)--(-1.79,-.53);
    \node[cf label,anchor=east] at (-1.79,-.53) {$T_oM_1$};
  \end{scope}
  \draw[cf arrow] (6.18,2.07)--(9.72,2.07);
  \node[above,inner sep=3pt] at (7.95,2.07) {$\pi_\kappa$};
  \begin{scope}[shift={(11.85,1.93)},scale=1.66]
    \CFDrawDisk{1}
    \CFDrawHinge{1}{1.6}{1.2}{75}
    \draw[cfInk!84,line width=.45pt] (-37.5:.167)
      arc[start angle=-37.5,end angle=37.5,radius=.167];
    \node[cf label,font=\scriptsize] at (.235,0) {$\theta$};
    \node[cf label,left=2pt] at (cfO) {$o$};
    \node[cf label,above right,text=cfTeal] at (cfX) {$x$};
    \node[cf label,below right,text=cfBlue] at (cfY) {$y$};
    \node[cf label,above left,text=cfTeal] at ($(cfO)!.55!(cfX)$) {$r$};
    \node[cf label,below left,text=cfBlue] at ($(cfO)!.61!(cfY)$) {$t$};
    \coordinate (arcMiddle) at ({\cfCenterX+\cfArcRadius*cos(\cfStart+.5*\cfSweep)},
                                {\cfCenterY+\cfArcRadius*sin(\cfStart+.5*\cfSweep)});
    \draw[cfCopper!83,line width=.45pt] (arcMiddle)--(.66,.05)--(.73,.05);
    \node[cf label,anchor=west,text=cfCopper] at (.73,.05) {$D$};
  \end{scope}
\end{tikzpicture}%
}
\caption{One hyperbolic triangle in two models. The teal and blue
segments are radial geodesics. The red curve is the geodesic
joining their endpoints. The hyperboloid shows the tangent plane at
the vertex $o$. Its Poincar\'e image shows the angle there without
distortion.}
\label{fig:cf-geometry}
\end{figure}

For two nonzero vectors $u,v$, put $x=\E_\kappa u$, $y=\E_\kappa v$, $t=\norm{v}$, and $\theta=\angle(u,v)$. The vectors determine two radial sides of lengths $r,t$. The opposite side has length $D=d_\kappa(x,y)$, given by the cosine rule
\begin{equation}\label{eq:cf-hinge-law}
    \cosh(cD)=\cosh(cr)\cosh(ct)-\sinh(cr)\sinh(ct)\cos\theta .
\end{equation}
In normalized Poincar\'e ball coordinates the same point is
$\pi_\kappa(X)=c\mathbf X/(1+cX_0)$. Thus the disk around $x$ have radius $\tanh(cr/2)$. Diameters and circular arcs orthogonal to the
ideal boundary represent geodesics, and angles in this model are
Euclidean angles \cite{ratcliffe}. Figure~\ref{fig:cf-geometry} shows
the three sides entering \eqref{eq:cf-hinge-law}.

\paragraph{The fixed curvature layer.}

\begin{figure}[htbp]
\centering
\resizebox{.99\linewidth}{!}{%
\begin{tikzpicture}[cf picture]
  \path[use as bounding box] (0,-.18) rectangle (14.65,4.84);
  \node[cf heading] at (3.17,4.55) {Arithmetic in the tangent frame};
  \node[cf heading] at (11.83,4.55) {Features in the disk};
  \begin{scope}[shift={(2.71,1.76)},scale=1.45]
    \begin{scope}
      \clip (-1.41,-1.05) rectangle (1.86,1.76);
      \fill[cfPaper] (-1.41,-1.05) rectangle (1.86,1.76);
      \draw[cfGrid!65,line width=.32pt,step=.5] (-1.5,-1.1) grid (2,2);
    \end{scope}
    \draw[cfInk!50,->,line width=.45pt] (-1.4,0)--(1.84,0);
    \draw[cfInk!50,->,line width=.45pt] (0,-1.04)--(0,1.73);
    \coordinate (O) at (0,0);
    \coordinate (U) at (-1,1);
    \coordinate (W) at (.2,1.4);
    \coordinate (A) at (1.5,-.7);
    \coordinate (H) at (1.5,0);
    \coordinate (K) at (.9,1.2);
    \draw[cfBlue,line width=1pt,->] (O)--(U);
    \draw[cfInk!82,line width=.77pt,->] (O)--(W);
    \draw[cfInk!70,->,line width=.5pt] (135:.78)
      arc[start angle=135,end angle=81.87,radius=.78];
    \node[cf label,font=\scriptsize] at (110:.95) {$W$};
    \draw[cfCopper,line width=1.12pt,->] (W)--(A)
      node[pos=.64,left=2pt,cf label,text=cfCopper] {$\beta$};
    \draw[cfTeal,line width=1.25pt,->] (A)--(H);
    \node[cf label,text=cfTeal,anchor=west] at (1.54,-.36) {$\sigma$};
    \draw[cfPlum,line width=.95pt,dash pattern=on 3pt off 1.6pt,->]
      (H) arc[start angle=0,end angle=53.1301,radius=1.5];
    \node[cf label,text=cfPlum,anchor=west] at (1.37,.75) {$W^\top$};
    \node[cf ypoint] at (U) {};
    \node[circle,draw=cfBlue,fill=white,line width=.65pt,
      minimum size=3.5pt,inner sep=0pt] at (-.5,.5) {};
    \node[cf label,below left=1pt,font=\scriptsize,text=cfBlue]
      at (-.5,.5) {$\tfrac12 u$};
    \fill[cfInk] (W) circle[radius=1.03pt];
    \fill[cfCopper] (A) circle[radius=1.13pt];
    \node[cf xpoint] at (H) {};
    \node[cf ypoint,fill=cfPlum] at (K) {};
    \node[cf origin] at (O) {};
    \node[cf label,below left] at (O) {$0$};
    \node[cf label,above left,text=cfBlue] at (U) {$u$};
    \node[cf label,above left] at (W) {$Wu$};
    \node[cf label,below left,text=cfCopper] at (A) {$a$};
    \node[cf label,above left,text=cfTeal] at (H) {$h$};
    \node[cf label,above right,text=cfPlum] at (K) {$W^\top h$};
  \end{scope}
  \draw[cf arrow] (9.47,2.89)--(6.18,2.89);
  \node[cf label,above=3pt] at (7.83,2.89) {$\mathcal E_1^{-1}$};
  \draw[cf arrow] (6.18,1.81)--(9.47,1.81);
  \node[cf label,below=3pt] at (7.83,1.81) {$\mathcal E_1$};
  \begin{scope}[shift={(11.83,2.22)},scale=1.78]
    \CFDrawDisk{1}
    \coordinate (DX) at (135:{tanh(sqrt(2)/2)});
    \coordinate (DHalf) at (135:{tanh(sqrt(2)/4)});
    \coordinate (DH) at (0:{tanh(1.5/2)});
    \coordinate (DK) at (53.1301:{tanh(1.5/2)});
    \draw[cfBlue,line width=.9pt] (0,0)--(DX);
    \draw[cfTeal,line width=1.12pt] (0,0)--(DH);
    \draw[cfPlum,line width=1pt,dash pattern=on 3pt off 1.6pt] (0,0)--(DK);
    \node[cf origin] at (0,0) {};
    \node[cf ypoint] at (DX) {};
    \node[circle,draw=cfBlue,fill=white,line width=.65pt,
      minimum size=3.5pt,inner sep=0pt] at (DHalf) {};
    \node[cf label,below left=2pt,font=\scriptsize,text=cfBlue]
      at (DHalf) {$x_{1/2}$};
    \node[cf xpoint] at (DH) {};
    \node[cf ypoint,fill=cfPlum] at (DK) {};
    \node[cf label,below left] at (0,0) {$y$};
    \node[cf label,above left,text=cfBlue] at (DX) {$x$};
    \node[cf label,below,text=cfTeal] at (DH) {$\mathcal E_1 h$};
    \node[cf label,anchor=south,text=cfPlum,fill=cfPaper] at (.19,.60) {$\mathcal E_1(W^\top h)$};
  \end{scope}
\end{tikzpicture}%
}
\caption{A worked layer with $\sigma=\operatorname{ReLU}$. The teal endpoint is the lift of $h$. The open circles mark radial halving, $x_{1/2}=\tfrac12\otimes_y x$. The dashed purple arc applies the optional transpose, whose lift is the purple square.}
\label{fig:cf-fixed-layer}
\end{figure}
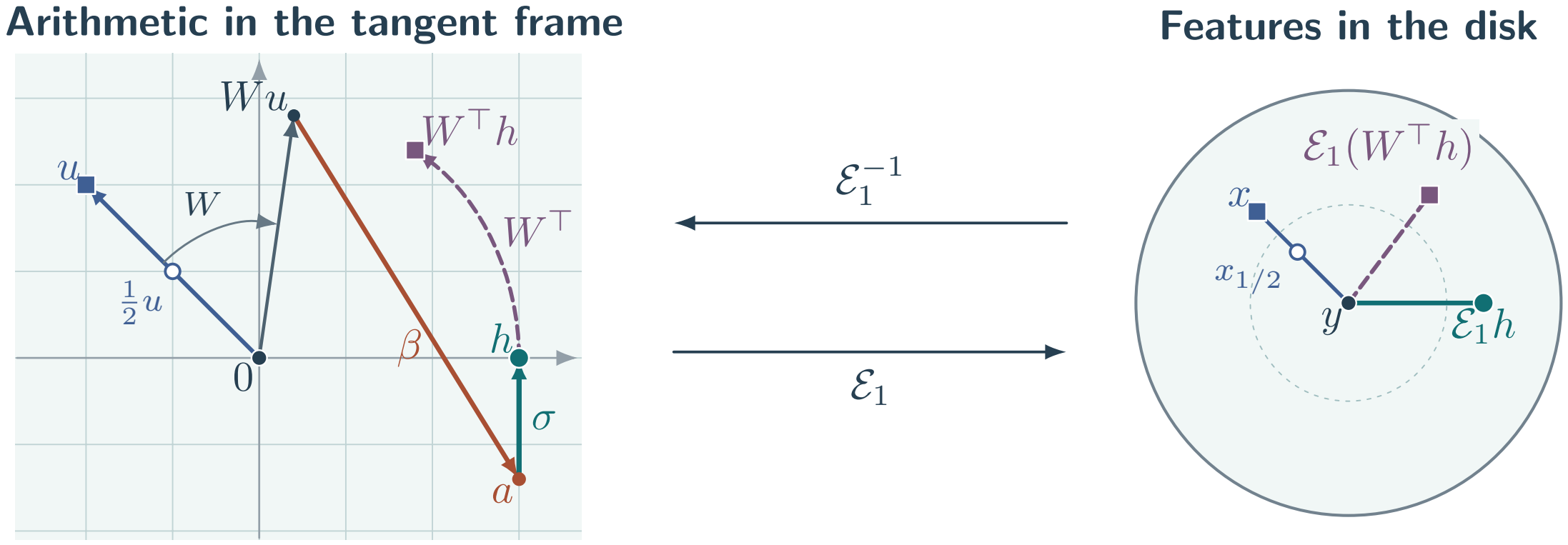

Here we write $y=o_\kappa$. In Definition~2.3 of \cite{alvarado-burgos}, addition and scalar multiplication are taken in the tangent space of this single basepoint. For $a,b,x\in M_\kappa$ and $\alpha\in\R$, the operations are
\begin{equation}\label{eq:cf-operations}
 a\oplus_y b=\exp_y\big(\log_y a+\log_y b\big),\qquad \alpha\otimes_y x=\exp_y\big(\alpha\log_y x\big).
\end{equation}
The subscript records the chosen basepoint. In the frame $I_\kappa$,
the lift of a map $S:\R^d\to\R^d$ is
$S^\otimes=\E_\kappa\circ S\circ\E_\kappa^{-1}$
\cite[Definition~2.6]{alvarado-burgos}.
Definition~2.7 of the same paper defines a network $F=f_1\circ\cdots\circ f_k$. For each $1\le i\le k$, choose $W_i\in\R^{d\times d}$, a geometric bias $b_i\in M_\kappa$, and an activation $\sigma_i:\R^d\to\R^d$. The two allowed layer forms are
\[
 \begin{aligned}
 f_i(x)&=\sigma_i^\otimes\!\left(W_i^\otimes(x)\oplus_y b_i\right),
 \\[-1pt]
 \text{or}\qquad
 f_i(x)&=(W_i^\top)^\otimes\!\left(
        \sigma_i^\otimes\!\left(W_i^\otimes(x)\oplus_y b_i\right)\right).
 \end{aligned}
\]
Writing $\beta_i=\E_\kappa^{-1}(b_i)$, equation~\eqref{eq:cf-operations}
gives $f_i=\E_\kappa\circ T_i\circ\E_\kappa^{-1}$, where
\begin{equation}\label{eq:old}
 T_i(u)=\sigma_i(W_i u+\beta_i)
 \qquad\text{or}\qquad
 T_i(u)=W_i^\top\sigma_i(W_i u+\beta_i).
\end{equation}
Thus the bias is added before activation, and the transposed weight,
when used, acts after activation. Figure~\ref{fig:cf-fixed-layer}
follows both outputs for the same input. Setting $\kappa=1$
recovers the curvature normalization of \cite{alvarado-burgos}.

The transfer map $C_{\kappa\to\kappa'}=\E_{\kappa'}\circ\E_\kappa^{-1}$ represents each point by the same tangent vector in the common frame at both curvatures. It therefore preserves the distance from the basepoint to each of two points, as well as the angle between their radial geodesics. The geodesic distance between the two points, however, can change with curvature, as the hinge law \eqref{eq:cf-hinge-law} shows.

To see how this distinction matters across layers, suppose that the tangent maps $T_j$ are held fixed and write $L_j=\E_{\kappa_{j+1}}\circ T_j\circ\E_{\kappa_j}^{-1}$.
Since the output chart of each layer cancels with its inverse in the next layer, their composition reduces to
\begin{equation}\label{eq:telescope}
    L_{N-1}\circ\cdots\circ L_0 =\E_{\kappa_N}\circ(T_{N-1}\circ\cdots\circ T_0)\circ\E_{\kappa_0}^{-1}.
\end{equation}
Thus, for fixed tangent maps, only the endpoint charts appear in
\eqref{eq:telescope}. If the layer uses the geodesic distance between
two features to update curvature, however, it measures that distance
in the current geometry. Through this measurement, the current
curvature influences the curvature chosen for the next layer.

\paragraph{A layer that updates curvature.}

To make curvature part of the layer state, write $\ell=\tfrac12\log\kappa$ and let $U=(u^i)_i$ denote the list of tangent features. Given the current state $(U,\ell)$, the layer takes a geometric observation $O$ and uses it to update both the curvature parameter and the tangent features. It then maps each updated feature $u'{}^i$ into the hyperbolic space determined by $\ell'$. Writing $X'{}^i$ for the resulting point, we have $$\ell'=\ell+G_n(U,\ell,O),\qquad U'=\T_n(U,\kappa,O),\qquad X'{}^i=\E_{\exp(2\ell')}(u'{}^i).$$

The output points therefore lie in a common space of sectional curvature
$-\exp(2\ell')$. When $G_n=0$ at every layer, curvature remains constant,
and applying \eqref{eq:old} to each feature recovers the fixed curvature
network. To specify how curvature can depend on the features, we now choose an observation $O$ based on the triangle in Figure~\ref{fig:cf-geometry}.

\begin{definition}\label{def:layer}
    We define the curvature feedback layer as follows. At depth $n$ the state consists of $\kappa_n>0$ and $m\ge2$ features $X_n^i=\E_{\kappa_n}(u_n^i)$, with $U_n=(u_n^1,\ldots,u_n^m)$. Select two nonzero tangent features $u_n,v_n$, and set $x_n=\E_{\kappa_n}u_n$, $y_n=\E_{\kappa_n}v_n$. For a target $0<\tau<1$ and gain $\eta>0$, set
    \begin{equation}\label{eq:feedback}
    \begin{aligned}
        Y_n&=\frac{d_{\kappa_n}(x_n,y_n)}{\norm{u_n}+\norm{v_n}}, &\ell_n&=\tfrac12\log\kappa_n,\\
        \ell_{n+1}&=\ell_n+\eta(\tau-Y_n),
        &\kappa_{n+1}&=\exp(2\ell_{n+1}).
     \end{aligned}
    \end{equation}
    The feature update uses the same observation, and its output is lifted into the new space according to
    \begin{equation}\label{eq:feature}
        U_{n+1}=\T_n(U_n,\kappa_n,Y_n),\qquad X_{n+1}^i=\E_{\kappa_{n+1}}(u_{n+1}^i),\quad 1\le i\le m .
    \end{equation}
\end{definition}

\begin{figure}[htbp]
\centering
\resizebox{.99\linewidth}{!}{%
\begin{tikzpicture}[cf picture]
  \path[use as bounding box] (0,-2.14) rectangle (14.85,2.58);
  \node[cf heading] at (1.66,2.19) {Current geometry};
  \node[cf heading] at (13.12,2.19) {Next geometry};
  
  \begin{scope}[shift={(1.66,0)},scale=1.38]
    \CFDrawDisk{1}
    \CFDrawHinge{1}{1.6}{1.2}{75}
    \node[cf label,left=2pt] at (cfO) {$o_n$};
    \node[cf label,above left=1.6pt,fill=cfPaper,text=cfTeal] at (cfX) {$x_n$};
    \node[cf label,below left=1.6pt,fill=cfPaper,text=cfBlue] at (cfY) {$y_n$};
  \end{scope}

  \node[draw=cfCopper!53,fill=cfCopper!5,rounded corners=3pt,
        minimum width=4.16cm,minimum height=1.52cm,inner sep=3pt,align=center]
        (curv) at (6.66,1.05) {%
        {\sffamily\footnotesize\bfseries\color{cfCopper}Update curvature}\\[3pt]
        $\ell_{n+1}=\ell_n+\eta(\tau-Y_n)$\\[1pt]
        $\kappa_{n+1}=\exp(2\ell_{n+1})$};
  \node[draw=cfTeal!56,fill=cfTeal!5,rounded corners=3pt,
        minimum width=4.16cm,minimum height=1.32cm,inner sep=3pt,align=center]
        (features) at (6.66,-1.05) {%
        {\sffamily\footnotesize\bfseries\color{cfTeal}Update features}\\[3pt]
        $U_{n+1}=\mathcal T_n(U_n,\kappa_n,Y_n)$};
  \draw[cfInk,line width=.68pt] (3.13,0)--(3.87,0);
  \fill[cfInk] (3.87,0) circle[radius=1.4pt];
  \node[cf label,above=2pt] at (3.47,0) {$Y_n$};
  \draw[cf arrow,rounded corners=2.2pt] (3.87,0)|-(curv.west);
  \draw[cf arrow,rounded corners=2.2pt] (3.87,0)|-(features.west);
  \node[draw=cfInk!60,fill=white,rounded corners=3pt,
        minimum width=1.55cm,minimum height=1cm,inner sep=2pt,align=center]
        (lift) at (10.18,0) {%
        {\sffamily\footnotesize\bfseries Lift}\\[1pt]
        $\mathcal E_{\kappa_{n+1}}$};
  \draw[draw=cfCopper,-{Latex[length=1.7mm]},line width=.72pt,rounded corners=2.1pt]
       (curv.east)-|(lift.north);
  \node[cf label,text=cfCopper,above=2pt] at (9.47,1.05) {$\kappa_{n+1}$};
  \draw[draw=cfTeal,-{Latex[length=1.7mm]},line width=.72pt,rounded corners=2.1pt]
       (features.east)-|(lift.south);
  \node[cf label,text=cfTeal,below=2pt] at (9.47,-1.05) {$u_{n+1}^{\,i}$};
  \draw[cf arrow] (lift.east)--(11.61,0);
  \pgfmathsetmacro{\cdotlaw}{cosh(1.6)*cosh(1.2)-sinh(1.6)*sinh(1.2)*cos(75)}
  \pgfmathsetmacro{\oldY}{ln(\cdotlaw+sqrt(\cdotlaw^2-1))/2.8}
  \pgfmathsetmacro{\nextC}{exp(3*(.9-\oldY))}
  \begin{scope}[shift={(13.12,0)},scale=1.38]
    \CFDrawDisk{\nextC}
    \CFDrawHinge{\nextC}{1.6}{1.2}{75}
    \node[cf label,left=2pt] at (cfO) {$o_{n+1}$};
    \node[cf label,above left=1.6pt,fill=cfPaper,text=cfTeal] at (cfX) {$x_{n+1}$};
    \node[cf label,below left=1.6pt,fill=cfPaper,text=cfBlue] at (cfY) {$y_{n+1}$};
  \end{scope}
\end{tikzpicture}%
}
\caption{One curvature feedback step. Both updates receive the same
$Y_n$. The top branch supplies the output curvature and the bottom
branch supplies the tangent features to be lifted. The disks show
$\T_n(U_n,\kappa_n,Y_n)=U_n$, $\tau=0.9$, and $\eta=3$, using
the pair in Figure~\ref{fig:cf-geometry}. Its physical radii and
angle stay fixed while its geodesic separation grows from $1.994$
to $2.253$. The displayed $Y_{n+1}$ is measured on this output.}
\label{fig:cf-feedback-layer}
\end{figure}
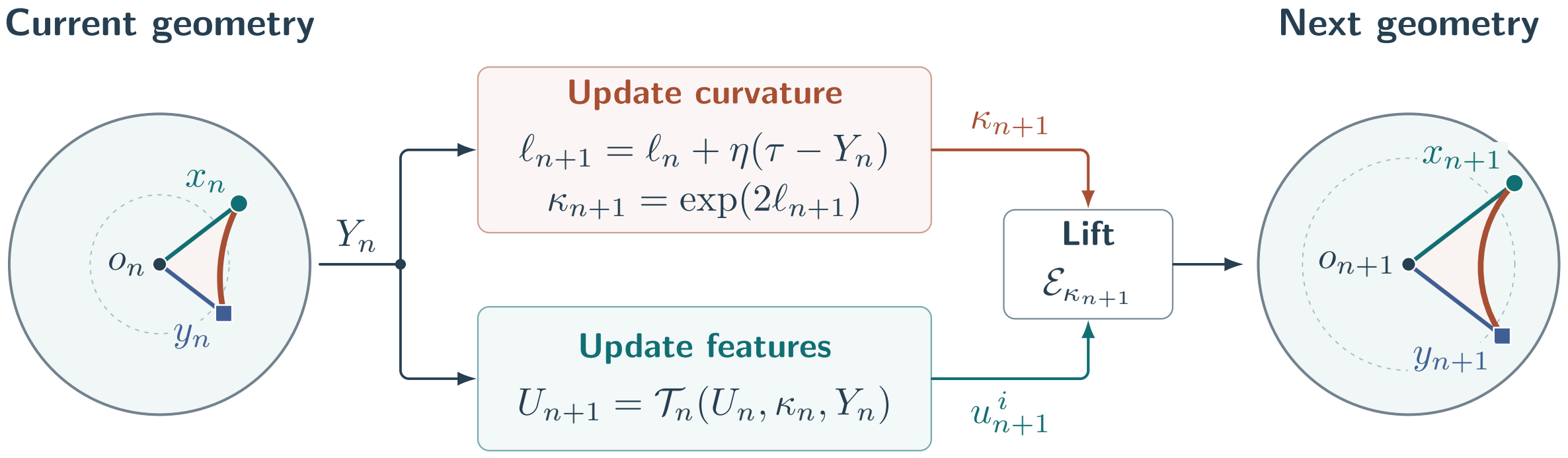

The denominator of $Y_n$ is the length of the path that joins $x_n$ to
$y_n$ through the basepoint $o_{\kappa_n}$, while its numerator is the
geodesic distance between the same two points. The triangle inequality therefore gives $0\leq Y_n\leq 1$. The feedback rule
\eqref{eq:feedback} compares this ratio with the target $\tau$.
If $Y_n<\tau$, the rule increases the curvature magnitude, making the
sectional curvature more negative. Conversely, if $Y_n>\tau$, the rule
decreases the curvature magnitude, bringing the sectional curvature
closer to zero. When $Y_n=\tau$, the layer retains its current
curvature. Thus, as Figure~\ref{fig:cf-feedback-layer} illustrates,
the layer first measures $Y_n$ in the current geometry and then uses
that observation to update the curvature and the features according to
\eqref{eq:feedback}--\eqref{eq:feature}.

For example, $\T_n$ may apply \eqref{eq:old} with shared weights
that depend on $Y_n$. Any cone order or scaling inequality of the
frozen tangent map passes to that fibre by conjugacy. The curvature
increment itself satisfies $-\eta(1-\tau)\le\ell_{n+1}-\ell_n\le\eta\tau$.

\section{An exact rate for changing radii and angles}\label{sec:rate}

For a selected pair write $r_n=\norm{u_n}$, $t_n=\norm{v_n}$, and let $\theta_n$ be its angle in the common tangent frame. Define
\begin{equation}\label{eq:shape}
    \rho_n=\frac{r_n+t_n}{2},\qquad
    s_n=\sin(\theta_n/2),\qquad
    q_n=\frac{\norm{u_n-v_n}}{r_n+t_n}.
\end{equation} 
Assume initially that $s_n>0$. Define the angular correction $A_n$ and the corrected radius $R_n$ by
\begin{equation}\label{eq:effective}
     A_n=1+\log(1/s_n),\qquad R_n=\rho_n/A_n .
\end{equation}
For fixed distinct directions, $A_n$ is constant. When the directions approach one another, $A_n$ is the scale, in units of the curvature radius, up to which their geodesic rays can stay close. An exact boundary interpretation is given after Lemma~\ref{lem:hinge}. For an interval $J=[a,b]$, let $\clip_J(x)=\max\{a,\min\{x,b\}\}$.

\begin{theorem}\label{thm:rate}
Consider any trajectory of \eqref{eq:feedback}--\eqref{eq:feature} with $s_n>0$. Suppose the following limits exist, with $\Lambda$ finite:
\begin{equation}\label{eq:assumptions}
    \Lambda=\lim_{N\to\infty}\frac1N\log\frac{R_N}{R_0},\qquad
    \bar q=\lim_{N\to\infty}\frac1N\sum_{n=0}^{N-1}q_n .
\end{equation}
Put $L=\eta(\bar q-\tau)$, $U=\eta(1-\tau)$, and $P=\clip_{[L,U]}(\Lambda)$. Then
\begin{equation}\label{eq:rate}
     \lim_{N\to\infty}\frac{1}{2N}\log\frac{\kappa_N}{\kappa_0}=-P,\qquad
     \lim_{N\to\infty}\frac1N\sum_{n=0}^{N-1}Y_n=\tau+\frac{P}{\eta}.
\end{equation}
The conclusions hold for every gain $\eta>0$, including when $\T_n$ or the choice of the pair depends on the current curvature or previous observations.
\end{theorem}

When the exponential rate of $R_N$ lies in $[L,U]$, the curvature
radius $1/\sqrt{\kappa_N}$ has the same exponential rate as $R_N$. If the rate of $R_N$ falls below $L$, the time average of the normalized separation converges to its Euclidean value $\bar q$. If the rate exceeds $U$, that average converges to one. Since the separation is normalized by the length of the route through the basepoint, this upper limit means that the relative difference between the route length and the geodesic distance vanishes on average.

To interpret the equality of rates in \eqref{eq:rate}, observe that it gives $N^{-1}\log(\sqrt{\kappa_N}R_N)\to 0$. The ratio $\sqrt{\kappa_N}R_N$ can therefore continue to oscillate even when the two exponential rates agree.

\subsection{The geometry of a pair}\label{sub:geometry}

We suppress the depth index and write $p=r/(r+t)$, $b=\abs{2p-1},$ $s=\sin(\theta/2),$ $z=\sqrt{\kappa}\rho,$ and $q=\sqrt{s^2+(1-s^2)b^2}.$ Here $b=\abs{r-t}/(r+t)$ measures the relative difference between the
two radial lengths, while $q$ is the Euclidean distance between the tangent vectors divided by $r+t$.

After rescaling to sectional curvature $-1$, the two radial sides of the triangle have lengths $2pz$ and $2(1-p)z$. If $D$ denotes the length of the opposite side in this rescaled triangle, the hyperbolic law of cosines \cite{ratcliffe}, together with $\cos\theta=1-2s^2$, gives $$\cosh D=s^2\cosh(2z)+(1-s^2)\cosh(2bz).$$ Applying the identity $\cosh(2u)-1=2\sinh^2 u$ to both sides and dividing the resulting distance $D$ by the radial path length $2z$, we obtain
\begin{equation}\label{eq:hinge}
    Y=\frac{D}{2z}=H_{p,s}(z)=\frac{1}{z}\asinh\sqrt{s^2\sinh^2 z+(1-s^2)\sinh^2(bz)}.
\end{equation}
Thus, for fixed radial proportion $p$ and angle $\theta$, the mean radius $\rho$ and the curvature magnitude $\kappa$ enter \eqref{eq:hinge} only through $z=\sqrt{\kappa}\rho$. In particular, multiplying both tangent vectors by $a>0$ and replacing $\kappa$ by $\kappa/a^2$ preserves $p$, $s$, and $z$, and hence also preserves the normalized distance $Y$.

\begin{lemma}\label{lem:hinge}
    For $0<p<1$ and $0<s\le1$, we have $q\le H_{p,s}(z)\le1$ and if $A(s)=1+\log(1/s)$, then
    \begin{align}
     \lim_{h\downarrow0} \sup_{p,s}\big|H_{p,s}(A(s)h)-q\big|&=0, \label{eq:low}\\
     \lim_{h\uparrow\infty} \sup_{p,s}\big|H_{p,s}(A(s)h)-1\big|&=0. \label{eq:high}
    \end{align}
\end{lemma}
\begin{proof}
In geodesic polar coordinates, the metric of hyperbolic space with
sectional curvature $-1$ is $da^2+\sinh^2(a)\,d\omega^2$. Since $\sinh a\geq a$ for $a\geq0$, every curve has hyperbolic length at least as large as its Euclidean length in the same polar coordinates. Taking the infimum over curves joining the two endpoints therefore gives $D\geq 2zq$, where $2zq$ is their Euclidean separation. On the other hand, the radial path through the origin has length $2z$, so $D\leq 2z$. Dividing by $2z$ yields $q\leq H_{p,s}(z)\leq1$.

A second upper bound captures the behavior near $z=0$. Since $0\leq b\leq1$ and $\sinh(0)=0$, convexity gives $\sinh(bz)\leq b\sinh z$. Thus the square root in \eqref{eq:hinge} is bounded above by $\sqrt{s^2+(1-s^2)b^2}\sinh z=q\sinh z$. Using $\asinh y\leq y$ for $y\geq0$, we obtain $$q\leq H_{p,s}(z)\leq q\,\frac{\sinh z}{z}.$$ In particular, since $\sinh z/z\to1$ as $z\to0$, the normalized hyperbolic separation converges to its Euclidean value $q$ for fixed $p$ and $s$.

Now we prove \eqref{eq:low}. For $s\ge\delta>0$, $z=A(s)h\le (1+\log(1/\delta))h$, so the last estimate is uniform. For $s<\delta$ we need a bound that also works at large $z$. The function $\asinh$ is $1$- Lipschitz on the positive axis, and the square root in \eqref{eq:hinge} is at most $\sinh(bz)+s\sinh z$. Since $b\le q$, this gives $$0\le H-q\le s\frac{\sinh z}{z}\le s\ee^z=\ee^h s^{1-h}\le \sqrt{\ee\delta}\qquad(0<h\le\tfrac12).$$

Choose $\delta$ first, then let $h$ tend to zero. For \eqref{eq:high}, the cosine rule gives $\cosh D\ge s^2\cosh(2z)\ge s^2\ee^{2z}/2$. Because $\ee^D\ge\cosh D$, $$0\le1-H_{p,s}(z)\le\frac{\log(1/s)+(\log 2)/2}{z}\le\frac{A(s)}{z}.$$ Putting $z=A(s)h$ proves \eqref{eq:high}.
\end{proof}

\begin{figure}[htbp]
\centering
\begin{minipage}[c]{.34\linewidth}\centering
\begin{tikzpicture}[scale=1.48, every node/.style={font=\small}]
\pgfmathsetmacro{\radial}{0.69}
\pgfmathsetmacro{\aang}{39}
\pgfmathsetmacro{\cen}{(1+\radial*\radial)/(2*\radial*cos(\aang))}
\pgfmathsetmacro{\gr}{sqrt(\cen*\cen-1)}
\pgfmathsetmacro{\startang}{acos((\radial*cos(\aang)-\cen)/\gr)}
\pgfmathsetmacro{\endang}{360-\startang}
\draw[gray!65] (0,0) circle (1);
\coordinate (O) at (0,0);
\coordinate (X) at (\aang:\radial);
\coordinate (V) at (-\aang:\radial);
\draw[inkblue,thick] (X)--(O)--(V);
\draw[tealcurve,very thick] (X) arc[start angle=\startang,end angle=\endang,radius=\gr];
\draw[gray!80] (-\aang:.18) arc[start angle=-\aang,end angle=\aang,radius=.18];
\node at (.24,0) {\scriptsize$\theta$};
\fill (O) circle (.025) node[left] {$o$};
\fill[inkblue] (X) circle (.026) node[above right,inner sep=1pt] {$x$};
\fill[inkblue] (V) circle (.026) node[below right,inner sep=1pt] {$y$};
\end{tikzpicture}
\end{minipage}\hfill
\begin{minipage}[c]{.63\linewidth}\centering
\begin{tikzpicture}
\begin{axis}[curves,width=.975\linewidth,height=4.5cm,
 xlabel={$\log(\sqrt{\kappa}\rho)$},ylabel={$Y$},
 xmin=-2.2,xmax=4.0,ymin=.18,ymax=1.04,
 xtick={-2,0,2,4},ytick={.25,.5,.75,1},
 legend pos=south east]
\addplot[inkblue,thick] coordinates {(-2.2,0.25047971) (-2.1,0.25058596) (-2,0.25071574) (-1.9,0.25087428) (-1.8,0.25106797) (-1.7,0.25130459) (-1.6,0.25159368) (-1.5,0.2519469) (-1.4,0.25237851) (-1.3,0.25290595) (-1.2,0.25355057) (-1.1,0.2543385) (-1,0.25530175) (-0.9,0.25647954) (-0.8,0.25791996) (-0.7,0.25968199) (-0.6,0.26183804) (-0.5,0.26447701) (-0.4,0.26770807) (-0.3,0.27166529) (-0.2,0.27651313) (-0.1,0.28245288) (0,0.28972977) (0.1,0.29864017) (0.2,0.30953714) (0.3,0.3228312) (0.4,0.33897991) (0.5,0.3584564) (0.6,0.38168324) (0.7,0.40892064) (0.8,0.44011692) (0.9,0.47477048) (1,0.51189508) (1.1,0.55016227) (1.2,0.58818629) (1.3,0.62480805) (1.4,0.65924742) (1.5,0.69110309) (1.6,0.72026285) (1.7,0.74679506) (1.8,0.77086088) (1.9,0.79265736) (2,0.81238624) (2.1,0.83023949) (2.2,0.84639423) (2.3,0.86101173) (2.4,0.87423821) (2.5,0.88620603) (2.6,0.89703496) (2.7,0.90683338) (2.8,0.91569935) (2.9,0.92372162) (3,0.93098047) (3.1,0.93754854) (3.2,0.94349159) (3.3,0.94886907) (3.4,0.95373482) (3.5,0.95813754) (3.6,0.96212128) (3.7,0.96572591) (3.8,0.96898753) (3.9,0.97193875) (4,0.97460913)};
\addlegendentry{$s=0.25$}
\addplot[tealcurve,thick,dashed] coordinates {(-2.2,0.50076674) (-2.1,0.50093634) (-2,0.50114341) (-1.9,0.50139621) (-1.8,0.50170481) (-1.7,0.50208146) (-1.6,0.50254111) (-1.5,0.50310194) (-1.4,0.50378606) (-1.3,0.50462033) (-1.2,0.50563732) (-1.1,0.5068765) (-1,0.50838558) (-0.9,0.51022204) (-0.8,0.51245495) (-0.7,0.51516692) (-0.6,0.51845615) (-0.5,0.5224385) (-0.4,0.52724919) (-0.3,0.53304384) (-0.2,0.53999796) (-0.1,0.54830385) (0,0.55816346) (0.1,0.56977513) (0.2,0.58331236) (0.3,0.59889349) (0.4,0.61654399) (0.5,0.63615756) (0.6,0.65746831) (0.7,0.68004937) (0.8,0.70334864) (0.9,0.72675847) (1,0.74969978) (1.1,0.77169356) (1.2,0.79240041) (1.3,0.81162487) (1.4,0.82929388) (1.5,0.84542359) (1.6,0.8600862) (1.7,0.87338307) (1.8,0.8854263) (1.9,0.89632763) (2,0.90619289) (2.1,0.9151197) (2.2,0.92319711) (2.3,0.93050587) (2.4,0.93711911) (2.5,0.94310301) (2.6,0.94851748) (2.7,0.95341669) (2.8,0.95784968) (2.9,0.96186081) (3,0.96549023) (3.1,0.96877427) (3.2,0.97174579) (3.3,0.97443454) (3.4,0.97686741) (3.5,0.97906877) (3.6,0.98106064) (3.7,0.98286296) (3.8,0.98449376) (3.9,0.98596938) (4,0.98730457)};
\addlegendentry{$s=0.50$}
\addplot[rustcurve,thick,densely dotted] coordinates {(-2.2,0.80058759) (-2.1,0.80071723) (-2,0.80087533) (-1.9,0.8010681) (-1.8,0.80130305) (-1.7,0.80158927) (-1.6,0.80193774) (-1.5,0.80236171) (-1.4,0.80287709) (-1.3,0.80350294) (-1.2,0.80426195) (-1.1,0.80518104) (-1,0.80629184) (-0.9,0.80763126) (-0.8,0.80924182) (-0.7,0.81117183) (-0.6,0.81347512) (-0.5,0.81621023) (-0.4,0.81943869) (-0.3,0.82322215) (-0.2,0.82761821) (-0.1,0.83267456) (0,0.83842185) (0.1,0.8448656) (0.2,0.85197856) (0.3,0.85969504) (0.4,0.86790935) (0.5,0.87647988) (0.6,0.88523946) (0.7,0.89401046) (0.8,0.90262193) (0.9,0.91092508) (1,0.91880398) (1.1,0.92618016) (1.2,0.93301131) (1.3,0.93928581) (1.4,0.94501512) (1.5,0.95022601) (1.6,0.95495376) (1.7,0.95923716) (1.8,0.96311514) (1.9,0.96662486) (2,0.96980083) (2.1,0.97267464) (2.2,0.97527499) (2.3,0.97762789) (2.4,0.97975687) (2.5,0.98168326) (2.6,0.98342633) (2.7,0.98500352) (2.8,0.98643063) (2.9,0.98772192) (3,0.98889034) (3.1,0.98994756) (3.2,0.99090418) (3.3,0.99176976) (3.4,0.99255297) (3.5,0.99326165) (3.6,0.99390289) (3.7,0.9944831) (3.8,0.99500811) (3.9,0.99548315) (4,0.99591298)};
\addlegendentry{$s=0.80$}
\end{axis}
\end{tikzpicture}
\end{minipage}
\caption{The feedback measurement. The disk shows the geodesic from $x$ to $y$ and the two radial segments through $o$. The plot gives their length ratio for equal radii. A smaller half-angle sine $s$ postpones the approach to one.}
\label{fig:hinge}
\end{figure}
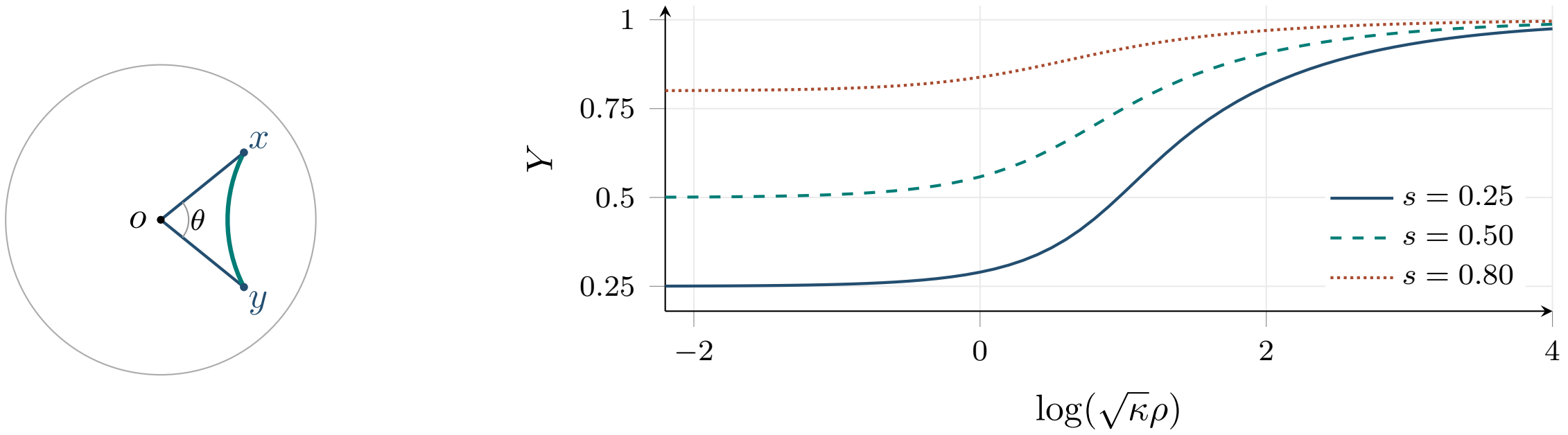

When the two radii are equal, $p=1/2$ and $b=0$, so \eqref{eq:hinge} reduces to $H_s(z)=\asinh(s\sinh z)/z$. In this case, the angular correction in \eqref{eq:effective} has a geometric interpretation. Let $\xi$ and $\zeta$ be the distinct boundary endpoints of two unit-speed rays issuing from the origin $o$ in curvature $-1$, and let $D(z)$ denote the distance between the points reached at time $z$. Since $D(z)/2=\asinh(s\sinh z)$ and $s=\sin(\theta/2)>0$, the boundary Gromov product is $$(\xi\mid\zeta)_o=\lim_{z\to\infty}\left(z-\frac{D(z)}{2}\right)=\lim_{z\to\infty}\bigl(z-\asinh(s\sinh z)\bigr)=-\log s.$$ Thus the angular correction $1-\log s$ in \eqref{eq:effective} is exactly $1+(\xi\mid\zeta)_o$. For opposite rays, $s=1$ and the Gromov product vanishes, so the additive constant keeps the correction positive even in this case. Figure~\ref{fig:hinge} illustrates the two geometric limits described in Lemma~\ref{lem:hinge}.

\subsection{Proof of the growth law}

In this section we give the scalar comparison separately because it explains why no small gain hypothesis is needed for an exponential rate. Also we prove Theorem \ref{thm:rate}.

\begin{lemma}\label{lem:reflection}
    Suppose $w_{n+1}=w_n+d_n+\eta(\tau-F_n(w_n))$, where $a_n\le F_n(w)\leq b_n$ and $0\le a_n\le b_n\le1$. Assume that $F_n(w)-a_n\to0$ as $w\to-\infty$ and $b_n-F_n(w)\to0$ as $w\to+\infty$, both uniformly in $n$. Suppose $d_n,a_n,b_n$ have finite Ces\`aro means $\lambda,\bar a,\bar b$. Then for $J=[\eta(\bar a-\tau),\eta(\bar b-\tau)]$ we have, $$\lim_{N\to\infty}\frac{w_N}{N}=\lambda-\clip_J(\lambda).$$
\end{lemma}
\begin{proof}
    Set $c_n^- = d_n+\eta(\tau-a_n),$ and $c_n^+ = d_n+\eta(\tau-b_n),$ and denote their respective means by $m^-$ and $m^+$. Since $a_n\leq F_n(w_n)\leq b_n$, the recursion gives $$c_n^+\leq w_{n+1}-w_n\leq c_n^-,$$ and hence $m^+\leq m^-$. To sharpen these bounds, fix $\varepsilon>0$ and choose $B>0$ so that both tail errors are at most $\varepsilon$ on their respective tails, uniformly in $n$.

    For the upper bound, write the increment as $c_n^++\eta(b_n-F_n(w_n))$. When $w_n\geq B$, the tail estimate bounds the correction by $\eta\varepsilon$. When $w_n<B$, we instead use $b_n-F_n(w_n)\leq1$, which gives $w_n+\eta(b_n-F_n(w_n))\leq B+\eta$. For the lower bound, write the increment as $c_n^--\eta(F_n(w_n)-a_n)$ and apply the same argument on the lower tail. Combining the two estimates gives, for every $n$,
    \begin{align*}
        w_{n+1}&\leq \max\{w_n,B+\eta\}+c_n^++\eta\varepsilon,\\
        w_{n+1}&\geq \min\{w_n,-B-\eta\}+c_n^--\eta\varepsilon.
    \end{align*}

    To determine what these estimates imply for the asymptotic rate, consider a sequence satisfying $v_{n+1}\leq\max\{v_n,C\}+e_n$. Write $S_0=0$ and $S_k=\sum_{j=0}^{k-1}e_j$. Iterating the inequality yields $$v_N\leq \max\{v_0,C\}+S_N-\min_{0\leq k\leq N}S_k.$$ This is the reflected partial sum bound familiar from waiting time recursions \cite{lindley}. If $S_k=mk+o(k)$, then $\max_{0\leq k\leq N}|S_k-mk|=o(N)$. Consequently, $$\min_{0\leq k\leq N}S_k=N\min\{0,m\}+o(N),\qquad\limsup_{N\to\infty}\frac{v_N}{N}\leq\max\{0,m\}.$$ We now apply this bound first to $w_n$, with increments $e_n=c_n^++\eta\varepsilon$, and then to $-w_n$, with increments $e_n=-c_n^-+\eta\varepsilon$. Letting $\varepsilon\downarrow0$ gives $$\limsup_{N\to\infty}\frac{w_N}{N}\leq\max\{0,m^+\},\qquad\liminf_{N\to\infty}\frac{w_N}{N}\geq\min\{0,m^-\}.$$ Summing the original increment bounds also places the lower and upper limits in $[m^+,m^-]$. Together, these estimates determine the limit in all three cases. If $m^+>0$, then $w_N/N\to m^+$. If $m^-<0$, then $w_N/N\to m^-$. Finally, if $m^+\leq0\leq m^-$, the lower and upper limits both equal zero. Thus $w_N/N$ converges to the projection of zero onto $[m^+,m^-]$, as claimed.
\end{proof}

\begin{proof}[Proof of Theorem~\ref{thm:rate}]
    To apply Lemma~\ref{lem:reflection}, set $w_n=\log(\sqrt{\kappa_n}R_n),$ and $d_n=\log(R_{n+1}/R_n).$ In these variables, \eqref{eq:hinge} gives $Y_n=F_n(w_n)$, where $$F_n(w)=H_{p_n,s_n}(A_n\ee^w),\qquad p_n=\frac{r_n}{r_n+t_n}.$$ The feedback rule \eqref{eq:feedback} therefore takes the form $w_{n+1}-w_n=d_n+\eta(\tau-F_n(w_n))$. Lemma~\ref{lem:hinge} supplies the uniform tail estimates required by Lemma~\ref{lem:reflection}, with $a_n=q_n$ and $b_n=1$. Moreover, the increments $d_n$ telescope, so $$\frac{1}{N}\sum_{n=0}^{N-1}d_n=\frac{1}{N}\log\frac{R_N}{R_0}\longrightarrow\Lambda.$$ It follows from Lemma~\ref{lem:reflection} that $w_N/N\to\Lambda-P$. To recover the rate of the curvature radius, observe that $$\frac{1}{N}\log\frac{1/\sqrt{\kappa_N}}{1/\sqrt{\kappa_0}}=\frac{1}{N}\log\frac{R_N}{R_0}-\frac{w_N-w_0}{N}\longrightarrow P.$$ This proves the first assertion of \eqref{eq:rate}. For the second, summing \eqref{eq:feedback} and rearranging gives $$\frac{1}{N}\sum_{n=0}^{N-1}Y_n=\tau+\frac{1}{\eta N}\log\frac{1/\sqrt{\kappa_N}}{1/\sqrt{\kappa_0}}\longrightarrow \tau+\frac{P}{\eta}.$$ Both conclusions hold along each realized path satisfying the stated hypotheses.
\end{proof}

Suppose that the realized process $(d_n,q_n)$ is stationary and ergodic under a probability preserving shift and that $\mathbb{E}|d_0|<\infty$. Since $0\leq q_n\leq1$, both observables are integrable. The pointwise ergodic theorem \cite{walters} therefore gives \eqref{eq:assumptions} almost surely, with $\Lambda=\mathbb{E}[d_0]$ and $\bar q=\mathbb{E}[q_0]$. Thus the pathwise rate formula applies almost surely whenever the realized observables satisfy these stationarity and ergodicity assumptions.

The same argument also accommodates layers in which the two features lie on the same ray. At such a layer, $s_n=0$ and the geodesic
distance between the features is the absolute difference of their radial distances. Consequently, $Y_n=\abs{r_n-t_n}/(r_n+t_n)=q_n$ for every curvature. We may therefore set $A_n=1$ at these layers and use the upper limiting response $$b_n=
\begin{cases}
   q_n, & s_n=0,\\
   1,   & s_n>0.
 \end{cases}
$$
If $(b_n)$ has time average $\bar b$, Lemma~\ref{lem:reflection} again yields \eqref{eq:rate}, now with upper endpoint $U=\eta(\bar b-\tau)$. For features on opposite rays, the geodesic joining them passes through the basepoint, so $s_n=q_n=Y_n=1$ and the original statement applies directly.

  \newenvironment{SFboundfigure}{\begin{figure}[!htbp]\centering}{\end{figure}}
  \let\SFintro\relax
  \let\SFfinish\relax
  \let\SFpreviewbreak\relax
\begingroup
\providecommand{\R}{\mathbb R}
\providecommand{\asinh}{\operatorname{arsinh}}
\providecommand{\E}{\mathcal E}
\providecommand{\ee}{\mathrm e}

\definecolor{sfInk}{HTML}{243F51}
\definecolor{sfTeal}{HTML}{137777}
\definecolor{sfBlue}{HTML}{3C5D8A}
\definecolor{sfCopper}{HTML}{AC5136}
\definecolor{sfGrid}{HTML}{BAC9CB}
\definecolor{sfPale}{HTML}{EAF4F0}
\tikzset{
 sf title/.style={font=\sffamily\small\bfseries,text=sfInk,align=center},
 sf tick/.style={font=\footnotesize,text=sfInk,inner sep=1pt},
 sf guide/.style={draw=sfGrid!68,line width=.30pt},
 sf branch/.style={draw=sfInk,line width=1.02pt,line cap=round,line join=round},
 sf A/.style={draw=sfTeal,line width=1.08pt,solid},
 sf B/.style={draw=sfBlue,line width=1.0pt,dash pattern=on 3.0pt off 1.6pt},
 sf C/.style={draw=sfCopper,line width=1.05pt,dash pattern=on 4.0pt off 1.45pt on 1pt off 1.45pt}
}
\pgfplotsset{sf axis/.style={
  width=5.65cm,height=3.12cm,scale only axis,axis lines=left,
  xmin=0,xmax=32,xtick={0,8,16,24,32},
  xlabel={depth $n$},xlabel style={font=\footnotesize,text=sfInk},
  tick style={sfInk!75},tick align=outside,major tick length=2.4pt,
  tick label style={font=\footnotesize,text=sfInk},
  axis line style={draw=sfInk!85,line width=.5pt},
  ymajorgrids=true,grid style={draw=sfGrid!67,line width=.28pt},
  scaled ticks=false,clip mode=individual,line cap=round,line join=round,
  title style={font=\sffamily\small\bfseries,text=sfInk,yshift=.5mm},
  enlargelimits=false}}

\section{Curvature growth with bounded features}\label{sec:power}
\SFintro

The correction in \eqref{eq:effective} has little effect on exponential rates for many familiar trajectories. For example, if $s_n\ge \exp(-C(n+1)^a)$ for finite $C,a>0$, then $\log A_n=O(\log(n+2))$. In that case $\Lambda$ is simply the exponential rate of $\rho_n$, whenever the latter exists. A single fixed nonlinear layer illustrates how this conclusion can fail.

\begin{lemma}\label{cor:power}
On the cone $\R^2_{\ge0}$, apply $T(x_1,x_2)=(x_1^\alpha,x_2^\alpha)$ at every depth, with $\alpha>1$. If we use the two initial features $(1,0)$ and $(1,t)$, $0<t<1$, and update curvature by \eqref{eq:feedback}, then both tangent features converge to $(1,0)$, and for every $\kappa_0>0$ we have,
\begin{equation}\label{eq:power}
    \lim_{N\to\infty}\frac1{2N}\log\frac{\kappa_N}{\kappa_0}=\min\{\log\alpha,\eta\tau\}.
\end{equation}
\end{lemma}
\begin{proof}
    Write $h_n=t^{\alpha^n}$. The features are $(1,0)$ and $(1,h_n)$, so $\rho_n=(1+\sqrt{1+h_n^2})/2\to1$, $q_n=h_n/(1+\sqrt{1+h_n^2})\to0$, and $s_n=\sin(\tfrac12\arctan h_n)\sim h_n/2$. It follows that $\log(1/s_n)=|\log t|\,\alpha^n+O(1)$, and hence $\Lambda=-\log\alpha$. With $\bar q=0$, formula \eqref{eq:rate} becomes \eqref{eq:power}.
\end{proof}

This is the first map in \eqref{eq:old} with $W=I$ and zero bias. It preserves coordinatewise order, and $T(a u)=a^\alpha T(u)\le aT(u)$ for $0<a<1$, exactly the scaling convention of Definition 2.9 in \cite{alvarado-burgos}. The Euclidean layer therefore provides a fixed subhomogeneous example in the original sense. If $\log\alpha<\eta\tau$, angular alignment sets the curvature exponent and the mean separation approaches $\tau-(\log\alpha)/\eta>0$. Faster alignment exhausts the available increase per layer and the mean separation tends to zero.

For moderate feedback gains, the limiting separation depends on how curvature evolves. Even when two tangent vectors converge to the same limit, the geodesic distance between their hyperbolic images can converge to a positive value.

\begin{proposition}\label{prop:distance}
    In the setting of Lemma~\ref{cor:power}, suppose $0<\eta\le1$ and $\log\alpha<\eta\tau$. With $y_*=\tau-(\log\alpha)/\eta$, we have
    \begin{equation}\label{eq:power-separation}
        \sqrt{\kappa_n}R_n\longrightarrow\frac{1}{1-y_*},\quad \text{ and }\quad d_{\kappa_n}(X_n^1,X_n^2)\longrightarrow 2y_*>0.
    \end{equation}
    If $\log\alpha>\eta\tau$, then $d_{\kappa_n}(X_n^1,X_n^2)\to0$ for every $\eta>0$.
\end{proposition}
\begin{proof}
    Again, write $w_n=\log(\sqrt{\kappa_n}R_n)$. Here $d_n=\log(R_{n+1}/R_n)\to-\log\alpha$, since $\rho_n\to1$ and $A_{n+1}/A_n\to\alpha$. We first identify the limiting response on every compact interval of $w$. Set $z=A_n\ee^w$; then $z\to\infty$ uniformly there. For $h_n=t^{\alpha^n}$, the radii are $1$ and $t_n=\sqrt{1+h_n^2}$, so the imbalance is $$b_n=\frac{t_n-1}{t_n+1}=\frac{h_n^2}{(t_n+1)^2}.$$ Hence $b_n z\to0$ uniformly. Removing the term involving $\sinh(b_nz)$ from \eqref{eq:hinge} changes its numerator by at most $\sinh(b_nz)$. Moreover $$\log(s_n\sinh z)=z-A_n+O(1),\qquad\asinh(\ee^v)=\max(v,0)+O(1)$$ with a uniform constant in the second estimate. Dividing by $z$ yields $H_{p_n,s_n}(A_n\ee^w)\to f(w)=\max(1-\ee^{-w},0)$ uniformly on compact intervals.

    When $0<y_*<1$, Lemma~\ref{lem:hinge} and $q_n\to0$ give, for all sufficiently large $n$, a positive increment of $w_n$ below a fixed lower threshold and a negative increment above a fixed upper threshold. The increments are bounded, so the orbit is bounded. Thus $w_{n+1}=g(w_n)+o(1)$ with $g(w)=w+\eta(y_*-f(w))$. For $\eta\le1$, this continuous map is nondecreasing. Taking lower and upper limits shows that both $\liminf w_n$ and $\limsup w_n$ are fixed points of $g$. Its unique fixed point is $-\log(1-y_*)$, proving \eqref{eq:power-separation} since $2\rho_n\to2$. In the case $\log\alpha>\eta\tau$, \eqref{eq:power} gives $$w_n/n\to\eta\tau-\log\alpha<0,$$ and the uniform lower scale limit \eqref{eq:low} gives $Y_n\to0$.
\end{proof}


At the critical value $\log\alpha=\eta\tau$, compensating for the shrinking angle requires $\ell_n$ to increase at its maximum rate
of $\eta\tau$ per layer. Lemma~\ref{cor:power} determines the exponential rate at this threshold. To obtain the limiting geodesic distance, we therefore refine the asymptotic estimate by retaining the multiplicative factor that the rate calculation leaves undetermined.

\begin{theorem}\label{thm:bounded-critical}
    In the setting of Lemma~\ref{cor:power}, write $a=-\log t$, $m_n=\alpha^n$, $g=\eta\tau$, and $D_n=d_{\kappa_n}(X_n^1,X_n^2)$. If $\log\alpha\ge g$, then for every $\eta>0$ and $\kappa_0>0$ we have,
    \begin{equation}\label{eq:bounded-prefactor}
        K_n=e^{-gn}\sqrt{\kappa_n} \downarrow\ K>0,\qquad \sum_{n=0}^{\infty}Y_n=\frac1\eta\log\frac{\sqrt{\kappa_0}}{K}, \qquad D_n\longrightarrow0 .
    \end{equation}
    Thus $\kappa_n\sim K^2e^{2gn}$. At $\log\alpha=g$, we have $K\le a$. More precisely, the distance obeys
    \begin{equation}\label{eq:bounded-distance-rate}
     \lim_{n\to\infty}\frac{\log D_n}{\alpha^n}=\begin{cases}
         K-a,&\log\alpha=g,\\
         -a,&\log\alpha>g .
       \end{cases}
    \end{equation}
\end{theorem}
\begin{proof}
    The curvature update gives $K_{n+1}=K_n e^{-\eta Y_n}$. Since $Y_n\geq0$, the sequence $(K_n)$ is nonincreasing and converges to some $K\geq0$. Set $z_n=\sqrt{\kappa_n}\rho_n$. By the definition of $K_n$ and the convergence $\rho_n\to1$, the limit $B=\lim_{n\to\infty}z_n/m_n$ equals $K$ when $\log\alpha=\eta\tau$ and equals zero when $\log\alpha>\eta\tau$.

    To show that $K>0$, we first bound the observed separation. Keeping only the term $s_n^2\sinh^2 z_n$ under the square root in \eqref{eq:hinge} gives the lower bound
    \begin{equation}\label{eq:bounded-sandwich}
        \frac{\asinh(s_n\sinh z_n)}{z_n}\leq Y_n\leq q_n\frac{\sinh z_n}{z_n}\leq q_n e^{z_n}.
    \end{equation}
    The upper bounds follow from $\sinh(bz)\leq b\sinh z$ for $0\leq b\leq1$, together with $\asinh x\leq x$ for $x\geq0$ and $\sinh z/z\leq e^z$ for $z>0$. So we have, $$q_n=\frac{h_n}{1+\sqrt{1+h_n^2}}\leq \frac12 e^{-a m_n}.$$ If $K=0$, then $B=0$ in both regimes, so $z_n\leq a m_n/2$ for all sufficiently large $n$. Equation~\eqref{eq:bounded-sandwich} would then give $Y_n\leq \tfrac12 e^{-a m_n/2}$. Since $m_n$ grows geometrically, this bound implies $\sum_n Y_n<\infty$. Iterating the curvature update, however, gives $$K_n=\sqrt{\kappa_0}\exp\!\left(-\eta\sum_{j<n}Y_j\right),$$ whose limit would be strictly positive. We conclude that $K>0$. Taking logarithms and passing to the limit now gives the sum in \eqref{eq:bounded-prefactor}. In particular, $Y_n\to0$, and hence $D_n=2\rho_nY_n\to0$.

    It remains to determine the decay rate of $D_n$. Since $K>0$, the definition of $K_n$ gives $z_n\to\infty$. Combining $\log\sinh z_n=z_n-\log 2+o(1)$ with $s_n\sim \tfrac12 e^{-a m_n}$ yields $$\frac{\log(s_n\sinh z_n)}{m_n}\longrightarrow B-a.$$ If $B>a$, then $s_n\sinh z_n\to\infty$. The lower bound in \eqref{eq:bounded-sandwich} would therefore converge to $(B-a)/B>0$, contradicting $Y_n\to0$. Thus $B\leq a$. 
    
    Finally, concavity of $\asinh$ on $[0,1]$ and monotonicity on $[1,\infty)$ give $$\asinh v\geq(\asinh 1)\min\{v,1\}$$ for $v>0$. Applying this estimate with $v=s_n\sinh z_n$ and using $\log z_n=o(m_n)$ in the lower bound of \eqref{eq:bounded-sandwich}, we obtain $$\liminf_{n\to\infty}\frac{\log Y_n}{m_n}\geq \min\{B-a,0\}=B-a.$$ For the matching upper bound, \eqref{eq:bounded-sandwich} gives $\log Y_n\leq z_n-a m_n-\log 2$. Dividing by $m_n$ and passing to the upper limit therefore yields $\limsup_{n\to\infty}m_n^{-1}\log Y_n\leq B-a$. Since $D_n=2\rho_nY_n$ and $2\rho_n\to2$, the same logarithmic rate holds for $D_n$, proving \eqref{eq:bounded-distance-rate}.
\end{proof}

\begin{example}
    Take $t=e^{-1}$, $\kappa_0=\eta=1$, and $\tau=3/4$. Choosing $\alpha=e^{3/4}$ places the layer at the critical value $\log\alpha=\eta\tau$, with $a=1$ and $m_n=e^{3n/4}$. At this threshold, $z_n=K_n\rho_n m_n$. The first update gives $K_1\rho_0<0.85$, and since both $K_n$ and $\rho_n$ are nonincreasing, it follows that $z_n\leq0.85m_n$ for every $n\geq1$. Equation~\eqref{eq:bounded-sandwich} therefore yields $$Y_n\leq \tfrac12 e^{-0.15m_n}.$$ This bound allows us to approximate $K$ from the first eight updates with an explicit error estimate. Indeed, $m_8=e^6$ and $m_{n+1}-m_n=(e^{3/4}-1)m_n$, so for $n\geq8$ the ratio of successive terms in the upper bound is at most $r=\exp[-0.15(e^{3/4}-1)e^6]$. Summing the resulting geometric bound gives $$0\leq \log(K_8/K)=\sum_{n=8}^{\infty}Y_n\leq \frac{e^{-0.15e^6}}{2(1-r)}<10^{-25}.$$ Evaluating the first eight updates gives $K_8\simeq0.71973416$. Thus the coefficient $K-a$ in \eqref{eq:bounded-distance-rate} is approximately $-0.28026584$. In particular, the curvature magnitude grows exponentially, with $\kappa_n\sim K^2e^{3n/2}$, while the observed distance decays doubly exponentially according to $$D_n=\exp\left[-\bigl(1-K+o(1)\bigr)e^{3n/4}\right].$$
\end{example}

\paragraph{A bounded ReLU layer with quadratic curvature growth.}\label{sub:bounded-relu}

A standard ReLU layer sends the same two input features to a common tangent limit, but the curvature magnitude now grows quadratically with depth. Fix $0<\beta<1$ and apply $T_\beta(x)=\operatorname{ReLU}\bigl(\operatorname{diag}(1,\beta)x\bigr)$ at every layer. On the nonnegative coordinate cone, this map preserves the first coordinate and multiplies the second by $\beta$. Thus, at depth $n$, the inputs $(1,0)$ and $(1,t)$ have become $(1,0)$ and $(1,h_n)$, respectively, where $h_n=t\beta^n$. For every $0<\eta\leq1$, $0<\tau<1$, and $\kappa_0>0$, the curvature magnitude and the geodesic distance between the two images satisfy
\begin{equation}\label{eq:bounded-relu}
    \lim_{n\to\infty}\frac{\kappa_n}{n^2}=\left(\frac{|\log\beta|}{1-\tau}\right)^2,\qquad \lim_{n\to\infty}D_n=2\tau.
\end{equation}

To derive these limits, first observe that $s_n\sim h_n/2$, so $A_n=1-\log s_n=n|\log\beta|+O(1)$. Since the mean radius $\rho_n$ tends to one, the effective scale $R_n=\rho_n/A_n$ satisfies $R_{n+1}/R_n\to1$. Set $w_n=\log(\sqrt{\kappa_n}R_n)$. We claim that, as a function of $w$, the response $H_{p_n,s_n}(A_ne^w)$ converges locally uniformly to $f(w)=(1-e^{-w})_+$, where $x_+=\max\{x,0\}$.

Indeed, fix a compact interval of $w$ and write $z=A_ne^w$, as in the proof of Proposition~\ref{prop:distance}. Uniformly on this interval, $z\to\infty$ and $b_nz=O(h_n^2A_n)\to0$. In \eqref{eq:hinge}, the term involving $\sinh(b_nz)$ therefore changes the numerator by $o(1)$. Moreover, $\log(s_n\sinh z)=z-A_n+O(1)$. Using $\asinh x=(\log x)_++O(1)$ for $x>0$ and dividing by $z$, we obtain $$H_{p_n,s_n}(A_ne^w)=\frac{(z-A_n)_+}{z}+o(1)=(1-e^{-w})_++o(1),$$ with both errors uniform on the chosen interval.

It remains to locate the orbit $w_n$. By Lemma~\ref{lem:hinge}, the response approaches $q_n$ in the lower tail and one in the upper tail, uniformly in $n$. Since $q_n\to0$, $0<\tau<1$, and $\log(R_{n+1}/R_n)\to0$, the increments of $w_n$ point toward a fixed compact interval whenever $w_n$ lies outside it, with magnitude bounded away from zero for all sufficiently large $n$. The increments are also bounded, so the orbit is bounded. We may therefore apply the locally uniform response estimate along the orbit to obtain $$w_{n+1}=g(w_n)+o(1),\qquad g(w)=w+\eta\bigl(\tau-f(w)\bigr).$$ For $0<\eta\leq1$, the map $g$ is continuous and nondecreasing. Consequently, taking the lower and upper limits in this recursion shows that both $\liminf w_n$ and $\limsup w_n$ are fixed points of $g$. Since $f(w)=\tau$ has the unique solution $w=-\log(1-\tau)$, it follows that $$\sqrt{\kappa_n}R_n=e^{w_n}\longrightarrow\frac{1}{1-\tau},\qquad Y_n\longrightarrow\tau.$$ Finally, $nR_n\to1/|\log\beta|$ and $D_n=2\rho_nY_n$, which give the two limits in \eqref{eq:bounded-relu}.

For $\beta=1/2$ and $\tau=3/4$, the coefficient of $n^2$ is
$(4\log 2)^2$, and the limiting geodesic distance is $3/2$. Figure~\ref{fig:bounded-traces} compares this ReLU layer with two power activations applied to the same initial pair. In all three cases, both tangent features converge to $(1,0)$. Their hyperbolic images, however, have limiting distance $3/2$ for the ReLU layer and limiting distances $1$ and $0$ for the two power activations.

\begin{SFboundfigure}
\resizebox{.94\linewidth}{!}{%
\begin{tikzpicture}
  \begin{axis}[sf axis,name=sfDistance,at={(0,0)},anchor=south west,
      title={Geodesic distance $D_n$},ymin=-.035,ymax=1.66,
      ytick={0,.5,1,1.5},yticklabels={$0$,$0.5$,$1$,$1.5$}]
    \addplot[sf A,mark=*,mark repeat=4,mark size=1.35pt,mark options={solid,fill=sfTeal}] coordinates {(0,0.431540988) (1,0.287122784) (2,0.327479697) (3,0.677850619) (4,0.956329014) (5,1.08117554) (6,1.15462573) (7,1.20444488) (8,1.24105747) (9,1.26937214) (10,1.29205059) (11,1.31068379) (12,1.32629325) (13,1.33957149) (14,1.35100835) (15,1.36096217) (16,1.36970235) (17,1.37743602) (18,1.38432539) (19,1.39049953) (20,1.39606256) (21,1.40109939) (22,1.40568004) (23,1.40986276) (24,1.41369639) (25,1.41722217) (26,1.42047519) (27,1.42348547) (28,1.42627883) (29,1.4288776) (30,1.43130119) (31,1.43356653) (32,1.43568847)};
    \addplot[sf B,mark=square*,mark repeat=4,mark size=1.3pt,mark options={solid,fill=sfBlue}] coordinates {(0,0.431540988) (1,0.429359326) (2,0.561638762) (3,0.823277508) (4,0.973404403) (5,1.03139026) (6,1.05189285) (7,1.05576409) (8,1.05215148) (9,1.04556666) (10,1.03827684) (11,1.03136725) (12,1.02529088) (13,1.02017079) (14,1.01596895) (15,1.01257893) (16,1.00987447) (17,1.00773312) (18,1.00604625) (19,1.00472198) (20,1.00368484) (21,1.0028739) (22,1.00224055) (23,1.00174629) (24,1.00136078) (25,1.00106023) (26,1.00082597) (27,1.00064342) (28,1.00050118) (29,1.00039038) (30,1.00030406) (31,1.00023682) (32,1.00018445)};
    \addplot[sf C,mark=triangle*,mark repeat=4,mark size=1.65pt,mark options={solid,fill=sfCopper}] coordinates {(0,0.431540988) (1,0.188523746) (2,0.0467198926) (3,0.0052064555) (4,0.00012431067) (5,1.09047854e-07) (6,8.52659801e-14) (7,2.32500703e-26) (8,1.353699e-52) (9,9.03782654e-108) (10,3.26173355e-224) (11,0) (12,0) (13,0) (14,0) (15,0) (16,0) (17,0) (18,0) (19,0) (20,0) (21,0) (22,0) (23,0) (24,0) (25,0) (26,0) (27,0) (28,0) (29,0) (30,0) (31,0) (32,0)};
  \end{axis}
  \begin{axis}[sf axis,name=sfCurvature,at={(7.02cm,0)},anchor=south west,
      title={Log curvature scale $\ell_n$},ymin=-.55,ymax=25.1,
      ytick={0,6,12,18,24}]
    \addplot[sf A,mark=*,mark repeat=4,mark size=1.35pt,mark options={solid,fill=sfTeal}] coordinates {(0,0) (1,0.541074039) (2,1.14870684) (3,1.73531178) (4,2.14656545) (5,2.41846412) (6,2.62789421) (7,2.80058612) (8,2.94836492) (9,3.07783651) (10,3.19315052) (11,3.29712525) (12,3.39178336) (13,3.47863673) (14,3.55885099) (15,3.63334682) (16,3.70286573) (17,3.76801456) (18,3.82929655) (19,3.88713385) (20,3.94188409) (21,3.99385281) (22,4.04330312) (23,4.0904631) (24,4.13553171) (25,4.17868352) (26,4.22007243) (27,4.25983484) (28,4.2980921) (29,4.33495268) (30,4.37051388) (31,4.40486329) (32,4.43808002)};
    \addplot[sf B,mark=square*,mark repeat=4,mark size=1.3pt,mark options={solid,fill=sfBlue}] coordinates {(0,0) (1,0.541074039) (2,1.08035942) (3,1.55208913) (4,1.89193127) (5,2.15575774) (6,2.39018241) (7,2.61425282) (8,2.8363721) (9,3.0602964) (10,3.28751307) (11,3.51837465) (12,3.75269103) (13,3.99004559) (14,4.22996019) (15,4.47197572) (16,4.71568625) (17,4.96074901) (18,5.20688245) (19,5.45385933) (20,5.70149834) (21,5.94965592) (22,6.19821897) (23,6.4470987) (24,6.69622556) (25,6.94554516) (26,7.19501505) (27,7.44460207) (28,7.69428036) (29,7.94402977) (30,8.19383458) (31,8.44368255) (32,8.69356414)};
    \addplot[sf C,mark=triangle*,mark repeat=4,mark size=1.65pt,mark options={solid,fill=sfCopper}] coordinates {(0,0) (1,0.541074039) (2,1.19715128) (3,1.92379208) (4,2.67118885) (5,3.4211267) (6,4.17112664) (7,4.92112664) (8,5.67112664) (9,6.42112664) (10,7.17112664) (11,7.92112664) (12,8.67112664) (13,9.42112664) (14,10.1711266) (15,10.9211266) (16,11.6711266) (17,12.4211266) (18,13.1711266) (19,13.9211266) (20,14.6711266) (21,15.4211266) (22,16.1711266) (23,16.9211266) (24,17.6711266) (25,18.4211266) (26,19.1711266) (27,19.9211266) (28,20.6711266) (29,21.4211266) (30,22.1711266) (31,22.9211266) (32,23.6711266)};
  \end{axis}
  \begin{scope}[yshift=-1.40cm]
    \draw[sf A] (.03,0)--(.72,0);
    \fill[sfTeal] (.375,0) circle[radius=1.4pt];
    \node[anchor=west,sf tick] at (.82,0) {diagonal ReLU};
    \draw[sf B] (4.02,0)--(4.71,0);
    \fill[sfBlue] (4.365,0) ++(-1.35pt,-1.35pt) rectangle ++(2.7pt,2.7pt);
    \node[anchor=west,sf tick] at (4.81,0) {power $\alpha=e^{1/4}$};
    \draw[sf C] (8.54,0)--(9.23,0);
    \fill[sfCopper] (8.885,0) ++(90:1.95pt)--++(-30:3.38pt)--++(180:3.38pt)--cycle;
    \node[anchor=west,sf tick] at (9.33,0) {critical power $\alpha=e^{3/4}$};
  \end{scope}
\end{tikzpicture}%
}
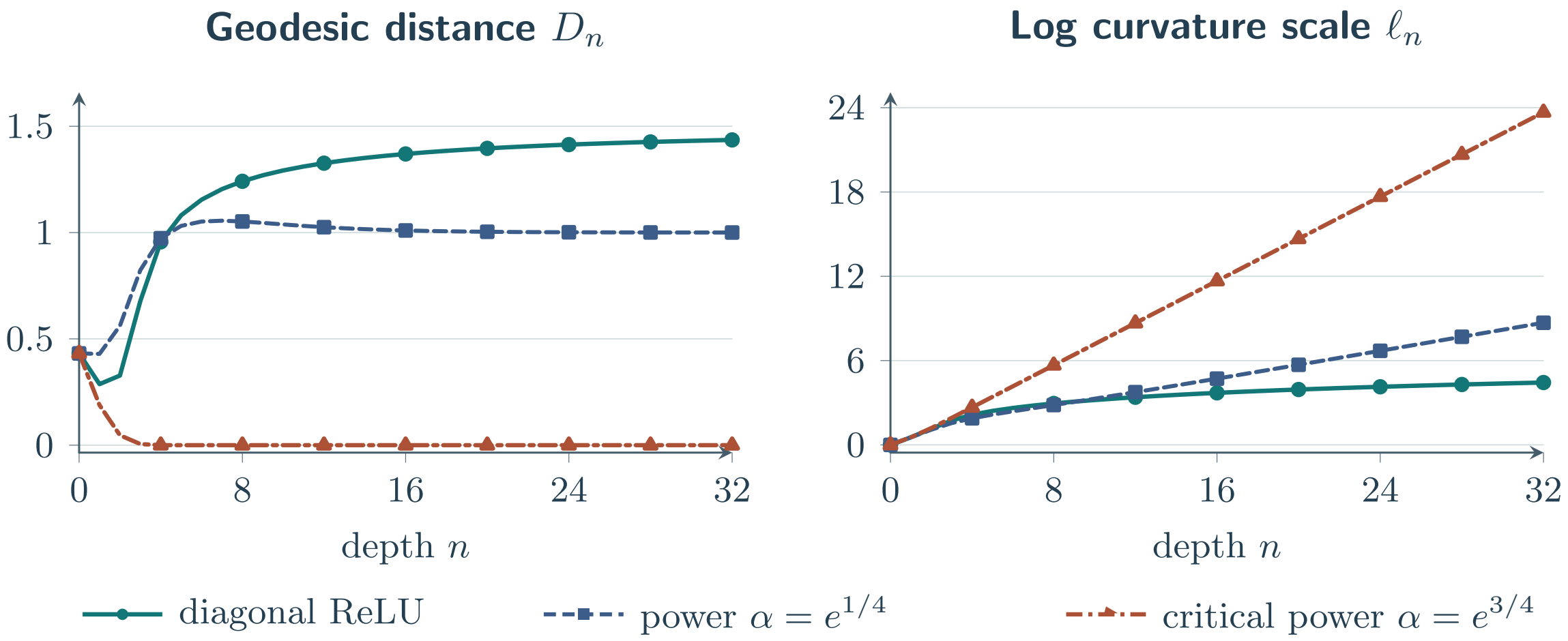
\caption{Three layers applied to the same pair $(1,0),(1,e^{-1})$, with
$\eta=1$, $\tau=3/4$, $\kappa_0=1$, and $\beta=1/2$ in the ReLU layer.
The left panel gives the geodesic distance at each depth. In the critical layer it
is already below $1.1\times10^{-7}$ at depth five. The right panel gives
$\ell_n=\log\sqrt{\kappa_n}$ for the same trajectories.
The distance limits follow from \eqref{eq:power-separation},
\eqref{eq:bounded-prefactor}, and \eqref{eq:bounded-relu}.}
\label{fig:bounded-traces}
\end{SFboundfigure}

\subsection{The geometry of features outside the feedback pair}\label{sub:bounded-population}

Although only two features enter the feedback rule, the resulting curvature determines the distances between every pair of features in the layer. We can therefore ask which features remain separated in the geometry selected by the observed pair. For points at large radius, the polar coordinate expansion of hyperbolic distance contains a logarithmic correction that depends on the angle between their rays \cite[Eq.~(6)]{krioukov}. In the power layer, this angle itself shrinks with depth. The exact hyperbolic law of cosines allows us to track the angular correction even at the threshold where the limiting distance vanishes.

\begin{theorem}\label{thm:bounded-population}
    Let $I\subset(0,\infty]$ be a finite set containing $\infty$ and a finite $a_\star$. For $a\in I$, the power layer gives the tangent features $v_n(a)=(1,e^{-a\alpha^n})$, $a<\infty,$ and $v_n(\infty)=(1,0).$ Use the pair $(a_\star,\infty)$ to update curvature. If $0<\log\alpha<\eta\tau$, assume $0<\eta\le1$ and put $y_*=\tau-(\log\alpha)/\eta$. Then we have
    \begin{equation}\label{eq:bounded-shared-scale}
        C=\lim_{n\to\infty}\frac{\sqrt{\kappa_n}}{\alpha^n}=\begin{cases}
            a_\star/(1-y_*),&\log\alpha<\eta\tau,\\
            K\in(0,a_\star],&\log\alpha=\eta\tau,\\
            0,&\log\alpha>\eta\tau,
        \end{cases}
    \end{equation}
    where $K$ is the prefactor in Theorem~\ref{thm:bounded-critical} for the observed pair. 
    
    Now let $D_n(a,b)$ denote the distance between the lifts $\E_{\kappa_n}v_n(a)$ and $\E_{\kappa_n}v_n(b)$. Then for distinct indices we have,
    \begin{equation}\label{eq:bounded-hierarchy}
        D_\infty(a,b):=\lim_{n\to\infty}D_n(a,b)=
        \begin{cases}
            2\bigl(1-\min(a,b)/C\bigr)_+, & C>0,\\
            0, & C=0,
        \end{cases}
    \end{equation}
    where $D_\infty$ is an ultrametric.
\end{theorem}

\begin{proof}

For the observed pair $(a_\star,\infty)$, we have $A_n/\alpha^n\to a_\star$ and $\rho_n\to1$. In the subcritical regime, Proposition~\ref{prop:distance} gives $\sqrt{\kappa_n}\rho_n/A_n\to(1-y_*)^{-1}$. Multiplying by $A_n/(\alpha^n\rho_n)$ yields the first line of \eqref{eq:bounded-shared-scale}. The critical and supercritical limits follow from \eqref{eq:bounded-prefactor}. In all three regimes we have, $\sqrt{\kappa_n}\to\infty$.

Now fix distinct indices $a,b\in I$, write $m_n=\alpha^n$ and $c=\min\{a,b\}$. Since the indices are distinct, $c$ is finite. For finite $a$, the vector $v_n(a)$ makes an angle $\arctan(e^{-a m_n})$ with the horizontal axis, while $v_n(\infty)$ lies on that axis. Since $\arctan x\sim x$ as $x\to0$, the smaller index determines the leading term in the angular separation. Thus the half-angle sine satisfies $\displaystyle s_n^{ab}\sim \tfrac12 e^{-c m_n}.$ The radial lengths also approach one, since $\sqrt{1+e^{-2a m_n}}=1+O(e^{-2a m_n})$ for finite $a$. Consequently, the mean radius satisfies $\rho_n^{ab}\to1$, and the relative radial imbalance, denoted by $b_n^{ab}$, is $O(e^{-2c m_n})$.

Set $z_n^{ab}=\sqrt{\kappa_n}\rho_n^{ab}$. Since $\rho_n^{ab}\to1$,
\eqref{eq:bounded-shared-scale} gives $z_n^{ab}/m_n\to C$, while $\sqrt{\kappa_n}\to\infty$ implies $z_n^{ab}\to\infty$. In particular, $z_n^{ab}=O(m_n)$. Together with the exponential decay of $b_n^{ab}$, this yields $b_n^{ab}z_n^{ab}\to0$.

To estimate the contribution of the radial imbalance in \eqref{eq:hinge}, observe that $0\leq\sqrt{u^2+v^2}-u\leq |v|$ for $u\geq0$. Thus omitting the imbalance term changes the square root by at most $\sqrt{1-(s_n^{ab})^2}\,\sinh(b_n^{ab}z_n^{ab})=o(1)$. Since $\asinh$ is $1$-Lipschitz, the resulting change in the numerator of \eqref{eq:hinge} is also $o(1)$. Moreover, $$\log\bigl(s_n^{ab}\sinh z_n^{ab}\bigr)=z_n^{ab}-c m_n+O(1).$$ Using $\asinh(e^x)=x_++O(1)$ uniformly in $x$, we therefore obtain $$\frac{D_n(a,b)}{2\rho_n^{ab}}=\frac{(z_n^{ab}-c m_n)_++O(1)}{z_n^{ab}}.$$ If $C>0$, the right-hand side converges to $(1-c/C)_+$. If $C=0$, then $z_n^{ab}=o(m_n)$, so the positive part vanishes for all sufficiently large $n$. The remaining error tends to zero because $z_n^{ab}\to\infty$. Since $\rho_n^{ab}\to1$, these two cases establish \eqref{eq:bounded-hierarchy}.

Finally, suppose $C>0$ and write $L(a)=2(1-a/C)_+$ for finite $a$, with $L(\infty)=0$. For distinct indices $a$ and $b$, \eqref{eq:bounded-hierarchy} gives $D_\infty(a,b)=\max\{L(a),L(b)\}$. Thus, for any three distinct indices $a,b,d$, $$D_\infty(a,b)=\max\{L(a),L(b)\}\leq \max\{L(a),L(b),L(d)\}=\max\{D_\infty(a,d),D_\infty(d,b)\}.$$ Since $D_\infty$ vanishes on the diagonal, this triangle inequality also holds when two or more indices coincide.

The same formula identifies the zero distance classes. For each finite $a$, the distance to the reference feature is $D_\infty(a,\infty)=L(a)$, which vanishes precisely when $a\geq C$. Thus the class containing $\infty$ is $I\cap[C,\infty]$. Every index $a<C$ forms a singleton class, since its distance to any other index is at least $L(a)>0$. It follows that $D_\infty$ induces an ultrametric on the quotient. If $C=0$, all distances vanish and the quotient reduces to a single point.
\end{proof}

\begin{example}
    Take $\eta=1$, $\tau=3/4$, $\alpha=e^{1/4}$, and $a_\star=1$. Then $y_*=1/2$, so \eqref{eq:bounded-shared-scale} gives $C=2$ for every $\kappa_0>0$. Since $5/2>C$, the feature indexed by $a=5/2$ merges with the reference feature $\infty$. The indices $3/2$, $1$, and $1/2$ lie below the threshold, and their limiting distances from the reference are $1/2$, $1$, and $3/2$, respectively. For any two distinct indices, the larger of their two distances from the reference gives their limiting separation. For instance, $D_\infty(3/2,1/2)=\max\{1/2,3/2\}=3/2$. Figure~\ref{fig:bounded-tree} shows all ten pairwise limits for these five features. 
    
    At the critical power $\log\alpha=\eta\tau$, the threshold becomes $C=K\leq a_\star$, so the observed feature $a_\star$ merges with the reference. Nevertheless, each feature indexed by $0<a<K$ remains at the same positive distance $2(1-a/K)$ from both members of the observed pair, by \eqref{eq:bounded-hierarchy}. In the critical example above, $K\simeq0.71973416$, so the feature indexed by $a=1/2$ remains at distance $2-1/K\simeq0.61060$ from each of them.  
\end{example}

\begin{SFboundfigure}
\resizebox{.94\linewidth}{!}{%
\begin{tikzpicture}[font=\small,text=sfInk,line cap=round,line join=round]
  \begin{scope}[x=1.81cm,y=1.56cm]
    \node[sf title] at (1.50,2.30) {Distance from the reference};
    \fill[sfPale] (2,0) rectangle (3.02,1.99);
    \foreach \yy/\yt in {0/0,.5/0.5,1/1,1.5/1.5,2/2}{
      \draw[sf guide] (0,\yy)--(3.02,\yy);
      \node[sf tick,anchor=east] at (-.055,\yy) {$\yt$};
    }
    \draw[sfInk!80,-stealth,line width=.55pt] (0,-.035)--(0,2.14);
    \draw[sfInk!80,-stealth,line width=.55pt] (-.035,0)--(3.14,0);
    \foreach \xx in {0,1,2,3}{
      \draw[sfInk!85] (\xx,0)--++(0,-.045);
      \node[sf tick,anchor=north] at (\xx,-.074) {$\xx$};
    }
    \draw[sfGrid!90!sfInk,dashed,line width=.48pt] (2,.02)--(2,1.99);
    \draw[sfBlue,line width=1.35pt] (0,2)--(2,0);
    \draw[sfTeal,line width=1.65pt] (2,0)--(3.02,0);
    \draw[sfBlue,fill=white,line width=.75pt] (0,2) circle[radius=1.8pt];
    \foreach \xx/\yy in {.5/1.5,1.5/.5}{
      \filldraw[fill=sfBlue,draw=white,line width=.55pt] (\xx,\yy) circle[radius=2.4pt];}
    \filldraw[fill=sfCopper,draw=white,line width=.55pt] (1,1) circle[radius=2.7pt];
    \filldraw[fill=sfTeal,draw=white,line width=.5pt] (2.5,0) circle[radius=2.55pt];
    \node[sf tick,text=sfCopper,anchor=west,fill=white,inner sep=1.2pt]
       at (1.07,1.08) {observed};
    \node[sf tick,align=center,text=sfTeal] at (2.51,1.03) {merges with\\the reference};
    \node[sf tick] at (1.52,-.51) {feature index $a=-\log t$};
  \end{scope}
  \begin{scope}[shift={(7.56cm,0)},x=1.03cm,y=1.56cm]
    \node[sf title] at (2.57,2.30) {Pairwise limits};
    \foreach \yy/\yt in {0/0,.5/0.5,1/1,1.5/1.5}{
      \draw[sf guide] (0,\yy)--(5.21,\yy);
      \node[sf tick,anchor=east] at (-.08,\yy) {$\yt$};
    }
    \draw[sfInk!80,-stealth,line width=.55pt] (0,-.035)--(0,2.14);
    \node[sf tick,anchor=west] at (.13,1.92) {limiting distance};
    \draw[sfTeal,line width=1.8pt] (.64,0)--(1.60,0);
    \draw[sf branch] (1.12,0)--(1.12,.5)--(2.67,.5)--(2.67,0);
    \draw[sf branch] (1.90,.5)--(1.90,1)--(3.75,1)--(3.75,0);
    \draw[sf branch] (2.82,1)--(2.82,1.5)--(4.90,1.5)--(4.90,0);
    \foreach \xx/\yy in {1.12/0,1.90/.5,2.82/1}{
      \filldraw[fill=sfInk,draw=white,line width=.4pt] (\xx,\yy) circle[radius=2pt];}
    \foreach \xx/\sym/\col in {.64/\infty/sfTeal,1.60/{5/2}/sfTeal,2.67/{3/2}/sfBlue,3.75/1/sfCopper,4.90/{1/2}/sfBlue}{
      \filldraw[fill=\col,draw=white,line width=.4pt] (\xx,0) circle[radius=2.25pt];
      \node[sf tick,anchor=north,text=\col] at (\xx,-.09) {$\sym$};}
    \node[sf tick] at (2.62,-.51) {feature index $a$};
  \end{scope}
\end{tikzpicture}%
}
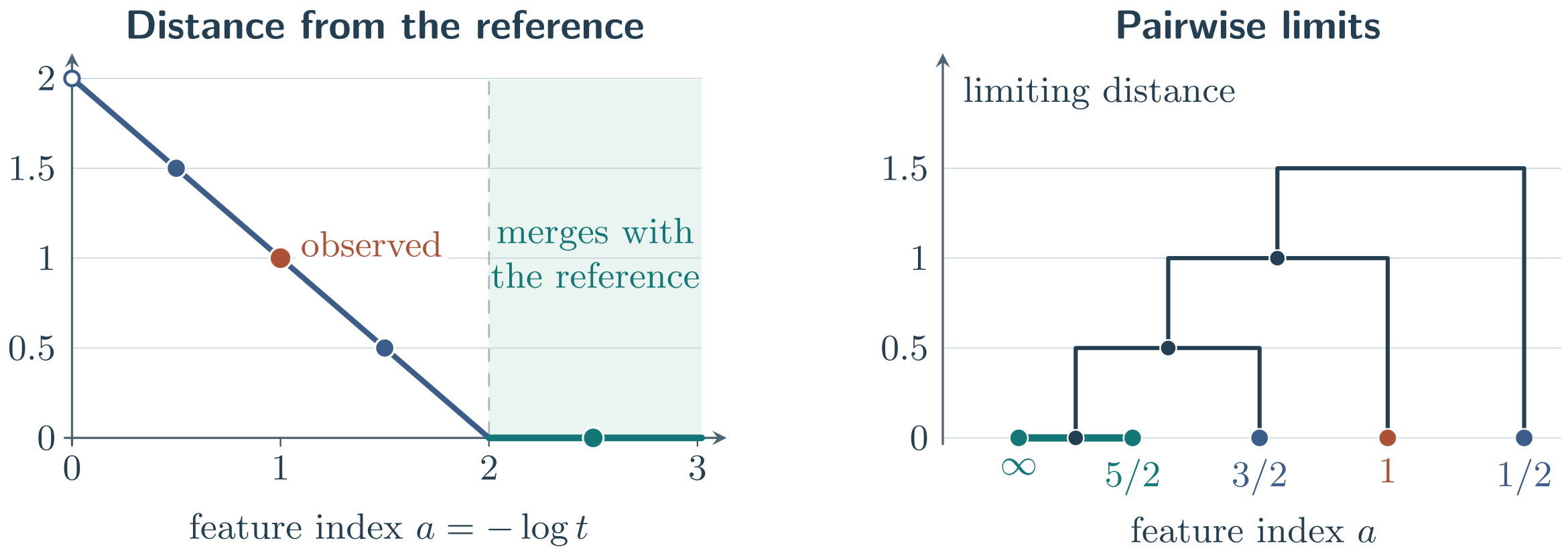
\caption{Limiting geometry for $C=2$. On the left, the shaded interval contains the features at zero limiting distance from $v_n(\infty)$ after lifting. The red point is the feature paired with the reference to update curvature. On the right, the height where two branches meet is their limiting distance. The pair $\infty,5/2$ meets at height zero.}
\label{fig:bounded-tree}
\end{SFboundfigure}


\endgroup
\SFfinish

\section{Equilibria, critical scales, and oscillations}\label{sec:equal}

Consider two equal radius features at a fixed angle, with $0<s=\sin(\theta/2)<\tau<1$. A shared tangent weight $T(u)=\ee^\lambda u$ gives $\rho_n=\rho_0\ee^{\lambda n}$. This is a homogeneous layer of either form in \eqref{eq:old}, using identity activation and, in the transposed form, $W=\ee^{\lambda/2}I$. Put $z_n=\sqrt{\kappa_n}\rho_n$, $x_n=\log z_n$, and define
\begin{equation}\label{eq:scalar}
    H_s(z)=\asinh(s\sinh z)/z,\qquad x_{n+1}=x_n+\lambda+\eta\{\tau-H_s(\ee^{x_n})\}.
\end{equation}
Here $L=\eta(s-\tau)<0<U=\eta(1-\tau)$. Theorem~\ref{thm:rate} gives the curvature exponent for every $\lambda$. The scalar equation also determines the profile at each critical value.

\begin{theorem}\label{thm:critical}
    For \eqref{eq:scalar}, the following limits hold for every $z_0>0$.
    \begin{enumerate}
        \item If $L<\lambda<U$ and $\eta(1-s)\le1$, then $z_n\to z_*$, the unique solution of $H_s(z_*)=\tau+\lambda/\eta$. In particular $\kappa_n\sim z_*^2/\rho_n^2$.
        \item At the lower and upper endpoints, respectively,
        \begin{equation}\label{eq:critical}
            \lambda=L:\quad \sqrt n\,z_n\longrightarrow \sqrt{\frac{3}{\eta s(1-s^2)}},\qquad \lambda=U:\quad \frac{z_n}{n}\longrightarrow \eta\log(1/s).
        \end{equation}
        These two limits hold for every $\eta>0$.
        \item For $\lambda<L$, $n^{-1}\log z_n\to\lambda-L<0$. For $\lambda>U$, $n^{-1}\log z_n\to\lambda-U>0$.
    \end{enumerate}
\end{theorem}

\begin{proof}
    Fix $0<s<1$ and write $h(z)=\asinh(s\sinh z)$, so that $H_s(z)=h(z)/z$. Differentiating gives $$h'(z)=\frac{s\cosh z}{(1+s^2\sinh^2 z)^{1/2}}, \qquad h''(z)=\frac{s(1-s^2)\sinh z}{(1+s^2\sinh^2 z)^{3/2}}.$$ Since $h''(z)>0$ for $z>0$ and $h(0)=0$, the secant slope $H_s(z)$ is strictly increasing and satisfies $s<H_s(z)<h'(z)<1$. In particular, its derivative with respect to the log radius satisfies $$0<\frac{d}{dx}H_s(\ee^x)=h'(\ee^x)-H_s(\ee^x)<1-s.$$ Under the gain condition in part~1, this bound makes the scalar map in \eqref{eq:scalar} increasing. Below its unique fixed point, the increment is positive, and monotonicity prevents an iterate from crossing the fixed point. The same reasoning applies above it, where the increment is negative. Thus the iterates approach a limit monotonically, and continuity identifies that limit with the fixed point.

    To determine the behavior at the two endpoints, we use the expansions
    \begin{align}
        H_s(z)&=s+a_s z^2+O_s(z^4), & a_s&=\tfrac16 s(1-s^2), & z&\to0, \label{eq:origin}\\
        H_s(z)&=1+\frac{\log s}{z}+O_s(\ee^{-2z}/z),&&& z&\to\infty. \label{eq:infty}
    \end{align}
    At $\lambda=L$, the increment in \eqref{eq:scalar} is strictly negative for every finite $x$. Hence $x_n$ decreases to $-\infty$, since any finite limit would be a fixed point. With $z_n=\ee^{x_n}$, \eqref{eq:origin} then gives $$x_{n+1}-x_n=-\eta a_s z_n^2+O_s(z_n^4).$$ Exponentiating this relation yields $$z_{n+1}^{-2}-z_n^{-2}=z_n^{-2}\bigl(\exp(-2(x_{n+1}-x_n))-1\bigr)\longrightarrow 2\eta a_s.$$ It follows by summation that $z_n\sim(2\eta a_s n)^{-1/2}$.

    At $\lambda=U$, the increment is strictly positive for every finite $x$, so the same fixed-point argument gives $x_n\uparrow\infty$. Using \eqref{eq:infty} in the update for $z_n$, we obtain $$z_{n+1}-z_n=z_n\bigl(\exp(\eta(1-H_s(z_n)))-1\bigr)\longrightarrow -\eta\log s.$$ Summation now gives $z_n\sim(-\eta\log s)n$, completing the proof of \eqref{eq:critical}. Finally, the rates outside $[L,U]$ follow by combining \eqref{eq:rate} with the radial growth rate.
\end{proof}

Large gains can preserve the mean separation while creating oscillation at every layer. At fixed physical radius a two cycle in $x$ is a two cycle of the sectional curvature itself.
\begin{proposition}\label{prop:cycle}
    Let $\lambda=0$ in \eqref{eq:scalar}, let $H_s(z_*)=\tau$, and set $D_*=h'(z_*)-\tau>0$. The fixed point is locally attracting for $0<\eta<2/D_*$. For $\eta>2/D_*$ it is repelling and the curvature map has an orbit of least period two.
\end{proposition}
\begin{proof}
    For the map $F(x)=x+\eta(\tau-H_s(\ee^x))$, the derivative at $x_*=\log z_*$ is $1-\eta D_*$. The derivative criterion gives the local claims. In the repelling case, $G(x)=F(F(x))-x$ vanishes at $x_*$ and $G'(x_*)=(1-\eta D_*)^2-1>0$. Hence $G<0$ immediately to its left. On the other hand $G(x)\to2\eta(\tau-s)>0$ as $x\to-\infty$. An intervening zero belongs to a two cycle because $x_*$ is the only fixed point.
\end{proof}

\section{When curvature also changes the feature map}\label{sec:coupled}

  \let\SsixIntro\relax
  \let\SsixFinish\relax
  \let\SsixPage\relax
  \newenvironment{SsixFigure}{\begin{figure}[!htbp]\centering}{\end{figure}}
\begingroup
\providecommand{\ee}{\mathrm e}
\definecolor{ssInk}{HTML}{253F51}
\definecolor{ssA}{HTML}{137775}
\definecolor{ssB}{HTML}{A84932}
\definecolor{ssPool}{HTML}{445D91}
\definecolor{ssGrid}{HTML}{BACBCC}
\definecolor{ssPaper}{HTML}{F0F6F4}
\tikzset{
 ss title/.style={font=\sffamily\small\bfseries,text=ssInk,align=center},
 ss note/.style={font=\footnotesize,text=ssInk,inner sep=1pt},
 ss edgeA/.style={draw=ssA,line width=1.12pt,line cap=round,line join=round},
 ss edgeB/.style={draw=ssB,line width=1.08pt,dash pattern=on 3.1pt off 1.4pt,line cap=round,line join=round},
 ss neutral/.style={draw=ssPool,line width=1.05pt,line cap=round,line join=round},
 ss guide/.style={draw=ssGrid,line width=.42pt,dash pattern=on 1.6pt off 1.5pt},
 ss fine/.style={draw=ssInk!70,line width=.55pt},
 ss amark/.style={circle,draw=white,fill=ssA,minimum size=4.8pt,inner sep=0pt,line width=.45pt},
 ss bmark/.style={rectangle,draw=white,fill=ssB,minimum size=4.5pt,inner sep=0pt,line width=.45pt},
 ss pmark/.style={circle,draw=white,fill=ssPool,minimum size=4.9pt,inner sep=0pt,line width=.45pt}}
\pgfplotsset{ss axis/.style={scale only axis,axis lines=left,
  tick align=outside,major tick length=2.25pt,tick style={ssInk!85},
  tick label style={font=\footnotesize,text=ssInk},
  label style={font=\footnotesize,text=ssInk},
  title style={font=\sffamily\small\bfseries,text=ssInk,yshift=.6mm},
  axis line style={draw=ssInk!85,line width=.5pt},
  ymajorgrids=true,grid style={draw=ssGrid!70,line width=.29pt},
  clip mode=individual,scaled ticks=false,enlargelimits=false,
  line join=round,line cap=round}}

\SsixIntro

The normalized distance $Y_n$ in \eqref{eq:feedback} can also control a weight shared by all tangent features. To study this coupling, we return to the equal-radius pair of Section~\ref{sec:equal} and use $Y_n$ to set the dilation factor in the tangent layer
    \begin{equation}\label{eq:gate}
        T_n(u)=\exp\{\xi(Y_n-\tau)\}\,u,\qquad \xi\geq0.
    \end{equation}
For fixed $Y_n$, this map is linear and positively homogeneous, and its positive scalar weight preserves the nonnegative coordinate cone. It also preserves the angle between the two features while multiplying their common radius by $\exp\{\xi(Y_n-\tau)\}$.

The radius and curvature updates thus use the same observation. When $\xi>0$, a separation above the target $\tau$ increases the common radius and decreases the curvature magnitude. Below the target, both changes reverse. Their combined effect is especially clear in the normalized radius $z_n=\sqrt{\kappa_n}\rho_n$. Multiplying the two update factors gives $$\frac{z_{n+1}}{z_n}=\exp\bigl\{(\xi-\eta)(Y_n-\tau)\bigr\}.$$ Thus the difference $\xi-\eta$ determines how the normalized radius responds to a deviation from the target. When the gains coincide, the two updates cancel exactly in $z_n$.

\Needspace{7\baselineskip}
\begin{theorem}\label{thm:gain}
    Let $0<s<\tau<1$, $z_0=\sqrt{\kappa_0}\rho_0$, and $H_s(z_*)=\tau$. Combine \eqref{eq:feedback} with \eqref{eq:gate}.
    \begin{enumerate}
        \item If $0<\eta-\xi\le1/(1-s)$, then $z_n\to z_*$ and
        \begin{equation}\label{eq:select}
            \kappa_n\longrightarrow \kappa_0(z_*/z_0)^{\,2\eta/(\eta-\xi)}.
        \end{equation}
        \item If $\eta=\xi$, then $z_n=z_0$ and $\kappa_n=\kappa_0\exp(2n\eta(\tau-H_s(z_0)))$.
        \item If $\xi>\eta$, the initial value $z_*$ is a threshold. At $z_0=z_*$ both states are constant. If $z_0<z_*$, then $z_n\to0$ and $n^{-1}\log(\kappa_n/\kappa_0)\to2\eta(\tau-s)$. If $z_0>z_*$, then $z_n\to\infty$ and $n^{-1}\log(\kappa_n/\kappa_0)\to-2\eta(1-\tau)$.
    \end{enumerate}
\end{theorem}
\begin{proof}
    Since $x_n=\ell_n+\log\rho_n$, we can combine the curvature update in \eqref{eq:feedback} with the radial update in \eqref{eq:gate}. Using $Y_n=H_s(\ee^{x_n})$, we obtain
    \begin{equation}\label{eq:gain-reduce}
        x_{n+1}-x_n=(\eta-\xi)\{\tau-H_s(\ee^{x_n})\}.
    \end{equation}
    Under the gain condition in part~1, Theorem~\ref{thm:critical} applies to \eqref{eq:gain-reduce} with effective gain $\eta-\xi>0$ and $\lambda=0$. Moreover, \eqref{eq:feedback} gives $$\ell_N-\ell_0=\frac{\eta}{\eta-\xi}(x_N-x_0).$$ Taking the limit in this identity yields \eqref{eq:select}. When $\eta=\xi$, equation~\eqref{eq:gain-reduce} instead gives $x_n=x_0$ at every depth. The observation is therefore constant, and summing \eqref{eq:feedback} gives $\ell_N=\ell_0+N\eta\{\tau-H_s(\ee^{x_0})\}$.

    It remains to consider $\eta<\xi$. Since $H_s$ is strictly increasing and $H_s(\ee^{x_*})=\tau$, the increment in \eqref{eq:gain-reduce} is negative below $x_*$ and positive above it. Thus an orbit starting below $x_*$ decreases, while one starting above $x_*$ increases. By continuity, any finite limit would have to be the fixed point $x_*$, yet each orbit moves away from it. Consequently, $x_n\to-\infty$ if $x_0<x_*$ and $x_n\to+\infty$ if $x_0>x_*$. The corresponding observations converge to $s$ and $1$, respectively. Taking Ces\`aro averages in \eqref{eq:feedback} therefore gives the two curvature rates $$\lim_{N\to\infty}\frac{1}{N}\log\frac{\kappa_N}{\kappa_0}=
    \begin{cases}
        2\eta(\tau-s), & x_0<x_*,\\
        2\eta(\tau-1), & x_0>x_*.
    \end{cases}
    $$ If $x_0=x_*$, then $Y_n=\tau$ at every depth and the curvature remains constant.
\end{proof}

In the first case of Theorem~\ref{thm:gain}, the selected curvature depends on the initial length scale even though the limiting ratio $Y_n$ is the same. Equal gains make this dependence particularly transparent, features and curvature can change at reciprocal rates while their dimensionless radius and their measured separation stay exactly constant.

\paragraph{What fixed gains preserve.}

Write $b_n=\log\rho_n$, so that $x_n=\ell_n+b_n$. Since the curvature update \eqref{eq:feedback} and the radial update \eqref{eq:gate} use the same observation $Y_n$, their increments satisfy $\ell_{n+1}-\ell_n=\eta(\tau-Y_n),$ $b_{n+1}-b_n=-\xi(\tau-Y_n).$ Multiplying the first increment by $\xi$ and the second by $\eta$ and adding gives zero. Thus the weighted sum $\xi\ell_n+\eta b_n=\xi\ell_0+\eta b_0$ is conserved at every depth.

When $a=\eta-\xi>0$, this conservation law determines how a change in $x_n$ is divided between log curvature radius parameter $\ell_n$ and log feature radius $b_n$. Indeed, combining the conserved sum with $x_N-x_0=(\ell_N-\ell_0)+(b_N-b_0)$ gives
\begin{equation}\label{eq:six-balance}
 \ell_N-\ell_0=\frac{\eta}{a}(x_N-x_0),\qquad
 b_N-b_0=-\frac{\xi}{a}(x_N-x_0).
\end{equation}
Because the cancellation holds separately at each depth, the layer may switch the observed pair from one step to the next. Equation~\eqref{eq:six-balance} still holds as long as both updates use the observation from the selected pair and the gains remain fixed.

The curvature selection formula \eqref{eq:select} holds throughout
$0<a(1-s)\le2$. Indeed, put $Q_s(x)=H_s(e^x)$ and $x_*=\log z_*$. Since $0<Q_s'(x)<1-s$, the map $F(x)=x+a(\tau-Q_s(x))$ satisfies $|F'(x)|<1$ at every finite $x$. The mean value theorem makes $[x_*-|x_0-x_*|,x_*+|x_0-x_*|]$ invariant. On this compact interval $\max|F'|<1$, so $x_n$ converges geometrically to $x_*$, and \eqref{eq:six-balance} gives \eqref{eq:select}.

\SsixPage
\subsection{Two observed edges in a shared layer}\label{sub:six-edges}

Consider a node with two neighbors. Hyperbolic graph convolution combines neighborhood aggregation with layerwise curvature \cite{chami}. Here we study how the choice of an observed edge affects curvature when its distance also controls a weight shared by all three features.

Suppose that the central node and its two neighbors have tangent features of common radius $\rho_n>0$. For each incident edge $i\in\{A,B\}$, let $\theta_i$ be the angle between the corresponding tangent vectors and set $s_i=\sin(\theta_i/2)$. Assume that $0<s_A<s_B<\tau<1$. Writing $x=\log(\sqrt{\kappa}\rho)$ for the log radius in curvature units, we obtain the normalized geodesic distance along edge $i$ from the equal radius formula, $$Q_i(x)=H_{s_i}(e^x)=\frac{\operatorname{arsinh}\bigl(s_i\sinh(e^x)\bigr)}{e^x}.$$

By the derivative estimate in the proof of Theorem~\ref{thm:critical}, $0<Q_i'(x)<1-s_i$. Since $Q_i$ increases from $s_i$ to $1$, there is a unique $\chi_i$ such that $Q_i(\chi_i)=\tau$. Moreover, the response increases strictly with $s_i$ at each fixed $x$, so $Q_A(\chi_B) <Q_B(\chi_B)=\tau$. It follows that $\chi_A>\chi_B$. Thus the narrower edge requires a larger radius in curvature units to reach the same target separation.

At depth $n$, the layer selects an edge $i=\omega_n\in\{A,B\}$, observes $Y_n=Q_i(x_n)$, and applies the dilation $T_n(u)=\exp\{\xi_i(Y_n-\tau)\}u$ to all three features. This common dilation preserves their angles and updates their common radius. For $0\leq\xi_i<\eta$, set $a_i=\eta-\xi_i$ and $w_i=\eta/a_i$. Combining the radial and curvature updates then gives
\begin{equation}\label{eq:six-switch}
    x_{n+1}=F_i(x_n)=x_n+a_i\{\tau-Q_i(x_n)\},\qquad \ell_{n+1}-\ell_n=w_i(x_{n+1}-x_n).
\end{equation}
A threshold rule, a prescribed schedule, or a random selection may determine which edge the layer observes. The estimates below apply along each realized sequence of choices.

\begin{example}
    Take $u^0_0=(1,0)$, $u^A_0=(\sqrt3/2,1/2)$, and $u^B_0=(0,1)$, with $\kappa_0=\eta=1$ and $\tau=3/4$. On these features the gate is $\operatorname{ReLU}(e^{\xi_i(Y_n-\tau)}I_2u)$. The edges subtend angles $30^\circ$ and $90^\circ$, giving $\chi_A\simeq1.687395$ and $\chi_B\simeq-0.085756$. For comparison, give both edges weight $1/2$ in every layer and use $\xi=1/2$. Then $Y_n=Q(x_n)=(Q_A(x_n)+Q_B(x_n))/2$. The scalar map $x\mapsto x+(\tau-Q(x))/2$ is increasing, and its increment has the sign of $x_{\rm pool}-x$, where $Q(x_{\rm pool})=\tau$. Thus every initial value converges to $x_{\rm pool}$. Figure~\ref{fig:six-edges} gives $e^{x_{\rm pool}}\simeq3.361330$. Equation~\eqref{eq:six-balance} then yields $\kappa_\infty=e^{4x_{\rm pool}}\simeq127.657$ and $\rho_\infty=e^{-x_{\rm pool}}\simeq0.297501$ for the stated initialization.    
\end{example}

\begin{SsixFigure}
\resizebox{.96\linewidth}{!}{%
\begin{tikzpicture}[line cap=round,line join=round,text=ssInk]
  \node[ss title] at (2.72,4.10) {Two observed edges};
  \begin{scope}[shift={(2.70,1.91)},scale=1.72]
    \pgfmathsetmacro{\ssR}{tanh(3.3613298361/2)}
    \fill[ssPaper] (0,0) circle[radius=1];
    \draw[ssInk!64,line width=.64pt] (0,0) circle[radius=1];
    \draw[ssGrid,densely dotted,line width=.45pt] (0,0) circle[radius=\ssR];
    \coordinate (pO) at (0,0);
    \coordinate (p0) at (35:\ssR);
    \coordinate (pA) at (65:\ssR);
    \coordinate (pB) at (125:\ssR);
    \foreach \P in {p0,pA,pB}{\draw[ssInk!46,line width=.50pt] (pO)--(\P);}
    \foreach \ang/\endname/\style in {65/pA/ss edgeA,125/pB/ss edgeB}{
      \pgfmathsetmacro{\ssMid}{(35+\ang)/2}
      \pgfmathsetmacro{\ssOff}{(1+\ssR^2)/(2*\ssR*cos((\ang-35)/2))}
      \pgfmathsetmacro{\ssCx}{\ssOff*cos(\ssMid)}
      \pgfmathsetmacro{\ssCy}{\ssOff*sin(\ssMid)}
      \pgfmathsetmacro{\ssArc}{sqrt(\ssOff^2-1)}
      \pgfmathsetmacro{\ssFrom}{atan2(\ssR*sin(35)-\ssCy,\ssR*cos(35)-\ssCx)}
      \pgfmathsetmacro{\ssTo}{atan2(\ssR*sin(\ang)-\ssCy,\ssR*cos(\ang)-\ssCx)}
      \pgfmathsetmacro{\ssSweep}{Mod(\ssTo-\ssFrom+540,360)-180}
      \draw[\style] (p0) arc[start angle=\ssFrom,delta angle=\ssSweep,radius=\ssArc];}
    \draw[ssA!90,line width=.60pt] (35:.30) arc[start angle=35,end angle=65,radius=.30];
    \draw[ssB!75,line width=.55pt] (35:.17) arc[start angle=35,end angle=125,radius=.17];
    \filldraw[fill=ssInk,draw=white,line width=.45pt] (pO) circle[radius=1.65pt];
    \filldraw[fill=ssInk,draw=white,line width=.48pt] (p0) circle[radius=2.2pt];
    \node[ss amark] at (pA) {};
    \node[ss bmark] at (pB) {};
    \node[ss note,below=2pt] at (pO) {$o$};
    \node[ss note,right=2.3pt] at (p0) {$X^0$};
    \node[ss note,above right=1.2pt,text=ssA] at (pA) {$X^A$};
    \node[ss note,above left=1.3pt,text=ssB] at (pB) {$X^B$};
  \end{scope}
  \begin{axis}[ss axis,name=reading,at={(6.16cm,.31cm)},anchor=south west,
    width=6.53cm,height=3.35cm,title={Normalized edge distance},
    xmin=-1.6,xmax=2.55,ymin=.20,ymax=1.005,
    xtick={-1,0,1,2},ytick={.25,.5,.75,1},
    yticklabels={$0.25$,$0.50$,$0.75$,$1$},
    xlabel={log dimensionless radius $x$}]
    \addplot[draw=ssInk!56,densely dotted,line width=.75pt] coordinates {(-1.6,.75)(2.55,.75)};
    \addplot[ss edgeA] coordinates {(-1.6,0.260460913) (-1.55,0.26063374) (-1.5,0.260824778) (-1.45,0.261035947) (-1.4,0.261269374) (-1.35,0.26152741) (-1.3,0.261812656) (-1.25,0.26212799) (-1.2,0.262476594) (-1.15,0.262861991) (-1.1,0.263288077) (-1.05,0.263759164) (-1,0.264280026) (-0.95,0.264855945) (-0.9,0.265492769) (-0.85,0.266196972) (-0.8,0.266975722) (-0.75,0.267836956) (-0.7,0.268789466) (-0.65,0.269842986) (-0.6,0.271008299) (-0.55,0.272297348) (-0.5,0.273723362) (-0.45,0.27530099) (-0.4,0.277046454) (-0.35,0.278977711) (-0.3,0.281114634) (-0.25,0.283479201) (-0.2,0.286095697) (-0.15,0.288990931) (-0.1,0.292194455) (-0.05,0.295738778) (0,0.299659574) (0.05,0.303995863) (0.1,0.308790137) (0.15,0.314088411) (0.2,0.319940154) (0.25,0.326398037) (0.3,0.33351744) (0.35,0.341355621) (0.4,0.349970442) (0.45,0.359418554) (0.5,0.369752912) (0.55,0.381019577) (0.6,0.393253768) (0.65,0.406475317) (0.7,0.420683809) (0.75,0.435853925) (0.8,0.451931725) (0.85,0.468832705) (0.9,0.486442411) (0.95,0.504620063) (1,0.523205137) (1.05,0.542026175) (1.1,0.560910634) (1.15,0.579694341) (1.2,0.598229309) (1.25,0.616389132) (1.3,0.634071702) (1.35,0.651199521) (1.4,0.667718145) (1.45,0.683593428) (1.5,0.698808174) (1.55,0.713358676) (1.6,0.727251479) (1.65,0.740500548) (1.7,0.753124928) (1.75,0.765146886) (1.8,0.776590511) (1.85,0.787480689) (1.9,0.797842393) (1.95,0.807700203) (2,0.817078015) (2.05,0.825998862) (2.1,0.83448483) (2.15,0.842557025) (2.2,0.850235578) (2.25,0.857539663) (2.3,0.86448753) (2.35,0.871096549) (2.4,0.877383244) (2.45,0.883363334) (2.5,0.889051771) (2.55,0.89446278)};
    \addplot[ss edgeB] coordinates {(-1.6,0.709491642) (-1.55,0.709740483) (-1.5,0.710015059) (-1.45,0.71031798) (-1.4,0.710652112) (-1.35,0.711020593) (-1.3,0.711426864) (-1.25,0.711874688) (-1.2,0.712368176) (-1.15,0.712911819) (-1.1,0.713510511) (-1.05,0.714169577) (-1,0.714894805) (-0.95,0.715692468) (-0.9,0.716569354) (-0.85,0.717532787) (-0.8,0.718590649) (-0.75,0.719751391) (-0.7,0.721024045) (-0.65,0.722418218) (-0.6,0.723944084) (-0.55,0.725612352) (-0.5,0.727434219) (-0.45,0.729421309) (-0.4,0.731585572) (-0.35,0.733939163) (-0.3,0.736494282) (-0.25,0.739262978) (-0.2,0.742256904) (-0.15,0.745487037) (-0.1,0.748963342) (-0.05,0.752694402) (0,0.756687003) (0.05,0.760945695) (0.1,0.765472337) (0.15,0.770265657) (0.2,0.775320836) (0.25,0.78062916) (0.3,0.786177777) (0.35,0.791949569) (0.4,0.797923202) (0.45,0.804073348) (0.5,0.8103711) (0.55,0.816784579) (0.6,0.823279698) (0.65,0.829821057) (0.7,0.836372902) (0.75,0.842900109) (0.8,0.849369104) (0.85,0.855748686) (0.9,0.862010701) (0.95,0.868130535) (1,0.874087414) (1.05,0.879864521) (1.1,0.885448944) (1.15,0.890831482) (1.2,0.896006337) (1.25,0.90097074) (1.3,0.905724527) (1.35,0.910269704) (1.4,0.914610027) (1.45,0.918750602) (1.5,0.922697534) (1.55,0.926457614) (1.6,0.930038066) (1.65,0.933446337) (1.7,0.936689929) (1.75,0.939776285) (1.8,0.94271269) (1.85,0.945506221) (1.9,0.9481637) (1.95,0.950691676) (2,0.953096417) (2.05,0.955383905) (2.1,0.957559846) (2.15,0.959629671) (2.2,0.961598553) (2.25,0.963471413) (2.3,0.965252933) (2.35,0.966947567) (2.4,0.968559553) (2.45,0.970092922) (2.5,0.971551507) (2.55,0.972938957)};
    \addplot[ss neutral] coordinates {(-1.6,0.484976277) (-1.55,0.485187112) (-1.5,0.485419918) (-1.45,0.485676964) (-1.4,0.485960743) (-1.35,0.486274002) (-1.3,0.48661976) (-1.25,0.487001339) (-1.2,0.487422385) (-1.15,0.487886905) (-1.1,0.488399294) (-1.05,0.488964371) (-1,0.489587416) (-0.95,0.490274207) (-0.9,0.491031062) (-0.85,0.49186488) (-0.8,0.492783185) (-0.75,0.493794174) (-0.7,0.494906755) (-0.65,0.496130602) (-0.6,0.497476192) (-0.55,0.49895485) (-0.5,0.500578791) (-0.45,0.50236115) (-0.4,0.504316013) (-0.35,0.506458437) (-0.3,0.508804458) (-0.25,0.511371089) (-0.2,0.5141763) (-0.15,0.517238984) (-0.1,0.520578899) (-0.05,0.52421659) (0,0.528173289) (0.05,0.532470779) (0.1,0.537131237) (0.15,0.542177034) (0.2,0.547630495) (0.25,0.553513599) (0.3,0.559847608) (0.35,0.566652595) (0.4,0.573946822) (0.45,0.581745951) (0.5,0.590062006) (0.55,0.598902078) (0.6,0.608266733) (0.65,0.618148187) (0.7,0.628528356) (0.75,0.639377017) (0.8,0.650650414) (0.85,0.662290695) (0.9,0.674226556) (0.95,0.686375299) (1,0.698646275) (1.05,0.710945348) (1.1,0.723179789) (1.15,0.735262911) (1.2,0.747117823) (1.25,0.758679936) (1.3,0.769898114) (1.35,0.780734612) (1.4,0.791164086) (1.45,0.801172015) (1.5,0.810752854) (1.55,0.819908145) (1.6,0.828644773) (1.65,0.836973443) (1.7,0.844907429) (1.75,0.852461585) (1.8,0.859651601) (1.85,0.866493455) (1.9,0.873003046) (1.95,0.87919594) (2,0.885087216) (2.05,0.890691383) (2.1,0.896022338) (2.15,0.901093348) (2.2,0.905917066) (2.25,0.910505538) (2.3,0.914870231) (2.35,0.919022058) (2.4,0.922971399) (2.45,0.926728128) (2.5,0.930301639) (2.55,0.933700868)};
    \draw[ss guide] (axis cs:1.21233668,.2)--(axis cs:1.21233668,.75);
    \node[ss pmark] at (axis cs:1.21233668,.75) {};
    \node[ss note,anchor=south west,fill=white,inner sep=.8pt] at (axis cs:-1.5,.755) {$\tau$};
  \end{axis}
  \begin{scope}[yshift=-.98cm]
    \draw[ss edgeA] (1.24,0)--(1.93,0);
    \node[ss note,anchor=west] at (2.04,0) {narrow edge $A$};
    \draw[ss edgeB] (5.04,0)--(5.73,0);
    \node[ss note,anchor=west] at (5.84,0) {wide edge $B$};
    \draw[ss neutral] (8.69,0)--(9.38,0);
    \node[ss note,anchor=west] at (9.50,0) {equal-weight mean};
  \end{scope}
\end{tikzpicture}%
}
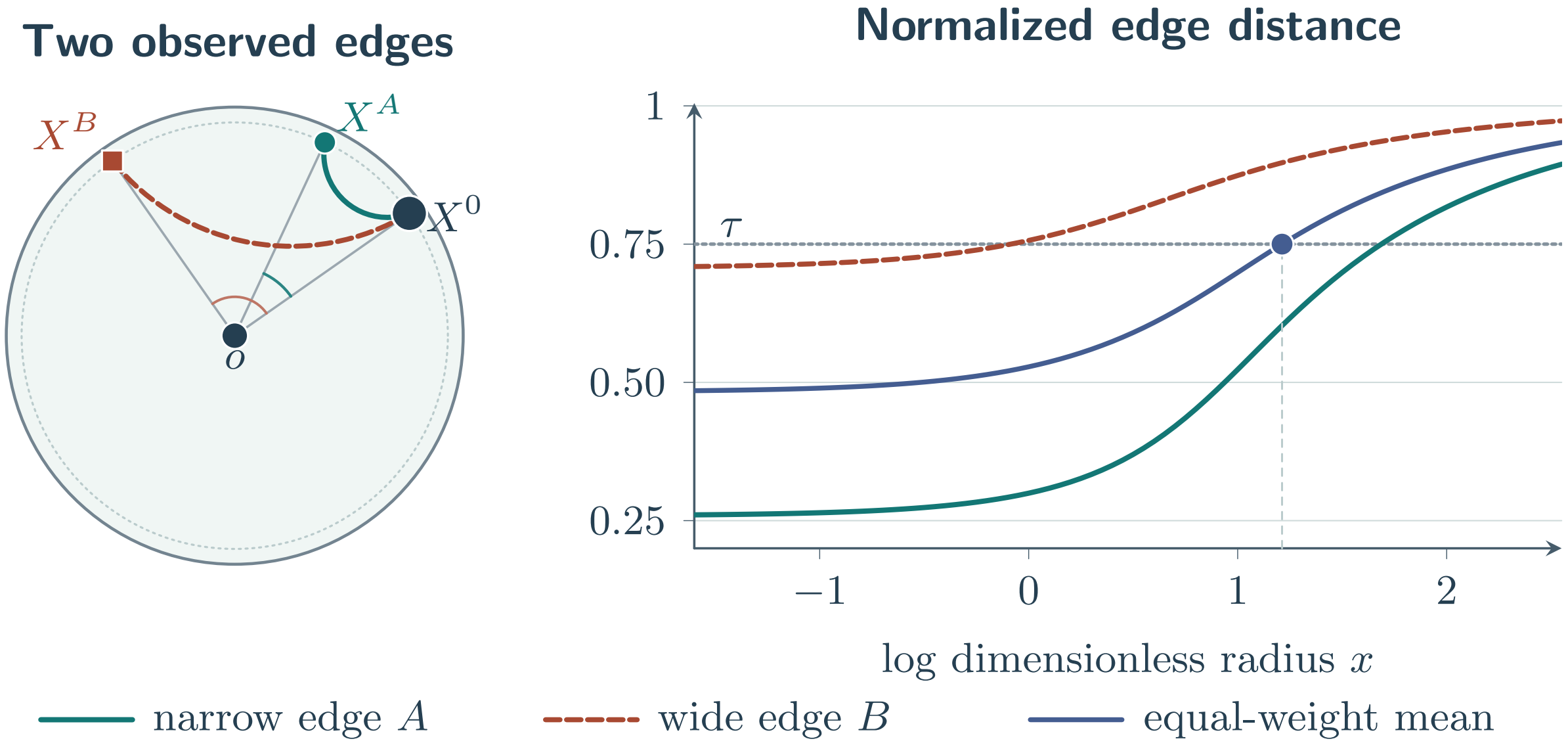
\caption{On the left, the three features are drawn at the pooled equilibrium in a normalized Poincar\'e disk, up to a common rotation. The dotted circle marks their common radius. The teal and red arcs are the geodesics used to compute the two observations. On the right, the mean reaches $\tau=3/4$ at $x_{\rm pool}\simeq1.21234$, marked by the blue dot.}
\label{fig:six-edges}
\end{SsixFigure}

\SsixPage
\subsection{Curvature growth and the number of switches}\label{sub:six-switches}

During a run of layers that observe the same edge $i$, each update moves $x_n$ toward that edge's equilibrium $\chi_i$. By \eqref{eq:six-switch}, the change in $\ell_n$ over the entire run is $w_i$ times the net displacement of $x_n$. A switch changes the equilibrium toward which $x_n$ moves. When $w_A\neq w_B$, it also changes the weight assigned to that displacement, so successive runs can produce a net drift in log curvature even as $x_n$ stays bounded. We relate this drift to the number of switches, including for sequences in which the frequencies of the two edges do not converge.

\begin{theorem} \label{thm:six-switch-count}
    Assume that the updates in \eqref{eq:six-switch} satisfy $a_i(1-s_i)\leq 2$ for $i\in\{A,B\}$. For $N\geq1$, let $$S_N=\#\{0\leq n<N-1:\omega_{n+1}\neq\omega_n\}$$ denote the number of switches among the first $N$ updates. Then, for each initial state, there is a compact interval that contains the entire trajectory $(x_n)$ for every switching schedule.
    
    If $\xi_A=\xi_B$, then $\kappa_n$ stays bounded above and bounded
    away from zero, uniformly over all schedules. If $\xi_A\neq\xi_B$, set $\sigma=\operatorname{sign}(\xi_A-\xi_B)$. Then there exist constants $c_1,c_2>0$ and $C_0\geq0$, independent of the schedule, such that for every $N\geq1$,
    \begin{equation}\label{eq:six-count}
        c_1 S_N-C_0\leq \sigma(\ell_N-\ell_0)\leq c_2 S_N+C_0.
    \end{equation}
    Consequently, if the schedule switches infinitely often, then $\kappa_N\to\infty$ when $\xi_A>\xi_B$ and $\kappa_N\to0$ when $\xi_A<\xi_B$. The frequency of switching determines whether this drift has an exponential rate bounded away from zero. In particular,
    if $\liminf_{N\to\infty}S_N/N>0$, then $$\liminf_{N\to\infty}\frac{\sigma}{N}\log\frac{\kappa_N}{\kappa_0}>0.$$ Furthermore, if $S_N=o(N)$, then $N^{-1}\log(\kappa_N/\kappa_0)\to0$, even when the schedule switches infinitely often.
\end{theorem}

\begin{proof}
    Set $h=\max_{i\in\{A,B\}}a_i$. Since $0\leq Q_i(x)\leq1$, each update changes $x$ by at most $h$. Moreover, both maps decrease $x$ when $x>\chi_A$ and increase it when $x<\chi_B$. It follows that the smallest interval $I$ containing both $x_0$ and $[\chi_B-h,\chi_A+h]$ is invariant under either map. In particular, $I$ contains every trajectory starting from $x_0$, independently of the switching schedule.

    The bound $0<Q_i'(x)<1-s_i$, together with $a_i(1-s_i)\leq2$, gives $|F_i'(x)|=|1-a_iQ_i'(x)|<1$. By compactness of $I$ and continuity of the derivatives, the two maps have a common Lipschitz constant $$ q=\max_{i\in\{A,B\}}\max_{x\in I}|1-a_iQ_i'(x)|<1.$$ If the gains are equal, then $w_A=w_B$, and \eqref{eq:six-balance} gives $\ell_N-\ell_0=w_A(x_N-x_0)$. The boundedness of $I$ therefore bounds $\kappa_N=e^{2\ell_N}$ above and away from zero, uniformly over all schedules.

    Now suppose that $\xi_A\neq\xi_B$. Set $$d=\chi_A-\chi_B>0,\qquad c_*=\frac{w_A-w_B}{2d},\qquad V(x)=w_Bx+c_*(x-\chi_B)^2.$$ At step $n$, let $i=\omega_n$ and denote the decrease in squared distance to the active equilibrium by $$E_n=(x_n-\chi_i)^2-(x_{n+1}-\chi_i)^2.$$ Since $F_i(\chi_i)=\chi_i$, the contraction estimate gives $|x_{n+1}-\chi_i|\leq q|x_n-\chi_i|$, and hence $E_n\geq(1-q^2)|x_n-\chi_i|^2$. The choice of $V$ relates this decrease to the curvature increment. Indeed, expanding the squares gives $$V(x_{n+1})-V(x_n)+c_*E_n=\bigl[w_B+2c_*(\chi_i-\chi_B)\bigr](x_{n+1}-x_n)=w_i(x_{n+1}-x_n).$$ By \eqref{eq:six-switch}, the last expression equals $\ell_{n+1}-\ell_n$. Summing over the first $N$ updates yields
    \begin{equation}\label{eq:six-energy}
        \ell_N-\ell_0=V(x_N)-V(x_0)+c_*\sum_{n=0}^{N-1}E_n.
    \end{equation}

To bound the sum from below, write $e_n=|x_n-\chi_{\omega_n}|$. Whenever $\omega_{n+1}\neq\omega_n$, the two active equilibria are a distance $d$ apart. Applying the triangle inequality through $x_{n+1}$ and then using the contraction estimate gives $$d\leq |x_{n+1}-\chi_{\omega_n}|+|x_{n+1}-\chi_{\omega_{n+1}}|\leq q e_n+e_{n+1}.$$ Thus Cauchy-Schwarz gives $e_n^2+e_{n+1}^2\geq d^2/(1+q^2)$ at every switch. When we sum over switches, each $e_n^2$ occurs at most twice. For the upper bound, observe that $E_n$ telescopes over each run because the active equilibrium remains fixed throughout that run. The contribution of a run is therefore at most $|I|^2$, where $|I|$ denotes the length of $I$. Since the first $N$ updates comprise $S_N+1$ runs, we obtain
\begin{equation}\label{eq:six-energy-bounds}
    \frac{(1-q^2)d^2}{2(1+q^2)}S_N\leq \sum_{n=0}^{N-1}E_n\leq |I|^2(S_N+1).
\end{equation}

Finally, $w_i=\eta/(\eta-\xi_i)$ is strictly increasing in $\xi_i$,
so $\operatorname{sign}(c_*)=\sigma$. Multiplying \eqref{eq:six-energy} by $\sigma$ gives the coefficient $|c_*|$ in front of the sum, while $V(x_N)-V(x_0)$ is bounded uniformly on $I$. Equation~\eqref{eq:six-energy-bounds} now gives \eqref{eq:six-count}. The claimed curvature rates follow from  $\log(\kappa_N/\kappa_0)=2(\ell_N-\ell_0)$.
\end{proof}

\begin{example}
    Let the two-sided schedule be stationary and ergodic. On the invariant interval $[\chi_B-h,\chi_A+h]$, the image of the interval under a backward composition of $k$ layers has diameter at most $q^k$ times its length, with $q<1$ as in the proof of Theorem~\ref{thm:six-switch-count}. They give a unique stationary shape $x_n^{\rm st}$, measurable from the past. Explicitly, the images of that interval under successively longer backward compositions are nested and have diameters tending to zero. Any forward initial state tracks this shape exponentially. Let $E_n^{\rm st}$ be the same squared distance decrease as in \eqref{eq:six-energy}, evaluated on this stationary orbit. It is bounded and ergodic. Its discrepancy from the decrease along a forward orbit is summable by contraction and Lipschitz continuity on a common compact interval. The pointwise ergodic theorem \cite{walters} applied to \eqref{eq:six-energy} gives the almost-sure limit $$\lim_{N\to\infty}\frac1N\log\frac{\kappa_N}{\kappa_0}=2c_*\,\mathbb E[E_0^{\mathrm{st}}].$$ If $\mathbb P(\omega_0\ne\omega_1)>0$ and the gains differ, the exponent has the strict sign in Theorem~\ref{thm:six-switch-count}, by applying \eqref{eq:six-energy-bounds} to the stationary orbit. For independent edge choices with $\mathbb P(A)=u\in(0,1)$, the switch density is $2u(1-u)$. For fixed unequal gains and fixed edges, \eqref{eq:six-count} therefore bounds the absolute exponent above and below by positive constant multiples of $u(1-u)$, uniformly in $u$.
\end{example}

\SsixPage
\subsection{Periodic switching and the curvature multiplier}\label{sub:six-periodic}

When the same sequence of edges repeats, the composition of the scalar updates over one period has a unique fixed point. Starting from this point and applying the updates in order gives the limiting periodic orbit of the log radius in curvature units. Summing the corresponding increments of $\ell_n$ along this orbit gives the limiting factor by which the curvature magnitude changes from one period to the next, since $\kappa_n=e^{2\ell_n}$.

\begin{proposition}\label{prop:six-period}
    Under the hypotheses of Theorem~\ref{thm:six-switch-count}, repeat the sequence $i_0,\ldots,i_{p-1}$. There is a unique periodic shape $\bar x_{j+1}=F_{i_j}(\bar x_j)$, $\bar x_p=\bar x_0$. Define the log curvature scale accumulated over one period by
    \begin{equation}\label{eq:six-gamma}
        \Gamma=\sum_{j=0}^{p-1}w_{i_j}(\bar x_{j+1}-\bar x_j).
    \end{equation}
    Then for every starting state and each phase $0\leq j<p$, there are constants $K_j,R_j>0$ such that
    \begin{equation}\label{eq:six-period-limits}
        e^{-2m\Gamma}\kappa_{mp+j}\longrightarrow K_j,\qquad e^{m\Gamma}\rho_{mp+j}\longrightarrow R_j,\qquad \sqrt{K_j}R_j=e^{\bar x_j}.
    \end{equation}
\end{proposition}
\begin{proof}
    Let $P=F_{i_{p-1}}\circ\cdots\circ F_{i_0}$ denote the return map over one period. Each factor maps the interval $I$ from the preceding proof into itself and has Lipschitz constant at most $q<1$ there. Thus $P$ is a contraction on $I$ with Lipschitz constant at most $q^p$. Its unique fixed point $\bar x_0$ generates the periodic orbit $$\bar x_{j+1}=F_{i_j}(\bar x_j),\qquad0\leq j<p,\qquad \bar x_p=\bar x_0.$$ This orbit is unique on the whole line. Indeed, if there were a second periodic orbit for the same schedule, we could enlarge $I$ to contain both orbits. The same derivative estimate would still make $P$ a contraction on the enlarged invariant interval.

    After $m$ periods and a further $j$ updates, contraction gives $$|x_{mp+j}-\bar x_j|\leq q^{mp+j}|x_0-\bar x_0|,\qquad 0\leq j<p.$$

    We can therefore sum \eqref{eq:six-switch} over one period and replace each displacement by its value on the periodic orbit to obtain $$\ell_{(m+1)p}-\ell_{mp}=\sum_{j=0}^{p-1}w_{i_j}(\bar x_{j+1}-\bar x_j)+O(q^{mp})=\Gamma+O(q^{mp}).$$ Since the errors are summable in $m$, the sequence $\ell_{mp}-m\Gamma$ converges. For each fixed phase $j$, the first $j$ increments of the next period also converge to their values on the periodic orbit. Hence $\ell_{mp+j}-m\Gamma$ has a finite limit at every phase. Together with $x_{mp+j}\to\bar x_j$, the identities $\kappa_n=e^{2\ell_n}$ and $\rho_n=e^{x_n-\ell_n}$ now give \eqref{eq:six-period-limits}.

    Finally, if the repeated sequence contains both edges, it has positive switch density. For unequal gains, applying \eqref{eq:six-count} at $N=mp$, dividing by $m$, and passing to the limit gives $\operatorname{sign}(\Gamma) =\operatorname{sign}(\xi_A-\xi_B)$. For equal gains, the weights $w_{i_j}$ coincide, so the sum defining $\Gamma$ telescopes to zero.
\end{proof}

\begin{example}
    Under strict alternation $ABAB\cdots$, let $\bar x_A$ and $\bar x_B$ denote the limiting states immediately before observing edges $A$ and $B$, respectively. Writing $\Delta=\bar x_B-\bar x_A$, the $A$-step changes the state by $\Delta$, and the $B$-step changes it by $-\Delta$. Hence \eqref{eq:six-gamma} gives $\Gamma=(w_A-w_B)\Delta.$ The sign of $\Delta$ follows from the decreases in squared distance to the two active equilibria. On the periodic orbit, their sum is $E_A+E_B=2(\chi_A-\chi_B)\Delta.$ Both terms are nonnegative by contraction, and they cannot both vanish because $\chi_A$ and $\chi_B$ are distinct. Since $\chi_A>\chi_B$, it follows that $\bar x_A<\bar x_B$ for either ordering of the gains, as well as when the gains coincide.

    To see how the shape can return to its initial value while curvature accumulates, write $\varepsilon_i=\tau-Q_i(\bar x_i)$ for the feedback error at phase $i$. Over one period, the shape increments cancel, so $a_A\varepsilon_A+a_B\varepsilon_B=0$. The curvature update assigns the same gain $\eta$ to both errors and therefore gives $\Gamma=\eta(\varepsilon_A+\varepsilon_B)$.

    For the ReLU network of Section~\ref{sub:six-edges}, the last two columns below give the limiting two-layer multipliers for the curvature magnitude $\kappa_n$ and the common radius $\rho_n$, respectively.
    $$\begin{array}{cc|rr|rcc}
        \xi_A & \xi_B & \bar x_A & \bar x_B & \Gamma & e^{2\Gamma} & e^{-\Gamma} \\ \hline
        0.75 & 0.25 & 0.75762 & 0.83556 &  0.20783 & 1.51538 & 0.81234 \\
        0.50 & 0.50 & 1.19621 & 1.27279 &  0       & 1       & 1       \\
        0.25 & 0.75 & 1.47706 & 1.52063 & -0.11618 & 0.79266 & 1.12320
    \end{array}$$

    Figure~\ref{fig:six-period} illustrates the first return map. The radius multiplier also determines how each edge's geodesic length changes over a period. Indeed, for an edge $i$ with nonzero angle, this length is $D_{i,n}=2\rho_n Q_i(x_n)$. At either fixed phase, $Q_i(x_n)$ converges to a positive limit, so $$\frac{D_{i,n+2}}{D_{i,n}}=\frac{\rho_{n+2}}{\rho_n}\frac{Q_i(x_{n+2})}{Q_i(x_n)}\longrightarrow e^{-\Gamma}.$$ Thus the normalized edge lengths approach a two periodic pattern, while their physical lengths inherit the same multiplier as the radius.    
\end{example}

\begin{SsixFigure}
\resizebox{.96\linewidth}{!}{%
\begin{tikzpicture}[text=ssInk,line join=round,line cap=round]
  \begin{scope}[shift={(.77cm,.18cm)},x=3.62cm,y=6.25cm]
    \node[ss title] at (.49,.65) {Return at a fixed shape};
    \draw[ss fine,-stealth] (-.16,-.016)--(1.24,-.016);
    \draw[ss fine,-stealth] (-.16,-.016)--(-.16,.579);
    \node[ss note,anchor=south west] at (-.155,.568) {$\ell-\ell_0$};
    \node[ss note,anchor=north] at (0,-.030) {$\bar x_A$};
    \node[ss note,anchor=north] at (1,-.030) {$\bar x_B$};
    \node[ss note,anchor=west] at (1.17,-.072) {$x$};
    \draw[ss guide] (0,.006)--(0,.469);
    \draw[ss guide] (1,.0)--(1,.526);
    \coordinate (s0) at (0,0);
    \coordinate (s1) at (1,.3117517898);
    \coordinate (s2) at (0,.2078345265);
    \coordinate (s3) at (1,.5195863163);
    \coordinate (s4) at (0,.4156690530);
    \fill[ssPool!6] (s0)--(s1)--(s2)--cycle;
    \draw[ss edgeA,opacity=.45] (s2)--(s3);
    \draw[ss edgeB,opacity=.55] (s3)--(s4);
    \draw[ss edgeA] (s0)--(s1);
    \draw[ss edgeB] (s1)--(s2);
    \draw[ss edgeA,-{Stealth[length=2.05mm]}] (.39,.121583)--(.55,.171463);
    \draw[draw=ssB,line width=.9pt,-{Stealth[length=2.05mm]}]
       (.67,.277459)--(.51,.260832);
    \draw[draw=ssA!62,line width=.8pt,-{Stealth[length=1.75mm]}]
       (.40,.332535)--(.57,.385533);
    \draw[draw=ssB!70,line width=.8pt,-{Stealth[length=1.75mm]}]
       (.67,.485295)--(.51,.468669);
    \node[ss amark] at (s0) {};
    \node[ss bmark] at (s1) {};
    \node[ss amark] at (s2) {};
    \node[ss bmark] at (s3) {};
    \node[ss amark] at (s4) {};
    \draw[draw=ssPool,{Stealth[length=1.4mm]}-{Stealth[length=1.4mm]},line width=.6pt]
       (-.076,.005)--(-.076,.2028);
    \node[ss note,text=ssPool,anchor=east,fill=white] at (-.079,.104) {$\Gamma$};
    \node[ss note,anchor=north west,text=ssA] at (.50,.134) {edge $A$};
    \node[ss note,anchor=south,text=ssB,fill=white,inner sep=.7pt] at (.51,.272)
       {edge $B$};
  \end{scope}
  \begin{axis}[ss axis,at={(6.87cm,.14cm)},anchor=south west,
    width=5.85cm,height=3.52cm,title={Curvature across repeated blocks},
    xmin=0,xmax=48,ymin=-3.7,ymax=12.6,xtick={0,12,24,36,48},ytick={-3,0,3,6,9,12},
    xlabel={block $m$ (depth $2m$)},ylabel={$\ell_{2m}-\ell_0$}]
    \addplot[ss edgeA,mark=*,mark repeat=6,mark size=1.3pt,mark options={fill=ssA,solid}]
       coordinates {(0,0) (1,0.433686588) (2,0.848482969) (3,1.24369266) (4,1.61923362) (5,1.9755894) (6,2.31370726) (7,2.63487123) (8,2.94057408) (9,3.23240377) (10,3.5119527) (11,3.78075173) (12,4.04022707) (13,4.29167612) (14,4.53625769) (15,4.77499216) (16,5.00876806) (17,5.23835243) (18,5.46440284) (19,5.68748004) (20,5.90806004) (21,6.1265456) (22,6.34327652) (23,6.55853885) (24,6.77257294) (25,6.98558046) (26,7.1977304) (27,7.40916425) (28,7.62000036) (29,7.83033768) (30,8.04025885) (31,8.24983293) (32,8.45911753) (33,8.66816076) (34,8.87700273) (35,9.08567692) (36,9.29421126) (37,9.50262901) (38,9.71094958) (39,9.91918917) (40,10.1273613) (41,10.3354771) (42,10.543546) (43,10.7515759) (44,10.9595732) (45,11.1675434) (46,11.375491) (47,11.5834197) (48,11.7913327)};
    \addplot[ss neutral,mark=diamond*,mark repeat=6,mark size=1.55pt,mark options={fill=ssPool,solid}]
       coordinates {(0,0) (1,0.422378293) (2,0.800005157) (3,1.12675232) (4,1.40013993) (5,1.62183023) (6,1.79716405) (7,1.93358262) (8,2.03881092) (9,2.11970662) (10,2.18186824) (11,2.22967837) (12,2.26650299) (13,2.29490899) (14,2.31685139) (15,2.33382126) (16,2.34695859) (17,2.35713724) (18,2.36502871) (19,2.37115014) (20,2.37590052) (21,2.37958813) (22,2.38245147) (23,2.38467523) (24,2.38640255) (25,2.38774441) (26,2.38878694) (27,2.38959696) (28,2.39022637) (29,2.39071546) (30,2.39109553) (31,2.39139088) (32,2.3916204) (33,2.39179878) (34,2.3919374) (35,2.39204513) (36,2.39212886) (37,2.39219393) (38,2.3922445) (39,2.3922838) (40,2.39231434) (41,2.39233808) (42,2.39235653) (43,2.39237087) (44,2.39238201) (45,2.39239067) (46,2.3923974) (47,2.39240263) (48,2.3924067)};
    \addplot[ss edgeB,mark=square*,mark repeat=6,mark size=1.25pt,mark options={fill=ssB,solid}]
       coordinates {(0,0) (1,0.409823883) (2,0.743975329) (3,0.986553359) (4,1.13487454) (5,1.20477324) (6,1.21876471) (7,1.19480752) (8,1.14495501) (9,1.0770882) (10,0.996446916) (11,0.906602693) (12,0.810046654) (13,0.708549684) (14,0.603389683) (15,0.495499572) (16,0.385566503) (17,0.274100058) (18,0.161480084) (19,0.0479908421) (20,-0.0661543096) (21,-0.180794867) (22,-0.29580988) (23,-0.411108086) (24,-0.526620559) (25,-0.642295198) (26,-0.758092602) (27,-0.87398296) (28,-0.989943711) (29,-1.10595777) (30,-1.22201222) (31,-1.33809725) (32,-1.45420544) (33,-1.57033119) (34,-1.68647024) (35,-1.80261935) (36,-1.9187761) (37,-2.03493863) (38,-2.15110554) (39,-2.26727576) (40,-2.3834485) (41,-2.49962315) (42,-2.61579923) (43,-2.73197641) (44,-2.84815442) (45,-2.96433306) (46,-3.08051217) (47,-3.19669164) (48,-3.31287138)};
  \end{axis}
  \begin{scope}[yshift=-1.05cm]
    \draw[ss edgeA] (.83,0)--(1.48,0); \node[ss amark] at (1.155,0) {};
    \node[ss note,anchor=west] at (1.59,0) {larger feature gain on $A$};
    \draw[ss neutral] (5.73,0)--(6.38,0);
    \fill[ssPool] (6.055,0) ++(0,1.8pt)--++(1.8pt,-1.8pt)--++(-1.8pt,-1.8pt)--++(-1.8pt,1.8pt)--cycle;
    \node[ss note,anchor=west] at (6.49,0) {equal gains};
    \draw[ss edgeB] (8.63,0)--(9.28,0); \node[ss bmark] at (8.955,0) {};
    \node[ss note,anchor=west] at (9.39,0) {larger feature gain on $B$};
  \end{scope}
\end{tikzpicture}%
}
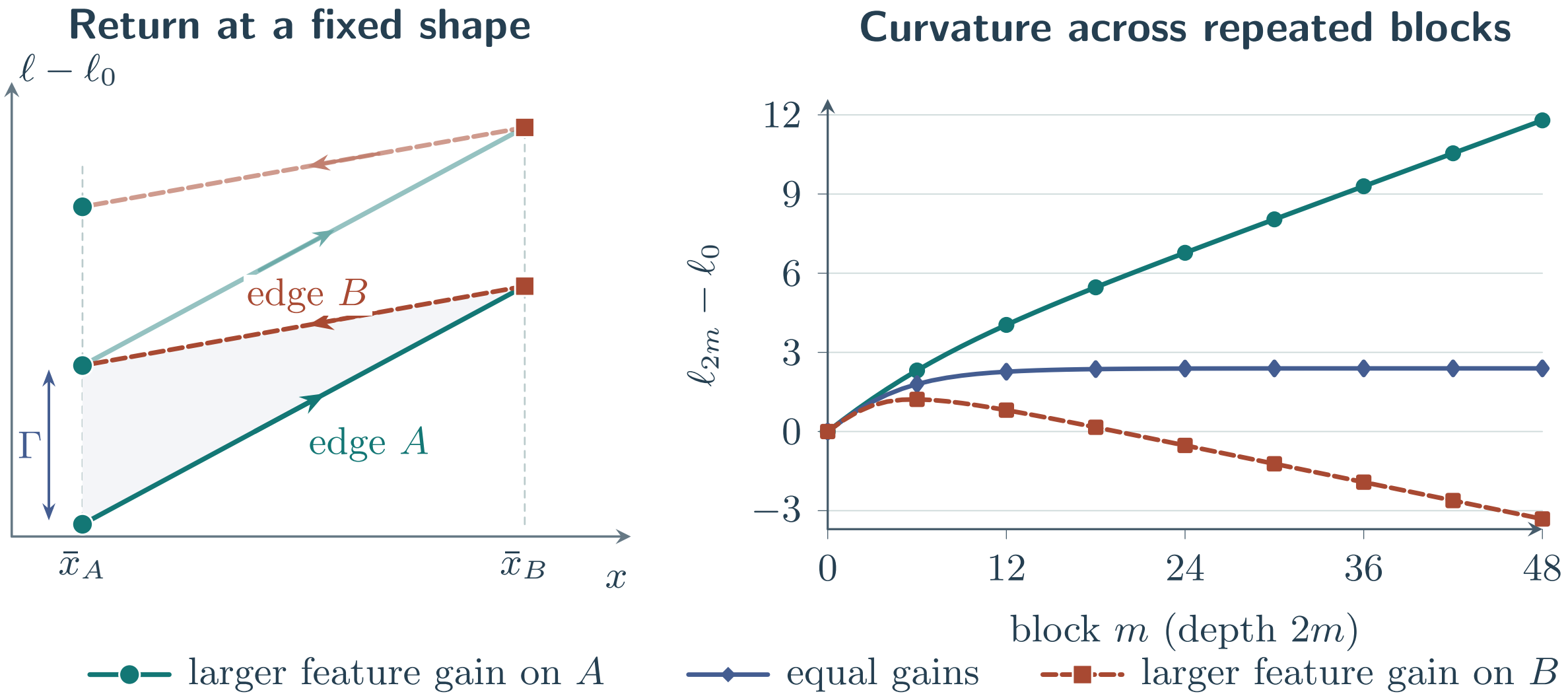
\caption{On the left, start on the periodic shape with $(\xi_A,\xi_B)= (0.75,0.25)$ and $\ell_0=0$. Each block returns to $\bar x_A$ and advances $\ell$ by $\Gamma\simeq0.20783$. The lighter segments show the next block. The right panel starts all three trajectories at $\rho_0=\kappa_0=1$ and records every second layer, including the transient.}\label{fig:six-period}
\end{SsixFigure}

\SsixPage
\subsection{Power-law curvature from sparse switching}\label{sub:six-sparse}

Under strict alternation, each pair of layers completes a period. If the run lengths double instead, the number of switches grows only logarithmically with depth. At the same time, each successive run brings the state closer to its active equilibrium, which allows us to compute the resulting power-law exponent.

\begin{corollary}\label{cor:six-sparse}
    Under the hypotheses of Theorem~\ref{thm:six-switch-count}, start with edge $A$ and alternate between $A$ and $B$ in runs of lengths $1,2,4,8,\ldots$. Then
    \begin{equation}\label{eq:six-power}
        \log\frac{\kappa_N}{\kappa_0}=\beta\log(N+1)+O(1),\qquad \beta=\frac{(w_A-w_B)(\chi_A-\chi_B)}{\log 2}.
    \end{equation}
    Consequently, $\kappa_N=\Theta((N+1)^\beta)$ and $\rho_N=\Theta((N+1)^{-\beta/2})$.
\end{corollary}

\begin{proof}
    Index the runs by $k=0,1,\ldots$ and write $N_k=2^k-1$ for the depth at which run $k$ begins. If edge $i$ is active during this run, then the contraction estimate on $I$ gives $$|x_{N_{k+1}}-\chi_i|\leq q^{2^k}|x_{N_k}-\chi_i|\leq |I|q^{2^k}.$$ Moreover, summing \eqref{eq:six-switch} over the run gives the exact increment $\ell_{N_{k+1}}-\ell_{N_k}=w_i(x_{N_{k+1}}-x_{N_k}).$ Apart from the initial pair of runs, each $A$-run starts near $\chi_B$ and ends near $\chi_A$, and the following $B$-run makes the reverse displacement. A complete $A,B$ pair therefore contributes $(w_A-w_B)(\chi_A-\chi_B)$ to $\ell$, up to errors whose total is bounded because $\sum_{k\geq0}q^{2^k}<\infty$. The initial pair also contributes only a bounded error.

    By depth $N$, the number of complete pairs is $\tfrac12\log_2(N+1)+O(1)$. The remaining updates occupy at most two runs, so their total contribution to $\ell_N-\ell_0$ is bounded in absolute value by $2|I|\max_i w_i$. Hence $$\ell_N-\ell_0=\tfrac12(w_A-w_B)(\chi_A-\chi_B)\log_2(N+1)+O(1).$$ Since $\log(\kappa_N/\kappa_0)=2(\ell_N-\ell_0)$, this proves \eqref{eq:six-power}. Finally, $\rho_N=e^{x_N}/\sqrt{\kappa_N}$, and $x_N\in I$ bounds $e^{x_N}$ above and away from zero. The claimed radius estimate follows.
\end{proof}

For the first gain assignment in the table, the exponent in \eqref{eq:six-power} is $\beta\simeq6.82164$. Exchanging the gains
reverses its sign, giving $\beta\simeq-6.82164$.
Figure~\ref{fig:six-sparse} uses the same weights and initial state
as Figure~\ref{fig:six-period}. Changing only the switching schedule
from strict alternation to doubling runs changes the curvature law
from exponential to polynomial growth or decay.

\begin{SsixFigure}
\resizebox{.96\linewidth}{!}{%
\begin{tikzpicture}[line join=round,line cap=round,text=ssInk]
  \begin{axis}[ss axis,at={(0cm,0cm)},anchor=south west,width=5.98cm,height=3.00cm,
    title={Shape within each run},xmin=0,xmax=8,ymin=-.21,ymax=1.97,
    xtick={0,2,4,6,8},ytick={-.0857555,.5,1,1.687395},
    yticklabels={$\chi_B$,$0.5$,$1$,$\chi_A$},
    xlabel={$\log_2(n+1)$},ylabel={$x_n$}]
    \foreach \lo in {0,2,4,6}{
      \edef\ssBand{\noexpand\path[fill=ssA!6] (axis cs:\lo,-.206) rectangle
        (axis cs:\number\numexpr\lo+1\relax,1.965);}\ssBand}
    \foreach \lo in {1,3,5,7}{
      \edef\ssBand{\noexpand\path[fill=ssB!5] (axis cs:\lo,-.206) rectangle
        (axis cs:\number\numexpr\lo+1\relax,1.965);}\ssBand}
    \draw[draw=ssA!55,line width=.5pt,densely dashed] (axis cs:0,1.687395)--(axis cs:8,1.687395);
    \draw[draw=ssB!65,line width=.5pt,densely dashed] (axis cs:0,-.0857555)--(axis cs:8,-.0857555);
    \addplot[ss neutral] coordinates {(0,0) (1,0.112585106) (1.5849625,0.100094728) (2,0.088483853) (2.3219281,0.199073113) (2.5849625,0.30661653) (2.8073549,0.410488492) (3,0.510018127) (3.169925,0.46378219) (3.3219281,0.4219353) (3.4594316,0.383984396) (3.5849625,0.349492443) (3.7004397,0.318074999) (3.8073549,0.289395336) (3.9068906,0.263159089) (4,0.239109004) (4.0874628,0.345374759) (4.169925,0.447725051) (4.2479275,0.545482598) (4.3219281,0.637992016) (4.3923174,0.724689619) (4.4594316,0.805175328) (4.523562,0.879264175) (4.5849625,0.94699871) (4.6438562,1.00861977) (4.7004397,1.06451031) (4.7548875,1.11513343) (4.8073549,1.16098001) (4.857981,1.20253234) (4.9068906,1.24024258) (4.9541963,1.27452261) (5,1.30574096) (5.0443941,1.18854825) (5.0874628,1.07991852) (5.129283,0.979996096) (5.169925,0.888702407) (5.2094534,0.805746857) (5.2479275,0.730666259) (5.2854022,0.662880277) (5.3219281,0.601748323) (5.357552,0.546617432) (5.3923174,0.496856633) (5.4262648,0.451878066) (5.4594316,0.411147499) (5.4918531,0.374187457) (5.523562,0.340575772) (5.5545889,0.309941621) (5.5849625,0.281960441) (5.6147098,0.256348568) (5.6438562,0.232858064) (5.6724253,0.211271973) (5.7004397,0.191400099) (5.7279205,0.173075323) (5.7548875,0.15615041) (5.7813597,0.140495286) (5.8073549,0.125994698) (5.83289,0.11254623) (5.857981,0.100058608) (5.882643,0.0884502581) (5.9068906,0.0776480685) (5.9307373,0.0675863393) (5.9541963,0.0582058775) (5.9772799,0.0494532198) (6,0.0412799636) (6.0223678,0.152977993) (6.0443941,0.26187276) (6.0660892,0.367366117) (6.0874628,0.468801922) (6.1085245,0.565502414) (6.129283,0.656825412) (6.1497471,0.742236159) (6.169925,0.82137688) (6.1898246,0.894111181) (6.2094534,0.96052719) (6.2288187,1.02090098) (6.2479275,1.07563748) (6.2667865,1.12520951) (6.2854022,1.17010863) (6.3037807,1.2108121) (6.3219281,1.24776412) (6.33985,1.28136747) (6.357552,1.3119816) (6.3750394,1.33992434) (6.3923174,1.36547544) (6.4093909,1.38888063) (6.4262648,1.4103558) (6.4429435,1.43009085) (6.4594316,1.44825318) (6.4757334,1.46499071) (6.4918531,1.48043452) (6.5077946,1.4947011) (6.523562,1.50789429) (6.5391588,1.5201069) (6.5545889,1.53142211) (6.5698556,1.54191469) (6.5849625,1.55165204) (6.5999128,1.560695) (6.6147098,1.56909868) (6.6293566,1.57691309) (6.6438562,1.58418369) (6.6582115,1.59095188) (6.6724253,1.59725548) (6.6865005,1.60312905) (6.7004397,1.60860421) (6.7142455,1.61371001) (6.7279205,1.61847309) (6.741467,1.62291794) (6.7548875,1.62706715) (6.7681843,1.63094151) (6.7813597,1.63456021) (6.7944159,1.63794098) (6.8073549,1.64110021) (6.820179,1.64405307) (6.83289,1.6468136) (6.8454901,1.64939484) (6.857981,1.65180884) (6.8703647,1.65406684) (6.882643,1.65617923) (6.8948178,1.6581557) (6.9068906,1.66000524) (6.9188632,1.66173622) (6.9307373,1.66335644) (6.9425145,1.66487315) (6.9541963,1.66629311) (6.9657843,1.66762263) (6.9772799,1.66886757) (6.9886847,1.67003342) (7,1.67112528) (7.0112273,1.53249796) (7.0223678,1.40112627) (7.033423,1.27759717) (7.0443941,1.16238178) (7.0552824,1.05578243) (7.0660892,0.957892122) (7.0768156,0.868580553) (7.0874628,0.787512422) (7.0980321,0.71419192) (7.1085245,0.648019739) (7.1189411,0.588348576) (7.129283,0.534528047) (7.1395514,0.485935808) (7.1497471,0.441995917) (7.1598713,0.402187335) (7.169925,0.366045768) (7.1799091,0.33316146) (7.1898246,0.303174878) (7.1996723,0.275771499) (7.2094534,0.250676457) (7.2191685,0.227649463) (7.2288187,0.206480174) (7.2384047,0.1869841) (7.2479275,0.168999035) (7.2573878,0.152381986) (7.2667865,0.137006538) (7.2761244,0.122760605) (7.2854022,0.109544517) (7.2946207,0.0972693889) (7.3037807,0.0858557266) (7.312883,0.0752322401) (7.3219281,0.0653348264) (7.3309169,0.0561056968) (7.33985,0.0474926273) (7.3487282,0.0394483118) (7.357552,0.0319298029) (7.3663222,0.024898027) (7.3750394,0.0183173633) (7.3837043,0.0121552752) (7.3923174,0.0063819895) (7.4008794,0.00097021427) (7.4093909,-0.00410510923) (7.4178525,-0.00886702506) (7.4262648,-0.0133367559) (7.4346282,-0.0175338743) (7.4429435,-0.0214764549) (7.4512111,-0.02518121) (7.4594316,-0.0286636105) (7.4676056,-0.0319379941) (7.4757334,-0.0350176625) (7.4838158,-0.0379149687) (7.4918531,-0.0406413953) (7.4998459,-0.0432076256) (7.5077946,-0.0456236077) (7.5156998,-0.0478986121) (7.523562,-0.0500412851) (7.5313815,-0.052059696) (7.5391588,-0.0539613809) (7.5468945,-0.0557533827) (7.5545889,-0.0574422868) (7.5622424,-0.059034255) (7.5698556,-0.0605350552) (7.5774288,-0.06195009) (7.5849625,-0.0632844217) (7.592457,-0.0645427963) (7.5999128,-0.0657296649) (7.6073303,-0.0668492039) (7.6147098,-0.0679053336) (7.6220518,-0.0689017347) (7.6293566,-0.069841865) (7.6366246,-0.0707289729) (7.6438562,-0.071566112) (7.6510517,-0.0723561531) (7.6582115,-0.0731017957) (7.6653359,-0.0738055796) (7.6724253,-0.0744698941) (7.6794801,-0.075096988) (7.6865005,-0.0756889782) (7.693487,-0.0762478577) (7.7004397,-0.0767755034) (7.7073591,-0.077273683) (7.7142455,-0.0777440618) (7.7210992,-0.078188209) (7.7279205,-0.0786076031) (7.7347096,-0.0790036376) (7.741467,-0.0793776262) (7.7481928,-0.0797308072) (7.7548875,-0.0800643483) (7.7615512,-0.0803793504) (7.7681843,-0.0806768519) (7.7747871,-0.0809578321) (7.7813597,-0.0812232147) (7.7879026,-0.0814738714) (7.7944159,-0.081710624) (7.8008999,-0.0819342485) (7.8073549,-0.0821454767) (7.8137812,-0.0823449994) (7.820179,-0.0825334683) (7.8265485,-0.0827114988) (7.83289,-0.0828796715) (7.8392038,-0.0830385344) (7.8454901,-0.0831886049) (7.851749,-0.0833303716) (7.857981,-0.0834642953) (7.8641861,-0.0835908115) (7.8703647,-0.0837103311) (7.8765169,-0.0838232423) (7.882643,-0.0839299113) (7.8887432,-0.0840306843) (7.8948178,-0.0841258878) (7.9008668,-0.0842158305) (7.9068906,-0.0843008037) (7.9128893,-0.0843810825) (7.9188632,-0.0844569268) (7.9248125,-0.084528582) (7.9307373,-0.0845962799) (7.9366379,-0.0846602394) (7.9425145,-0.0847206672) (7.9483672,-0.0847777587) (7.9541963,-0.0848316984) (7.9600019,-0.0848826604) (7.9657843,-0.0849308094) (7.9715436,-0.0849763007) (7.9772799,-0.0850192813) (7.9829936,-0.08505989) (7.9886847,-0.0850982576) (7.9943534,-0.085134508) (8,-0.0851687581)};
    \foreach \pos/\letter/\col in {.5/A/ssA,1.5/B/ssB,2.5/A/ssA,3.5/B/ssB,4.5/A/ssA,5.5/B/ssB,6.5/A/ssA,7.5/B/ssB}{
      \edef\ssWord{\noexpand\node[font=\noexpand\scriptsize,text=\col] at
             (axis cs:\pos,1.82) {\letter};}\ssWord}
  \end{axis}
  \begin{axis}[ss axis,at={(7.40cm,0cm)},anchor=south west,width=5.98cm,height=3.00cm,
    title={Curvature at the ends of runs},xmin=0,xmax=18.55,ymin=-1.7,ymax=72.8,
    xtick={0,4,8,12,16,18},ytick={0,20,40,60},
    xlabel={$\log_2(N+1)$},ylabel={$\log(\kappa_N/\kappa_0)$}]
    \addplot[ss edgeA,mark=*,mark size=1.5pt,mark options={fill=ssA,solid}]
       coordinates {(1,0.900680852) (3,4.20868503) (5,12.0193163) (7,21.6861829) (9,31.1832406) (11,40.6400428) (13,50.0968448) (15,59.5536468) (17,69.0104489)};
    \addplot[ss edgeB,mark=square*,mark size=1.4pt,mark options={fill=ssB,solid}]
       coordinates {(2,0.836410842) (4,3.48626071) (6,8.64742034) (8,17.0027321) (10,26.4548398) (12,35.9116418) (14,45.3684438) (16,54.8252458) (18,64.2820479)};
    \draw[ssInk!75,line width=.52pt] (axis cs:11,8)--(axis cs:16,31.642);
    \draw[ss guide] (axis cs:11,8)--(axis cs:16,8)--(axis cs:16,31.642);
    \node[ss note,anchor=east,fill=white,inner sep=.7pt] at (axis cs:15.8,6.5)
       {slope $\beta\log2$};
  \end{axis}
  \begin{scope}[yshift=-1.16cm]
    \draw[ss edgeA] (3.53,0)--(4.19,0);\node[ss amark] at (3.86,0) {};
    \node[ss note,anchor=west] at (4.31,0) {end of an $A$-run};
    \draw[ss edgeB] (7.61,0)--(8.27,0);\node[ss bmark] at (7.94,0) {};
    \node[ss note,anchor=west] at (8.39,0) {end of a $B$-run};
  \end{scope}
\end{tikzpicture}%
}
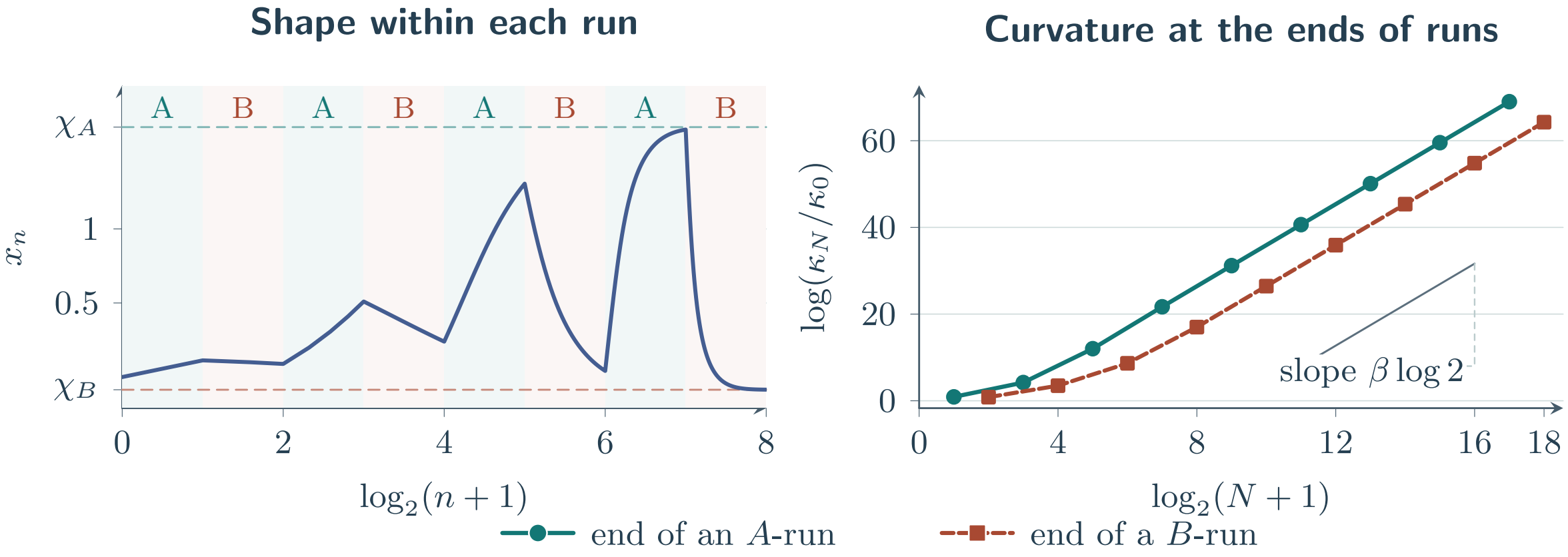
\caption{The ReLU gate with $(\xi_A,\xi_B)=(0.75,0.25)$ and doubling run lengths.
Each colored band on the left spans one run. As runs lengthen, the shape comes
closer to the corresponding single-edge equilibrium. The right panel records
the state at $N=2^k-1$. The slope guide is $\beta\log2\simeq4.7284$ in the
plotted coordinates, as predicted by \eqref{eq:six-power}.}
\label{fig:six-sparse}
\end{SsixFigure}


\endgroup
\SsixFinish

  \let\SsevenPage\relax
  \let\SsevenFinish\relax
  \newenvironment{SsevenFigure}{\begin{figure}[!htbp]\centering}{\end{figure}}
  \newenvironment{SsevenTable}{\begin{table}[!htbp]\centering\small}{\end{table}}
\begingroup
\definecolor{SsevenBlue}{HTML}{294C6A}
\definecolor{SsevenTeal}{HTML}{007D75}
\definecolor{SsevenCopper}{HTML}{A64725}
\definecolor{SsevenIvory}{HTML}{F8F6EC}
\definecolor{SsevenInk}{HTML}{243B4B}
\definecolor{SsevenDeep}{HTML}{006D69}
\pgfplotsset{SsevenAxis/.style={axis lines=left,tick align=outside,
  tick label style={font=\scriptsize},label style={font=\small},
  legend style={font=\scriptsize,draw=none,fill=white,inner sep=1.5pt},
  grid=major,grid style={gray!16},axis line style={SsevenInk!80},
  line join=round,scaled ticks=false}}
  
\section{Numerical checks}\label{sec:numerical}

At each layer, a single observed pair determines the curvature update. We first test the predicted curvature growth rate on networks with known feature trajectories. We then examine how the curvature selected by the observed pair affects the remaining entries of the distance matrix. Next, we vary the order in which edges are observed and measure the resulting curvature drift. Finally, we test whether edge angles measured on one sample predict the direction of drift on a second sample.

Throughout this section, $\kappa_n>0$ denotes the magnitude of the sectional curvature at depth $n$, and $\ell_n=\tfrac12\log\kappa_n$. For the pair observed at that depth, $Y_n$ is the geodesic distance between the two features divided by the sum of their distances from the basepoint. The update $\ell_{n+1}-\ell_n=\eta(\tau-Y_n)$ therefore increases the curvature magnitude when the normalized distance falls below the target $\tau$ and decreases it when the distance exceeds the target.

\subsection{Finite-depth rates and critical constants}\label{sub:seven-baseline}
Let $B_j$ have columns $2p_j(1,0)^\top$ and $2(1-p_j)(\cos\theta_j,\sin\theta_j)^\top$, with $(p_0,\theta_0)=(0.7,\pi/3)$ and $(p_1,\theta_1)=(0.6,\pi/2)$. Starting from the columns of $B_0$, apply $T_n(u)=\operatorname{ReLU}(e^{d_n}B_{1-j}B_j^{-1}u)$, where $j=n\bmod2$ and $d_n=\lambda+0.12(-1)^n$. Both preactivations have nonnegative coordinates. The shape therefore alternates, and the mean radius obeys $\rho_{n+1}/\rho_n=e^{d_n}$. With $\rho_0=\kappa_0=\eta=1$ and $\tau=0.8$, the clipping thresholds in \eqref{eq:rate} are $-0.13530675$ and $0.2$. Over 29 equally spaced rates $\lambda\in[-0.32,0.38]$, the maximum absolute errors at depths 40, 400, and 4000 were $0.07405$, $0.01120$, and $0.00116$, respectively (Figure~\ref{fig:rates}).

\begin{SsevenFigure}
\begin{minipage}[c]{.49\linewidth}\centering
\begin{tikzpicture}\begin{axis}[SsevenAxis,width=.98\linewidth,height=4.9cm,xmin=-.34,xmax=.4,ymin=-.22,ymax=.16,xtick={-.3,-.15,0,.15,.3},ytick={-.2,-.1,0,.1},xlabel={radial rate $\lambda$},ylabel={$(\ell_N-\ell_0)/N$},legend pos=south west]
\addplot[SsevenBlue,very thick] coordinates {(-0.32,0.1353067459) (-0.1353067459,0.1353067459) (0.2,-0.2) (0.38,-0.2)};
\addlegendentry{limit}
\addplot[SsevenCopper,thick,dashed] coordinates {(-0.32,0.131825117) (-0.295,0.131408153) (-0.27,0.1308570498) (-0.245,0.1300944912) (-0.22,0.1289711293) (-0.195,0.1271702342) (-0.17,0.1239860203) (-0.145,0.1180221296) (-0.12,0.1076442206) (-0.095,0.0927800479) (-0.07,0.07498797221) (-0.045,0.05568894553) (-0.02,0.03566294938) (0.005,0.01531875464) (0.03,-0.005085022433) (0.055,-0.0253297379) (0.08,-0.04517614766) (0.105,-0.06432196274) (0.13,-0.08238106723) (0.155,-0.09891491136) (0.18,-0.1135234524) (0.205,-0.1259469358) (0.23,-0.1361401559) (0.255,-0.1442816401) (0.28,-0.1506980598) (0.305,-0.1557564503) (0.33,-0.1597863077) (0.355,-0.1630487333) (0.38,-0.1657372741)};
\addlegendentry{$N=40$}
\addplot[SsevenTeal,only marks,mark=*,mark size=1.0pt] coordinates {(-0.32,0.1352719296) (-0.295,0.1352677599) (-0.27,0.1352622482) (-0.245,0.1352546164) (-0.22,0.1352433298) (-0.195,0.1352248462) (-0.17,0.1351884529) (-0.145,0.1350699742) (-0.12,0.1198438774) (-0.095,0.09497652252) (-0.07,0.07005078339) (-0.045,0.04510770483) (-0.02,0.02015729566) (0.005,-0.004796179919) (0.03,-0.02975010585) (0.055,-0.05470218463) (0.08,-0.07964965428) (0.105,-0.1045883178) (0.13,-0.129510531) (0.155,-0.1543992319) (0.18,-0.1791957442) (0.205,-0.1988442725) (0.23,-0.1992773074) (0.255,-0.1994160743) (0.28,-0.199497774) (0.305,-0.1995543139) (0.33,-0.1995967043) (0.355,-0.1996300724) (0.38,-0.1996572238)};
\addlegendentry{$N=4000$}
\end{axis}\end{tikzpicture}
\end{minipage}\hfill
\begin{minipage}[c]{.49\linewidth}\centering
\begin{tikzpicture}\begin{axis}[SsevenAxis,width=.98\linewidth,height=4.9cm,xmin=0,xmax=41,ymin=-6.55,ymax=6.4,xtick={0,10,20,30,40},ytick={-6,-3,0,3,6},xlabel={depth $n$},ylabel={$\log(z_n/z_*)$},legend pos=north west]
\addplot[SsevenTeal,thick] coordinates {(0,-0.6931471806) (2,-0.5230096538) (4,-0.3899410245) (6,-0.2892076363) (8,-0.2142427872) (10,-0.1588235108) (12,-0.1179026355) (14,-0.08765296557) (16,-0.06524954987) (18,-0.04862509859) (20,-0.0362677789) (22,-0.0270692692) (24,-0.02021434139) (26,-0.01510137341) (28,-0.01128509574) (30,-0.008435169543) (32,-0.006306052705) (34,-0.004714959396) (36,-0.003525663168) (38,-0.002636547314) (40,-0.001971760798)};
\addlegendentry{$\xi=0.4$}
\addplot[SsevenTeal,thick,forget plot] coordinates {(0,0.6931471806) (2,0.551755293) (4,0.4332993721) (6,0.3363666791) (8,0.2586851334) (10,0.1975019795) (12,0.1499662822) (14,0.1134125434) (16,0.08551598736) (18,0.06434304894) (20,0.04833680216) (22,0.03627100251) (24,0.02719437423) (26,0.02037663468) (28,0.01526123241) (30,0.01142619431) (32,0.008552753993) (34,0.006400743073) (36,0.00478955657) (38,0.003583569955) (40,0.002681040685)};
\addplot[SsevenBlue,thick,densely dotted] coordinates {(0,-0.6931471806) (2,-0.6931471806) (4,-0.6931471806) (6,-0.6931471806) (8,-0.6931471806) (10,-0.6931471806) (12,-0.6931471806) (14,-0.6931471806) (16,-0.6931471806) (18,-0.6931471806) (20,-0.6931471806) (22,-0.6931471806) (24,-0.6931471806) (26,-0.6931471806) (28,-0.6931471806) (30,-0.6931471806) (32,-0.6931471806) (34,-0.6931471806) (36,-0.6931471806) (38,-0.6931471806) (40,-0.6931471806)};
\addlegendentry{$\xi=1$}
\addplot[SsevenBlue,thick,densely dotted,forget plot] coordinates {(0,0.6931471806) (2,0.6931471806) (4,0.6931471806) (6,0.6931471806) (8,0.6931471806) (10,0.6931471806) (12,0.6931471806) (14,0.6931471806) (16,0.6931471806) (18,0.6931471806) (20,0.6931471806) (22,0.6931471806) (24,0.6931471806) (26,0.6931471806) (28,0.6931471806) (30,0.6931471806) (32,0.6931471806) (34,0.6931471806) (36,0.6931471806) (38,0.6931471806) (40,0.6931471806)};
\addplot[SsevenCopper,dashed,thick] coordinates {(0,-0.6931471806) (2,-0.8813816409) (4,-1.102226914) (6,-1.350276002) (8,-1.618258141) (10,-1.899398831) (12,-2.188612003) (14,-2.482551238) (16,-2.779180929) (18,-3.077317695) (20,-3.376290995) (22,-3.675726275) (24,-3.975415972) (26,-4.275245559) (28,-4.575152) (30,-4.875100644) (32,-5.175072455) (34,-5.475056984) (36,-5.775048494) (38,-6.075043833) (40,-6.375041276)};
\addlegendentry{$\xi=1.6$}
\addplot[SsevenCopper,dashed,thick,forget plot] coordinates {(0,0.6931471806) (2,0.8457843702) (4,1.019930812) (6,1.214719038) (8,1.428528992) (10,1.659217013) (12,1.904379283) (14,2.161591556) (16,2.428587643) (18,2.703365881) (20,2.984232732) (22,3.269801558) (24,3.558964944) (26,3.850855002) (28,4.144801177) (30,4.44029089) (32,4.736935445) (34,5.03444185) (36,5.332590232) (38,5.631216141) (40,5.930196879)};
\end{axis}\end{tikzpicture}
\end{minipage}
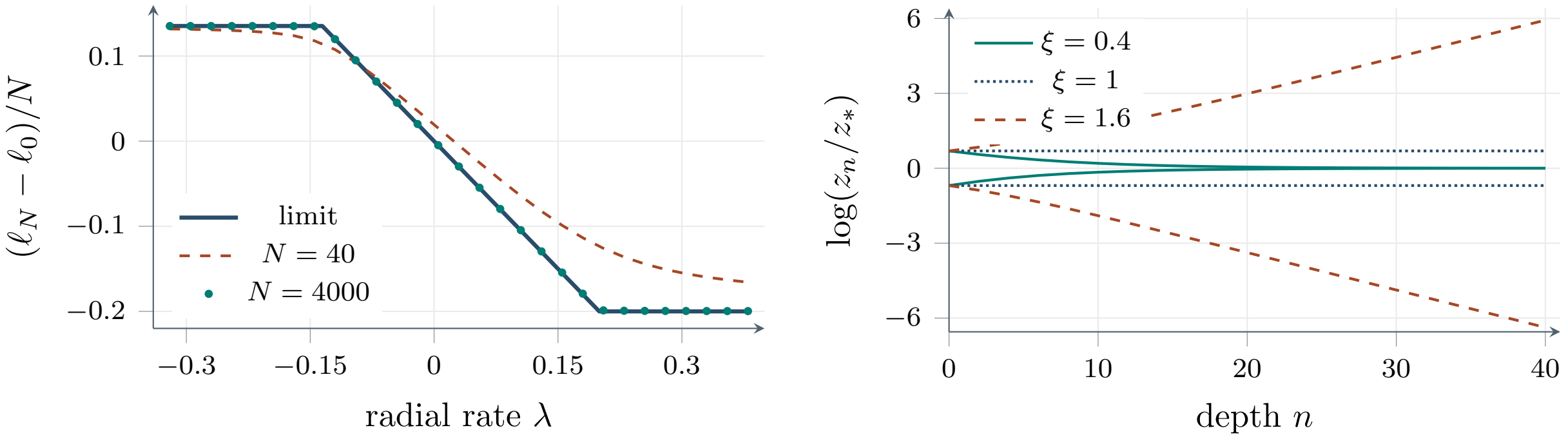
\caption{Left, the half-log curvature rate of the alternating ReLU layer and the limit in Theorem~\ref{thm:rate}. Right, the equal-radius layer in \eqref{eq:gate} starts from $z_*/2$ or $2z_*$, where $z_n=\sqrt{\kappa_n}\rho_n$. With $s=1/2$, $\tau=3/4$, and $\eta=1$, the two trajectories approach the fixed shape at $\xi=0.4$, keep their offsets at $\xi=1$, and diverge from it at $\xi=1.6$.}\label{fig:rates}
\end{SsevenFigure}

For the coordinate-wise power activation, Table~\ref{tab:numerics} checks
\eqref{eq:power}. At $\alpha=1.2$, the depth-400 distance was $0.9441961$, in agreement with $2(\tau-\log(\alpha)/\eta)$ from \eqref{eq:power-separation}. For the constant dilation, the same table checks both critical scalings in \eqref{eq:critical}. A separate fixed-radius calculation gives $z_*=2.7219064$ and the local stability threshold $2/D_*=8.87957$ from Proposition~\ref{prop:cycle}. At $\eta=12$ and $\rho_n=1$, solving the two step return equation gives the alternating curvature magnitudes $1.28788$ and $89.74290$.

\begin{SsevenTable}
\begin{tabular}{@{}lrrr@{}}
\toprule
Power layer, $\alpha$ & $N=40$ & $N=400$ & limiting $(\ell_N-\ell_0)/N$\\
\midrule
$1.20$& .18916 & .18300 & .18232\\
$1.55$& .43322 & .43775 & .43825\\
$e^{0.56}$& .54675 & .55868 & .56000\\
$2.00$& .54970 & .55897 & .56000\\
$4.00$& .55362 & .55936 & .56000\\
\bottomrule
\end{tabular}
\smallskip\par
\begin{tabular}{@{}lrrrrr@{}}
\toprule
Critical dilation & $N=10^2$ & $10^3$ & $10^4$ & $10^5$ & limit\\
\midrule
$\sqrt N z_N$, $\lambda=L$ & 2.72302&2.81734&2.82731&2.82832&2.82843\\
$z_N/N$, $\lambda=U$ & .71382&.69600&.69351&.69319&.69315\\
\bottomrule
\end{tabular}
\caption{The power layer uses $t=1/2$, $\kappa_0=1$, $\eta=0.8$, and
$\tau=0.7$. The dilation uses $z_0=1$, $s=1/2$, $\eta=1$, and
$\tau=3/4$. Its two limits are $\sqrt8$ and $\log2$.}\label{tab:numerics}
\end{SsevenTable}

\SsevenPage
\paragraph{What one observed pair predicts about 325 distances}\label{sub:seven-matrix}
At depth $n$, give feature $a$ the tangent coordinates $v_n(a)=(1,e^{-a\alpha^n})$, with $v_n(\infty)=(1,0)$. We use 26 features indexed by $$\mathcal I=\{j/8:1\le j\le20\}\cup\{0.70,0.72,0.74,1.98,2.02,\infty\}.$$

Only $(1,\infty)$ updates the curvature, starting from $\kappa_0=\eta=1$
with target $\tau=3/4$. The other 324 pairs probe the geometry induced by this choice. For distinct $a,b$, Theorem~\ref{thm:bounded-population} predicts $D_\infty(a,b)=2(1-\min(a,b)/C)_+$ when $C>0$, and zero when $C=0$. For $\log\alpha=1/4,3/4,1$, respectively, \eqref{eq:bounded-shared-scale} gives $C=2$, $C=K$, and $C=0$. We used the first eight updates of the critical layer to evaluate $K_8=0.7197341588$, with
$0\le\log(K_8/K)<10^{-25}$ as in Section~4. The extra probes straddle both positive thresholds.

\begin{SsevenFigure}
\begin{minipage}[c]{.49\linewidth}\centering
\begin{tikzpicture}
\begin{scope}[x=0.157cm,y=-0.157cm]
\fill[SsevenIvory] (0,0) rectangle (26,26);
\fill[SsevenDeep!92.5!SsevenIvory] (1,0) rectangle (26,1);
\fill[SsevenDeep!92.5!SsevenIvory] (0,1) rectangle (1,2);
\fill[SsevenDeep!87.5!SsevenIvory] (2,1) rectangle (26,2);
\fill[SsevenDeep!92.5!SsevenIvory] (0,2) rectangle (1,3);
\fill[SsevenDeep!87.5!SsevenIvory] (1,2) rectangle (2,3);
\fill[SsevenDeep!80!SsevenIvory] (3,2) rectangle (26,3);
\fill[SsevenDeep!92.5!SsevenIvory] (0,3) rectangle (1,4);
\fill[SsevenDeep!87.5!SsevenIvory] (1,3) rectangle (2,4);
\fill[SsevenDeep!80!SsevenIvory] (2,3) rectangle (3,4);
\fill[SsevenDeep!75!SsevenIvory] (4,3) rectangle (26,4);
\fill[SsevenDeep!92.5!SsevenIvory] (0,4) rectangle (1,5);
\fill[SsevenDeep!87.5!SsevenIvory] (1,4) rectangle (2,5);
\fill[SsevenDeep!80!SsevenIvory] (2,4) rectangle (3,5);
\fill[SsevenDeep!75!SsevenIvory] (3,4) rectangle (4,5);
\fill[SsevenDeep!70!SsevenIvory] (5,4) rectangle (26,5);
\fill[SsevenDeep!92.5!SsevenIvory] (0,5) rectangle (1,6);
\fill[SsevenDeep!87.5!SsevenIvory] (1,5) rectangle (2,6);
\fill[SsevenDeep!80!SsevenIvory] (2,5) rectangle (3,6);
\fill[SsevenDeep!75!SsevenIvory] (3,5) rectangle (4,6);
\fill[SsevenDeep!70!SsevenIvory] (4,5) rectangle (5,6);
\fill[SsevenDeep!65!SsevenIvory] (6,5) rectangle (26,6);
\fill[SsevenDeep!92.5!SsevenIvory] (0,6) rectangle (1,7);
\fill[SsevenDeep!87.5!SsevenIvory] (1,6) rectangle (2,7);
\fill[SsevenDeep!80!SsevenIvory] (2,6) rectangle (3,7);
\fill[SsevenDeep!75!SsevenIvory] (3,6) rectangle (4,7);
\fill[SsevenDeep!70!SsevenIvory] (4,6) rectangle (5,7);
\fill[SsevenDeep!65!SsevenIvory] (5,6) rectangle (6,7);
\fill[SsevenDeep!65!SsevenIvory] (7,6) rectangle (26,7);
\fill[SsevenDeep!92.5!SsevenIvory] (0,7) rectangle (1,8);
\fill[SsevenDeep!87.5!SsevenIvory] (1,7) rectangle (2,8);
\fill[SsevenDeep!80!SsevenIvory] (2,7) rectangle (3,8);
\fill[SsevenDeep!75!SsevenIvory] (3,7) rectangle (4,8);
\fill[SsevenDeep!70!SsevenIvory] (4,7) rectangle (5,8);
\fill[SsevenDeep!65!SsevenIvory] (5,7) rectangle (7,8);
\fill[SsevenDeep!62.5!SsevenIvory] (8,7) rectangle (26,8);
\fill[SsevenDeep!92.5!SsevenIvory] (0,8) rectangle (1,9);
\fill[SsevenDeep!87.5!SsevenIvory] (1,8) rectangle (2,9);
\fill[SsevenDeep!80!SsevenIvory] (2,8) rectangle (3,9);
\fill[SsevenDeep!75!SsevenIvory] (3,8) rectangle (4,9);
\fill[SsevenDeep!70!SsevenIvory] (4,8) rectangle (5,9);
\fill[SsevenDeep!65!SsevenIvory] (5,8) rectangle (7,9);
\fill[SsevenDeep!62.5!SsevenIvory] (7,8) rectangle (8,9);
\fill[SsevenDeep!62.5!SsevenIvory] (9,8) rectangle (26,9);
\fill[SsevenDeep!92.5!SsevenIvory] (0,9) rectangle (1,10);
\fill[SsevenDeep!87.5!SsevenIvory] (1,9) rectangle (2,10);
\fill[SsevenDeep!80!SsevenIvory] (2,9) rectangle (3,10);
\fill[SsevenDeep!75!SsevenIvory] (3,9) rectangle (4,10);
\fill[SsevenDeep!70!SsevenIvory] (4,9) rectangle (5,10);
\fill[SsevenDeep!65!SsevenIvory] (5,9) rectangle (7,10);
\fill[SsevenDeep!62.5!SsevenIvory] (7,9) rectangle (9,10);
\fill[SsevenDeep!57.5!SsevenIvory] (10,9) rectangle (26,10);
\fill[SsevenDeep!92.5!SsevenIvory] (0,10) rectangle (1,11);
\fill[SsevenDeep!87.5!SsevenIvory] (1,10) rectangle (2,11);
\fill[SsevenDeep!80!SsevenIvory] (2,10) rectangle (3,11);
\fill[SsevenDeep!75!SsevenIvory] (3,10) rectangle (4,11);
\fill[SsevenDeep!70!SsevenIvory] (4,10) rectangle (5,11);
\fill[SsevenDeep!65!SsevenIvory] (5,10) rectangle (7,11);
\fill[SsevenDeep!62.5!SsevenIvory] (7,10) rectangle (9,11);
\fill[SsevenDeep!57.5!SsevenIvory] (9,10) rectangle (10,11);
\fill[SsevenDeep!50!SsevenIvory] (11,10) rectangle (26,11);
\fill[SsevenDeep!92.5!SsevenIvory] (0,11) rectangle (1,12);
\fill[SsevenDeep!87.5!SsevenIvory] (1,11) rectangle (2,12);
\fill[SsevenDeep!80!SsevenIvory] (2,11) rectangle (3,12);
\fill[SsevenDeep!75!SsevenIvory] (3,11) rectangle (4,12);
\fill[SsevenDeep!70!SsevenIvory] (4,11) rectangle (5,12);
\fill[SsevenDeep!65!SsevenIvory] (5,11) rectangle (7,12);
\fill[SsevenDeep!62.5!SsevenIvory] (7,11) rectangle (9,12);
\fill[SsevenDeep!57.5!SsevenIvory] (9,11) rectangle (10,12);
\fill[SsevenDeep!50!SsevenIvory] (10,11) rectangle (11,12);
\fill[SsevenDeep!45!SsevenIvory] (12,11) rectangle (26,12);
\fill[SsevenDeep!92.5!SsevenIvory] (0,12) rectangle (1,13);
\fill[SsevenDeep!87.5!SsevenIvory] (1,12) rectangle (2,13);
\fill[SsevenDeep!80!SsevenIvory] (2,12) rectangle (3,13);
\fill[SsevenDeep!75!SsevenIvory] (3,12) rectangle (4,13);
\fill[SsevenDeep!70!SsevenIvory] (4,12) rectangle (5,13);
\fill[SsevenDeep!65!SsevenIvory] (5,12) rectangle (7,13);
\fill[SsevenDeep!62.5!SsevenIvory] (7,12) rectangle (9,13);
\fill[SsevenDeep!57.5!SsevenIvory] (9,12) rectangle (10,13);
\fill[SsevenDeep!50!SsevenIvory] (10,12) rectangle (11,13);
\fill[SsevenDeep!45!SsevenIvory] (11,12) rectangle (12,13);
\fill[SsevenDeep!37.5!SsevenIvory] (13,12) rectangle (26,13);
\fill[SsevenDeep!92.5!SsevenIvory] (0,13) rectangle (1,14);
\fill[SsevenDeep!87.5!SsevenIvory] (1,13) rectangle (2,14);
\fill[SsevenDeep!80!SsevenIvory] (2,13) rectangle (3,14);
\fill[SsevenDeep!75!SsevenIvory] (3,13) rectangle (4,14);
\fill[SsevenDeep!70!SsevenIvory] (4,13) rectangle (5,14);
\fill[SsevenDeep!65!SsevenIvory] (5,13) rectangle (7,14);
\fill[SsevenDeep!62.5!SsevenIvory] (7,13) rectangle (9,14);
\fill[SsevenDeep!57.5!SsevenIvory] (9,13) rectangle (10,14);
\fill[SsevenDeep!50!SsevenIvory] (10,13) rectangle (11,14);
\fill[SsevenDeep!45!SsevenIvory] (11,13) rectangle (12,14);
\fill[SsevenDeep!37.5!SsevenIvory] (12,13) rectangle (13,14);
\fill[SsevenDeep!32.5!SsevenIvory] (14,13) rectangle (26,14);
\fill[SsevenDeep!92.5!SsevenIvory] (0,14) rectangle (1,15);
\fill[SsevenDeep!87.5!SsevenIvory] (1,14) rectangle (2,15);
\fill[SsevenDeep!80!SsevenIvory] (2,14) rectangle (3,15);
\fill[SsevenDeep!75!SsevenIvory] (3,14) rectangle (4,15);
\fill[SsevenDeep!70!SsevenIvory] (4,14) rectangle (5,15);
\fill[SsevenDeep!65!SsevenIvory] (5,14) rectangle (7,15);
\fill[SsevenDeep!62.5!SsevenIvory] (7,14) rectangle (9,15);
\fill[SsevenDeep!57.5!SsevenIvory] (9,14) rectangle (10,15);
\fill[SsevenDeep!50!SsevenIvory] (10,14) rectangle (11,15);
\fill[SsevenDeep!45!SsevenIvory] (11,14) rectangle (12,15);
\fill[SsevenDeep!37.5!SsevenIvory] (12,14) rectangle (13,15);
\fill[SsevenDeep!32.5!SsevenIvory] (13,14) rectangle (14,15);
\fill[SsevenDeep!25!SsevenIvory] (15,14) rectangle (26,15);
\fill[SsevenDeep!92.5!SsevenIvory] (0,15) rectangle (1,16);
\fill[SsevenDeep!87.5!SsevenIvory] (1,15) rectangle (2,16);
\fill[SsevenDeep!80!SsevenIvory] (2,15) rectangle (3,16);
\fill[SsevenDeep!75!SsevenIvory] (3,15) rectangle (4,16);
\fill[SsevenDeep!70!SsevenIvory] (4,15) rectangle (5,16);
\fill[SsevenDeep!65!SsevenIvory] (5,15) rectangle (7,16);
\fill[SsevenDeep!62.5!SsevenIvory] (7,15) rectangle (9,16);
\fill[SsevenDeep!57.5!SsevenIvory] (9,15) rectangle (10,16);
\fill[SsevenDeep!50!SsevenIvory] (10,15) rectangle (11,16);
\fill[SsevenDeep!45!SsevenIvory] (11,15) rectangle (12,16);
\fill[SsevenDeep!37.5!SsevenIvory] (12,15) rectangle (13,16);
\fill[SsevenDeep!32.5!SsevenIvory] (13,15) rectangle (14,16);
\fill[SsevenDeep!25!SsevenIvory] (14,15) rectangle (15,16);
\fill[SsevenDeep!20!SsevenIvory] (16,15) rectangle (26,16);
\fill[SsevenDeep!92.5!SsevenIvory] (0,16) rectangle (1,17);
\fill[SsevenDeep!87.5!SsevenIvory] (1,16) rectangle (2,17);
\fill[SsevenDeep!80!SsevenIvory] (2,16) rectangle (3,17);
\fill[SsevenDeep!75!SsevenIvory] (3,16) rectangle (4,17);
\fill[SsevenDeep!70!SsevenIvory] (4,16) rectangle (5,17);
\fill[SsevenDeep!65!SsevenIvory] (5,16) rectangle (7,17);
\fill[SsevenDeep!62.5!SsevenIvory] (7,16) rectangle (9,17);
\fill[SsevenDeep!57.5!SsevenIvory] (9,16) rectangle (10,17);
\fill[SsevenDeep!50!SsevenIvory] (10,16) rectangle (11,17);
\fill[SsevenDeep!45!SsevenIvory] (11,16) rectangle (12,17);
\fill[SsevenDeep!37.5!SsevenIvory] (12,16) rectangle (13,17);
\fill[SsevenDeep!32.5!SsevenIvory] (13,16) rectangle (14,17);
\fill[SsevenDeep!25!SsevenIvory] (14,16) rectangle (15,17);
\fill[SsevenDeep!20!SsevenIvory] (15,16) rectangle (16,17);
\fill[SsevenDeep!12.5!SsevenIvory] (17,16) rectangle (26,17);
\fill[SsevenDeep!92.5!SsevenIvory] (0,17) rectangle (1,18);
\fill[SsevenDeep!87.5!SsevenIvory] (1,17) rectangle (2,18);
\fill[SsevenDeep!80!SsevenIvory] (2,17) rectangle (3,18);
\fill[SsevenDeep!75!SsevenIvory] (3,17) rectangle (4,18);
\fill[SsevenDeep!70!SsevenIvory] (4,17) rectangle (5,18);
\fill[SsevenDeep!65!SsevenIvory] (5,17) rectangle (7,18);
\fill[SsevenDeep!62.5!SsevenIvory] (7,17) rectangle (9,18);
\fill[SsevenDeep!57.5!SsevenIvory] (9,17) rectangle (10,18);
\fill[SsevenDeep!50!SsevenIvory] (10,17) rectangle (11,18);
\fill[SsevenDeep!45!SsevenIvory] (11,17) rectangle (12,18);
\fill[SsevenDeep!37.5!SsevenIvory] (12,17) rectangle (13,18);
\fill[SsevenDeep!32.5!SsevenIvory] (13,17) rectangle (14,18);
\fill[SsevenDeep!25!SsevenIvory] (14,17) rectangle (15,18);
\fill[SsevenDeep!20!SsevenIvory] (15,17) rectangle (16,18);
\fill[SsevenDeep!12.5!SsevenIvory] (16,17) rectangle (17,18);
\fill[SsevenDeep!7.5!SsevenIvory] (18,17) rectangle (26,18);
\fill[SsevenDeep!92.5!SsevenIvory] (0,18) rectangle (1,19);
\fill[SsevenDeep!87.5!SsevenIvory] (1,18) rectangle (2,19);
\fill[SsevenDeep!80!SsevenIvory] (2,18) rectangle (3,19);
\fill[SsevenDeep!75!SsevenIvory] (3,18) rectangle (4,19);
\fill[SsevenDeep!70!SsevenIvory] (4,18) rectangle (5,19);
\fill[SsevenDeep!65!SsevenIvory] (5,18) rectangle (7,19);
\fill[SsevenDeep!62.5!SsevenIvory] (7,18) rectangle (9,19);
\fill[SsevenDeep!57.5!SsevenIvory] (9,18) rectangle (10,19);
\fill[SsevenDeep!50!SsevenIvory] (10,18) rectangle (11,19);
\fill[SsevenDeep!45!SsevenIvory] (11,18) rectangle (12,19);
\fill[SsevenDeep!37.5!SsevenIvory] (12,18) rectangle (13,19);
\fill[SsevenDeep!32.5!SsevenIvory] (13,18) rectangle (14,19);
\fill[SsevenDeep!25!SsevenIvory] (14,18) rectangle (15,19);
\fill[SsevenDeep!20!SsevenIvory] (15,18) rectangle (16,19);
\fill[SsevenDeep!12.5!SsevenIvory] (16,18) rectangle (17,19);
\fill[SsevenDeep!7.5!SsevenIvory] (17,18) rectangle (18,19);
\fill[SsevenDeep!92.5!SsevenIvory] (0,19) rectangle (1,20);
\fill[SsevenDeep!87.5!SsevenIvory] (1,19) rectangle (2,20);
\fill[SsevenDeep!80!SsevenIvory] (2,19) rectangle (3,20);
\fill[SsevenDeep!75!SsevenIvory] (3,19) rectangle (4,20);
\fill[SsevenDeep!70!SsevenIvory] (4,19) rectangle (5,20);
\fill[SsevenDeep!65!SsevenIvory] (5,19) rectangle (7,20);
\fill[SsevenDeep!62.5!SsevenIvory] (7,19) rectangle (9,20);
\fill[SsevenDeep!57.5!SsevenIvory] (9,19) rectangle (10,20);
\fill[SsevenDeep!50!SsevenIvory] (10,19) rectangle (11,20);
\fill[SsevenDeep!45!SsevenIvory] (11,19) rectangle (12,20);
\fill[SsevenDeep!37.5!SsevenIvory] (12,19) rectangle (13,20);
\fill[SsevenDeep!32.5!SsevenIvory] (13,19) rectangle (14,20);
\fill[SsevenDeep!25!SsevenIvory] (14,19) rectangle (15,20);
\fill[SsevenDeep!20!SsevenIvory] (15,19) rectangle (16,20);
\fill[SsevenDeep!12.5!SsevenIvory] (16,19) rectangle (17,20);
\fill[SsevenDeep!7.5!SsevenIvory] (17,19) rectangle (18,20);
\fill[SsevenDeep!92.5!SsevenIvory] (0,20) rectangle (1,21);
\fill[SsevenDeep!87.5!SsevenIvory] (1,20) rectangle (2,21);
\fill[SsevenDeep!80!SsevenIvory] (2,20) rectangle (3,21);
\fill[SsevenDeep!75!SsevenIvory] (3,20) rectangle (4,21);
\fill[SsevenDeep!70!SsevenIvory] (4,20) rectangle (5,21);
\fill[SsevenDeep!65!SsevenIvory] (5,20) rectangle (7,21);
\fill[SsevenDeep!62.5!SsevenIvory] (7,20) rectangle (9,21);
\fill[SsevenDeep!57.5!SsevenIvory] (9,20) rectangle (10,21);
\fill[SsevenDeep!50!SsevenIvory] (10,20) rectangle (11,21);
\fill[SsevenDeep!45!SsevenIvory] (11,20) rectangle (12,21);
\fill[SsevenDeep!37.5!SsevenIvory] (12,20) rectangle (13,21);
\fill[SsevenDeep!32.5!SsevenIvory] (13,20) rectangle (14,21);
\fill[SsevenDeep!25!SsevenIvory] (14,20) rectangle (15,21);
\fill[SsevenDeep!20!SsevenIvory] (15,20) rectangle (16,21);
\fill[SsevenDeep!12.5!SsevenIvory] (16,20) rectangle (17,21);
\fill[SsevenDeep!7.5!SsevenIvory] (17,20) rectangle (18,21);
\fill[SsevenDeep!92.5!SsevenIvory] (0,21) rectangle (1,22);
\fill[SsevenDeep!87.5!SsevenIvory] (1,21) rectangle (2,22);
\fill[SsevenDeep!80!SsevenIvory] (2,21) rectangle (3,22);
\fill[SsevenDeep!75!SsevenIvory] (3,21) rectangle (4,22);
\fill[SsevenDeep!70!SsevenIvory] (4,21) rectangle (5,22);
\fill[SsevenDeep!65!SsevenIvory] (5,21) rectangle (7,22);
\fill[SsevenDeep!62.5!SsevenIvory] (7,21) rectangle (9,22);
\fill[SsevenDeep!57.5!SsevenIvory] (9,21) rectangle (10,22);
\fill[SsevenDeep!50!SsevenIvory] (10,21) rectangle (11,22);
\fill[SsevenDeep!45!SsevenIvory] (11,21) rectangle (12,22);
\fill[SsevenDeep!37.5!SsevenIvory] (12,21) rectangle (13,22);
\fill[SsevenDeep!32.5!SsevenIvory] (13,21) rectangle (14,22);
\fill[SsevenDeep!25!SsevenIvory] (14,21) rectangle (15,22);
\fill[SsevenDeep!20!SsevenIvory] (15,21) rectangle (16,22);
\fill[SsevenDeep!12.5!SsevenIvory] (16,21) rectangle (17,22);
\fill[SsevenDeep!7.5!SsevenIvory] (17,21) rectangle (18,22);
\fill[SsevenDeep!92.5!SsevenIvory] (0,22) rectangle (1,23);
\fill[SsevenDeep!87.5!SsevenIvory] (1,22) rectangle (2,23);
\fill[SsevenDeep!80!SsevenIvory] (2,22) rectangle (3,23);
\fill[SsevenDeep!75!SsevenIvory] (3,22) rectangle (4,23);
\fill[SsevenDeep!70!SsevenIvory] (4,22) rectangle (5,23);
\fill[SsevenDeep!65!SsevenIvory] (5,22) rectangle (7,23);
\fill[SsevenDeep!62.5!SsevenIvory] (7,22) rectangle (9,23);
\fill[SsevenDeep!57.5!SsevenIvory] (9,22) rectangle (10,23);
\fill[SsevenDeep!50!SsevenIvory] (10,22) rectangle (11,23);
\fill[SsevenDeep!45!SsevenIvory] (11,22) rectangle (12,23);
\fill[SsevenDeep!37.5!SsevenIvory] (12,22) rectangle (13,23);
\fill[SsevenDeep!32.5!SsevenIvory] (13,22) rectangle (14,23);
\fill[SsevenDeep!25!SsevenIvory] (14,22) rectangle (15,23);
\fill[SsevenDeep!20!SsevenIvory] (15,22) rectangle (16,23);
\fill[SsevenDeep!12.5!SsevenIvory] (16,22) rectangle (17,23);
\fill[SsevenDeep!7.5!SsevenIvory] (17,22) rectangle (18,23);
\fill[SsevenDeep!92.5!SsevenIvory] (0,23) rectangle (1,24);
\fill[SsevenDeep!87.5!SsevenIvory] (1,23) rectangle (2,24);
\fill[SsevenDeep!80!SsevenIvory] (2,23) rectangle (3,24);
\fill[SsevenDeep!75!SsevenIvory] (3,23) rectangle (4,24);
\fill[SsevenDeep!70!SsevenIvory] (4,23) rectangle (5,24);
\fill[SsevenDeep!65!SsevenIvory] (5,23) rectangle (7,24);
\fill[SsevenDeep!62.5!SsevenIvory] (7,23) rectangle (9,24);
\fill[SsevenDeep!57.5!SsevenIvory] (9,23) rectangle (10,24);
\fill[SsevenDeep!50!SsevenIvory] (10,23) rectangle (11,24);
\fill[SsevenDeep!45!SsevenIvory] (11,23) rectangle (12,24);
\fill[SsevenDeep!37.5!SsevenIvory] (12,23) rectangle (13,24);
\fill[SsevenDeep!32.5!SsevenIvory] (13,23) rectangle (14,24);
\fill[SsevenDeep!25!SsevenIvory] (14,23) rectangle (15,24);
\fill[SsevenDeep!20!SsevenIvory] (15,23) rectangle (16,24);
\fill[SsevenDeep!12.5!SsevenIvory] (16,23) rectangle (17,24);
\fill[SsevenDeep!7.5!SsevenIvory] (17,23) rectangle (18,24);
\fill[SsevenDeep!92.5!SsevenIvory] (0,24) rectangle (1,25);
\fill[SsevenDeep!87.5!SsevenIvory] (1,24) rectangle (2,25);
\fill[SsevenDeep!80!SsevenIvory] (2,24) rectangle (3,25);
\fill[SsevenDeep!75!SsevenIvory] (3,24) rectangle (4,25);
\fill[SsevenDeep!70!SsevenIvory] (4,24) rectangle (5,25);
\fill[SsevenDeep!65!SsevenIvory] (5,24) rectangle (7,25);
\fill[SsevenDeep!62.5!SsevenIvory] (7,24) rectangle (9,25);
\fill[SsevenDeep!57.5!SsevenIvory] (9,24) rectangle (10,25);
\fill[SsevenDeep!50!SsevenIvory] (10,24) rectangle (11,25);
\fill[SsevenDeep!45!SsevenIvory] (11,24) rectangle (12,25);
\fill[SsevenDeep!37.5!SsevenIvory] (12,24) rectangle (13,25);
\fill[SsevenDeep!32.5!SsevenIvory] (13,24) rectangle (14,25);
\fill[SsevenDeep!25!SsevenIvory] (14,24) rectangle (15,25);
\fill[SsevenDeep!20!SsevenIvory] (15,24) rectangle (16,25);
\fill[SsevenDeep!12.5!SsevenIvory] (16,24) rectangle (17,25);
\fill[SsevenDeep!7.5!SsevenIvory] (17,24) rectangle (18,25);
\fill[SsevenDeep!92.5!SsevenIvory] (0,25) rectangle (1,26);
\fill[SsevenDeep!87.5!SsevenIvory] (1,25) rectangle (2,26);
\fill[SsevenDeep!80!SsevenIvory] (2,25) rectangle (3,26);
\fill[SsevenDeep!75!SsevenIvory] (3,25) rectangle (4,26);
\fill[SsevenDeep!70!SsevenIvory] (4,25) rectangle (5,26);
\fill[SsevenDeep!65!SsevenIvory] (5,25) rectangle (7,26);
\fill[SsevenDeep!62.5!SsevenIvory] (7,25) rectangle (9,26);
\fill[SsevenDeep!57.5!SsevenIvory] (9,25) rectangle (10,26);
\fill[SsevenDeep!50!SsevenIvory] (10,25) rectangle (11,26);
\fill[SsevenDeep!45!SsevenIvory] (11,25) rectangle (12,26);
\fill[SsevenDeep!37.5!SsevenIvory] (12,25) rectangle (13,26);
\fill[SsevenDeep!32.5!SsevenIvory] (13,25) rectangle (14,26);
\fill[SsevenDeep!25!SsevenIvory] (14,25) rectangle (15,26);
\fill[SsevenDeep!20!SsevenIvory] (15,25) rectangle (16,26);
\fill[SsevenDeep!12.5!SsevenIvory] (16,25) rectangle (17,26);
\fill[SsevenDeep!7.5!SsevenIvory] (17,25) rectangle (18,26);
\draw[SsevenInk] (0.5,26) -- ++(0,.52) node[below,font=\scriptsize] {$1/8$};
\draw[SsevenInk] (0,0.5) -- ++(-.52,0) node[left,font=\scriptsize] {$1/8$};
\draw[SsevenInk] (6.5,26) -- ++(0,.52) node[below,font=\scriptsize] {$.72$};
\draw[SsevenInk] (0,6.5) -- ++(-.52,0) node[left,font=\scriptsize] {$.72$};
\draw[SsevenInk] (14.5,26) -- ++(0,.52) node[below,font=\scriptsize] {$1.5$};
\draw[SsevenInk] (0,14.5) -- ++(-.52,0) node[left,font=\scriptsize] {$1.5$};
\draw[SsevenInk] (25.5,26) -- ++(0,.52) node[below,font=\scriptsize] {$\infty$};
\draw[SsevenInk] (0,25.5) -- ++(-.52,0) node[left,font=\scriptsize] {$\infty$};
\draw[SsevenInk!65,line width=.45pt] (0,0) rectangle (26,26);
\draw[SsevenCopper,line width=.9pt,dash pattern=on 2pt off 1.2pt] (19,19) rectangle (26,26);
\end{scope}
\node[anchor=south,font=\small] at (2.04,.12) {$\log\alpha=0.25$};\end{tikzpicture}\end{minipage}\hfill
\begin{minipage}[c]{.49\linewidth}\centering
\begin{tikzpicture}
\begin{scope}[x=0.157cm,y=-0.157cm]
\fill[SsevenIvory] (0,0) rectangle (26,26);
\fill[SsevenDeep!82.5!SsevenIvory] (1,0) rectangle (26,1);
\fill[SsevenDeep!82.5!SsevenIvory] (0,1) rectangle (1,2);
\fill[SsevenDeep!65!SsevenIvory] (2,1) rectangle (26,2);
\fill[SsevenDeep!82.5!SsevenIvory] (0,2) rectangle (1,3);
\fill[SsevenDeep!65!SsevenIvory] (1,2) rectangle (2,3);
\fill[SsevenDeep!47.5!SsevenIvory] (3,2) rectangle (26,3);
\fill[SsevenDeep!82.5!SsevenIvory] (0,3) rectangle (1,4);
\fill[SsevenDeep!65!SsevenIvory] (1,3) rectangle (2,4);
\fill[SsevenDeep!47.5!SsevenIvory] (2,3) rectangle (3,4);
\fill[SsevenDeep!30!SsevenIvory] (4,3) rectangle (26,4);
\fill[SsevenDeep!82.5!SsevenIvory] (0,4) rectangle (1,5);
\fill[SsevenDeep!65!SsevenIvory] (1,4) rectangle (2,5);
\fill[SsevenDeep!47.5!SsevenIvory] (2,4) rectangle (3,5);
\fill[SsevenDeep!30!SsevenIvory] (3,4) rectangle (4,5);
\fill[SsevenDeep!12.5!SsevenIvory] (5,4) rectangle (26,5);
\fill[SsevenDeep!82.5!SsevenIvory] (0,5) rectangle (1,6);
\fill[SsevenDeep!65!SsevenIvory] (1,5) rectangle (2,6);
\fill[SsevenDeep!47.5!SsevenIvory] (2,5) rectangle (3,6);
\fill[SsevenDeep!30!SsevenIvory] (3,5) rectangle (4,6);
\fill[SsevenDeep!12.5!SsevenIvory] (4,5) rectangle (5,6);
\fill[SsevenDeep!2.5!SsevenIvory] (6,5) rectangle (26,6);
\fill[SsevenDeep!82.5!SsevenIvory] (0,6) rectangle (1,7);
\fill[SsevenDeep!65!SsevenIvory] (1,6) rectangle (2,7);
\fill[SsevenDeep!47.5!SsevenIvory] (2,6) rectangle (3,7);
\fill[SsevenDeep!30!SsevenIvory] (3,6) rectangle (4,7);
\fill[SsevenDeep!12.5!SsevenIvory] (4,6) rectangle (5,7);
\fill[SsevenDeep!2.5!SsevenIvory] (5,6) rectangle (6,7);
\fill[SsevenDeep!82.5!SsevenIvory] (0,7) rectangle (1,8);
\fill[SsevenDeep!65!SsevenIvory] (1,7) rectangle (2,8);
\fill[SsevenDeep!47.5!SsevenIvory] (2,7) rectangle (3,8);
\fill[SsevenDeep!30!SsevenIvory] (3,7) rectangle (4,8);
\fill[SsevenDeep!12.5!SsevenIvory] (4,7) rectangle (5,8);
\fill[SsevenDeep!2.5!SsevenIvory] (5,7) rectangle (6,8);
\fill[SsevenDeep!82.5!SsevenIvory] (0,8) rectangle (1,9);
\fill[SsevenDeep!65!SsevenIvory] (1,8) rectangle (2,9);
\fill[SsevenDeep!47.5!SsevenIvory] (2,8) rectangle (3,9);
\fill[SsevenDeep!30!SsevenIvory] (3,8) rectangle (4,9);
\fill[SsevenDeep!12.5!SsevenIvory] (4,8) rectangle (5,9);
\fill[SsevenDeep!2.5!SsevenIvory] (5,8) rectangle (6,9);
\fill[SsevenDeep!82.5!SsevenIvory] (0,9) rectangle (1,10);
\fill[SsevenDeep!65!SsevenIvory] (1,9) rectangle (2,10);
\fill[SsevenDeep!47.5!SsevenIvory] (2,9) rectangle (3,10);
\fill[SsevenDeep!30!SsevenIvory] (3,9) rectangle (4,10);
\fill[SsevenDeep!12.5!SsevenIvory] (4,9) rectangle (5,10);
\fill[SsevenDeep!2.5!SsevenIvory] (5,9) rectangle (6,10);
\fill[SsevenDeep!82.5!SsevenIvory] (0,10) rectangle (1,11);
\fill[SsevenDeep!65!SsevenIvory] (1,10) rectangle (2,11);
\fill[SsevenDeep!47.5!SsevenIvory] (2,10) rectangle (3,11);
\fill[SsevenDeep!30!SsevenIvory] (3,10) rectangle (4,11);
\fill[SsevenDeep!12.5!SsevenIvory] (4,10) rectangle (5,11);
\fill[SsevenDeep!2.5!SsevenIvory] (5,10) rectangle (6,11);
\fill[SsevenDeep!82.5!SsevenIvory] (0,11) rectangle (1,12);
\fill[SsevenDeep!65!SsevenIvory] (1,11) rectangle (2,12);
\fill[SsevenDeep!47.5!SsevenIvory] (2,11) rectangle (3,12);
\fill[SsevenDeep!30!SsevenIvory] (3,11) rectangle (4,12);
\fill[SsevenDeep!12.5!SsevenIvory] (4,11) rectangle (5,12);
\fill[SsevenDeep!2.5!SsevenIvory] (5,11) rectangle (6,12);
\fill[SsevenDeep!82.5!SsevenIvory] (0,12) rectangle (1,13);
\fill[SsevenDeep!65!SsevenIvory] (1,12) rectangle (2,13);
\fill[SsevenDeep!47.5!SsevenIvory] (2,12) rectangle (3,13);
\fill[SsevenDeep!30!SsevenIvory] (3,12) rectangle (4,13);
\fill[SsevenDeep!12.5!SsevenIvory] (4,12) rectangle (5,13);
\fill[SsevenDeep!2.5!SsevenIvory] (5,12) rectangle (6,13);
\fill[SsevenDeep!82.5!SsevenIvory] (0,13) rectangle (1,14);
\fill[SsevenDeep!65!SsevenIvory] (1,13) rectangle (2,14);
\fill[SsevenDeep!47.5!SsevenIvory] (2,13) rectangle (3,14);
\fill[SsevenDeep!30!SsevenIvory] (3,13) rectangle (4,14);
\fill[SsevenDeep!12.5!SsevenIvory] (4,13) rectangle (5,14);
\fill[SsevenDeep!2.5!SsevenIvory] (5,13) rectangle (6,14);
\fill[SsevenDeep!82.5!SsevenIvory] (0,14) rectangle (1,15);
\fill[SsevenDeep!65!SsevenIvory] (1,14) rectangle (2,15);
\fill[SsevenDeep!47.5!SsevenIvory] (2,14) rectangle (3,15);
\fill[SsevenDeep!30!SsevenIvory] (3,14) rectangle (4,15);
\fill[SsevenDeep!12.5!SsevenIvory] (4,14) rectangle (5,15);
\fill[SsevenDeep!2.5!SsevenIvory] (5,14) rectangle (6,15);
\fill[SsevenDeep!82.5!SsevenIvory] (0,15) rectangle (1,16);
\fill[SsevenDeep!65!SsevenIvory] (1,15) rectangle (2,16);
\fill[SsevenDeep!47.5!SsevenIvory] (2,15) rectangle (3,16);
\fill[SsevenDeep!30!SsevenIvory] (3,15) rectangle (4,16);
\fill[SsevenDeep!12.5!SsevenIvory] (4,15) rectangle (5,16);
\fill[SsevenDeep!2.5!SsevenIvory] (5,15) rectangle (6,16);
\fill[SsevenDeep!82.5!SsevenIvory] (0,16) rectangle (1,17);
\fill[SsevenDeep!65!SsevenIvory] (1,16) rectangle (2,17);
\fill[SsevenDeep!47.5!SsevenIvory] (2,16) rectangle (3,17);
\fill[SsevenDeep!30!SsevenIvory] (3,16) rectangle (4,17);
\fill[SsevenDeep!12.5!SsevenIvory] (4,16) rectangle (5,17);
\fill[SsevenDeep!2.5!SsevenIvory] (5,16) rectangle (6,17);
\fill[SsevenDeep!82.5!SsevenIvory] (0,17) rectangle (1,18);
\fill[SsevenDeep!65!SsevenIvory] (1,17) rectangle (2,18);
\fill[SsevenDeep!47.5!SsevenIvory] (2,17) rectangle (3,18);
\fill[SsevenDeep!30!SsevenIvory] (3,17) rectangle (4,18);
\fill[SsevenDeep!12.5!SsevenIvory] (4,17) rectangle (5,18);
\fill[SsevenDeep!2.5!SsevenIvory] (5,17) rectangle (6,18);
\fill[SsevenDeep!82.5!SsevenIvory] (0,18) rectangle (1,19);
\fill[SsevenDeep!65!SsevenIvory] (1,18) rectangle (2,19);
\fill[SsevenDeep!47.5!SsevenIvory] (2,18) rectangle (3,19);
\fill[SsevenDeep!30!SsevenIvory] (3,18) rectangle (4,19);
\fill[SsevenDeep!12.5!SsevenIvory] (4,18) rectangle (5,19);
\fill[SsevenDeep!2.5!SsevenIvory] (5,18) rectangle (6,19);
\fill[SsevenDeep!82.5!SsevenIvory] (0,19) rectangle (1,20);
\fill[SsevenDeep!65!SsevenIvory] (1,19) rectangle (2,20);
\fill[SsevenDeep!47.5!SsevenIvory] (2,19) rectangle (3,20);
\fill[SsevenDeep!30!SsevenIvory] (3,19) rectangle (4,20);
\fill[SsevenDeep!12.5!SsevenIvory] (4,19) rectangle (5,20);
\fill[SsevenDeep!2.5!SsevenIvory] (5,19) rectangle (6,20);
\fill[SsevenDeep!82.5!SsevenIvory] (0,20) rectangle (1,21);
\fill[SsevenDeep!65!SsevenIvory] (1,20) rectangle (2,21);
\fill[SsevenDeep!47.5!SsevenIvory] (2,20) rectangle (3,21);
\fill[SsevenDeep!30!SsevenIvory] (3,20) rectangle (4,21);
\fill[SsevenDeep!12.5!SsevenIvory] (4,20) rectangle (5,21);
\fill[SsevenDeep!2.5!SsevenIvory] (5,20) rectangle (6,21);
\fill[SsevenDeep!82.5!SsevenIvory] (0,21) rectangle (1,22);
\fill[SsevenDeep!65!SsevenIvory] (1,21) rectangle (2,22);
\fill[SsevenDeep!47.5!SsevenIvory] (2,21) rectangle (3,22);
\fill[SsevenDeep!30!SsevenIvory] (3,21) rectangle (4,22);
\fill[SsevenDeep!12.5!SsevenIvory] (4,21) rectangle (5,22);
\fill[SsevenDeep!2.5!SsevenIvory] (5,21) rectangle (6,22);
\fill[SsevenDeep!82.5!SsevenIvory] (0,22) rectangle (1,23);
\fill[SsevenDeep!65!SsevenIvory] (1,22) rectangle (2,23);
\fill[SsevenDeep!47.5!SsevenIvory] (2,22) rectangle (3,23);
\fill[SsevenDeep!30!SsevenIvory] (3,22) rectangle (4,23);
\fill[SsevenDeep!12.5!SsevenIvory] (4,22) rectangle (5,23);
\fill[SsevenDeep!2.5!SsevenIvory] (5,22) rectangle (6,23);
\fill[SsevenDeep!82.5!SsevenIvory] (0,23) rectangle (1,24);
\fill[SsevenDeep!65!SsevenIvory] (1,23) rectangle (2,24);
\fill[SsevenDeep!47.5!SsevenIvory] (2,23) rectangle (3,24);
\fill[SsevenDeep!30!SsevenIvory] (3,23) rectangle (4,24);
\fill[SsevenDeep!12.5!SsevenIvory] (4,23) rectangle (5,24);
\fill[SsevenDeep!2.5!SsevenIvory] (5,23) rectangle (6,24);
\fill[SsevenDeep!82.5!SsevenIvory] (0,24) rectangle (1,25);
\fill[SsevenDeep!65!SsevenIvory] (1,24) rectangle (2,25);
\fill[SsevenDeep!47.5!SsevenIvory] (2,24) rectangle (3,25);
\fill[SsevenDeep!30!SsevenIvory] (3,24) rectangle (4,25);
\fill[SsevenDeep!12.5!SsevenIvory] (4,24) rectangle (5,25);
\fill[SsevenDeep!2.5!SsevenIvory] (5,24) rectangle (6,25);
\fill[SsevenDeep!82.5!SsevenIvory] (0,25) rectangle (1,26);
\fill[SsevenDeep!65!SsevenIvory] (1,25) rectangle (2,26);
\fill[SsevenDeep!47.5!SsevenIvory] (2,25) rectangle (3,26);
\fill[SsevenDeep!30!SsevenIvory] (3,25) rectangle (4,26);
\fill[SsevenDeep!12.5!SsevenIvory] (4,25) rectangle (5,26);
\fill[SsevenDeep!2.5!SsevenIvory] (5,25) rectangle (6,26);
\draw[SsevenInk] (0.5,26) -- ++(0,.52) node[below,font=\scriptsize] {$1/8$};
\draw[SsevenInk] (0,0.5) -- ++(-.52,0) node[left,font=\scriptsize] {$1/8$};
\draw[SsevenInk] (6.5,26) -- ++(0,.52) node[below,font=\scriptsize] {$.72$};
\draw[SsevenInk] (0,6.5) -- ++(-.52,0) node[left,font=\scriptsize] {$.72$};
\draw[SsevenInk] (14.5,26) -- ++(0,.52) node[below,font=\scriptsize] {$1.5$};
\draw[SsevenInk] (0,14.5) -- ++(-.52,0) node[left,font=\scriptsize] {$1.5$};
\draw[SsevenInk] (25.5,26) -- ++(0,.52) node[below,font=\scriptsize] {$\infty$};
\draw[SsevenInk] (0,25.5) -- ++(-.52,0) node[left,font=\scriptsize] {$\infty$};
\draw[SsevenInk!65,line width=.45pt] (0,0) rectangle (26,26);
\draw[SsevenCopper,line width=.9pt,dash pattern=on 2pt off 1.2pt] (6,6) rectangle (26,26);
\end{scope}
\node[anchor=south,font=\small] at (2.04,.12) {$\log\alpha=0.75$};\end{tikzpicture}\end{minipage}
\par\smallskip\begin{tikzpicture}[x=.13cm,y=1cm]
\node[anchor=east,font=\scriptsize] at (-1,.095) {geodesic distance};
\fill[SsevenDeep!0!SsevenIvory] (0,0) rectangle (1,.19);
\fill[SsevenDeep!2.5!SsevenIvory] (1,0) rectangle (2,.19);
\fill[SsevenDeep!5!SsevenIvory] (2,0) rectangle (3,.19);
\fill[SsevenDeep!7.5!SsevenIvory] (3,0) rectangle (4,.19);
\fill[SsevenDeep!10!SsevenIvory] (4,0) rectangle (5,.19);
\fill[SsevenDeep!12.5!SsevenIvory] (5,0) rectangle (6,.19);
\fill[SsevenDeep!15!SsevenIvory] (6,0) rectangle (7,.19);
\fill[SsevenDeep!17.5!SsevenIvory] (7,0) rectangle (8,.19);
\fill[SsevenDeep!20!SsevenIvory] (8,0) rectangle (9,.19);
\fill[SsevenDeep!22.5!SsevenIvory] (9,0) rectangle (10,.19);
\fill[SsevenDeep!25!SsevenIvory] (10,0) rectangle (11,.19);
\fill[SsevenDeep!27.5!SsevenIvory] (11,0) rectangle (12,.19);
\fill[SsevenDeep!30!SsevenIvory] (12,0) rectangle (13,.19);
\fill[SsevenDeep!32.5!SsevenIvory] (13,0) rectangle (14,.19);
\fill[SsevenDeep!35!SsevenIvory] (14,0) rectangle (15,.19);
\fill[SsevenDeep!37.5!SsevenIvory] (15,0) rectangle (16,.19);
\fill[SsevenDeep!40!SsevenIvory] (16,0) rectangle (17,.19);
\fill[SsevenDeep!42.5!SsevenIvory] (17,0) rectangle (18,.19);
\fill[SsevenDeep!45!SsevenIvory] (18,0) rectangle (19,.19);
\fill[SsevenDeep!47.5!SsevenIvory] (19,0) rectangle (20,.19);
\fill[SsevenDeep!50!SsevenIvory] (20,0) rectangle (21,.19);
\fill[SsevenDeep!52.5!SsevenIvory] (21,0) rectangle (22,.19);
\fill[SsevenDeep!55!SsevenIvory] (22,0) rectangle (23,.19);
\fill[SsevenDeep!57.5!SsevenIvory] (23,0) rectangle (24,.19);
\fill[SsevenDeep!60!SsevenIvory] (24,0) rectangle (25,.19);
\fill[SsevenDeep!62.5!SsevenIvory] (25,0) rectangle (26,.19);
\fill[SsevenDeep!65!SsevenIvory] (26,0) rectangle (27,.19);
\fill[SsevenDeep!67.5!SsevenIvory] (27,0) rectangle (28,.19);
\fill[SsevenDeep!70!SsevenIvory] (28,0) rectangle (29,.19);
\fill[SsevenDeep!72.5!SsevenIvory] (29,0) rectangle (30,.19);
\fill[SsevenDeep!75!SsevenIvory] (30,0) rectangle (31,.19);
\fill[SsevenDeep!77.5!SsevenIvory] (31,0) rectangle (32,.19);
\fill[SsevenDeep!80!SsevenIvory] (32,0) rectangle (33,.19);
\fill[SsevenDeep!82.5!SsevenIvory] (33,0) rectangle (34,.19);
\fill[SsevenDeep!85!SsevenIvory] (34,0) rectangle (35,.19);
\fill[SsevenDeep!87.5!SsevenIvory] (35,0) rectangle (36,.19);
\fill[SsevenDeep!90!SsevenIvory] (36,0) rectangle (37,.19);
\fill[SsevenDeep!92.5!SsevenIvory] (37,0) rectangle (38,.19);
\fill[SsevenDeep!95!SsevenIvory] (38,0) rectangle (39,.19);
\fill[SsevenDeep!97.5!SsevenIvory] (39,0) rectangle (40,.19);
\fill[SsevenDeep!100!SsevenIvory] (40,0) rectangle (41,.19);
\draw[SsevenInk!55,thin] (0,0) rectangle (41,.19);
\draw[SsevenInk] (0.5,0)--++(0,-.035) node[below,font=\scriptsize,inner sep=1pt] {0};
\draw[SsevenInk] (10.5,0)--++(0,-.035) node[below,font=\scriptsize,inner sep=1pt] {0.5};
\draw[SsevenInk] (20.5,0)--++(0,-.035) node[below,font=\scriptsize,inner sep=1pt] {1};
\draw[SsevenInk] (30.5,0)--++(0,-.035) node[below,font=\scriptsize,inner sep=1pt] {1.5};
\draw[SsevenInk] (40.5,0)--++(0,-.035) node[below,font=\scriptsize,inner sep=1pt] {2};
\end{tikzpicture}
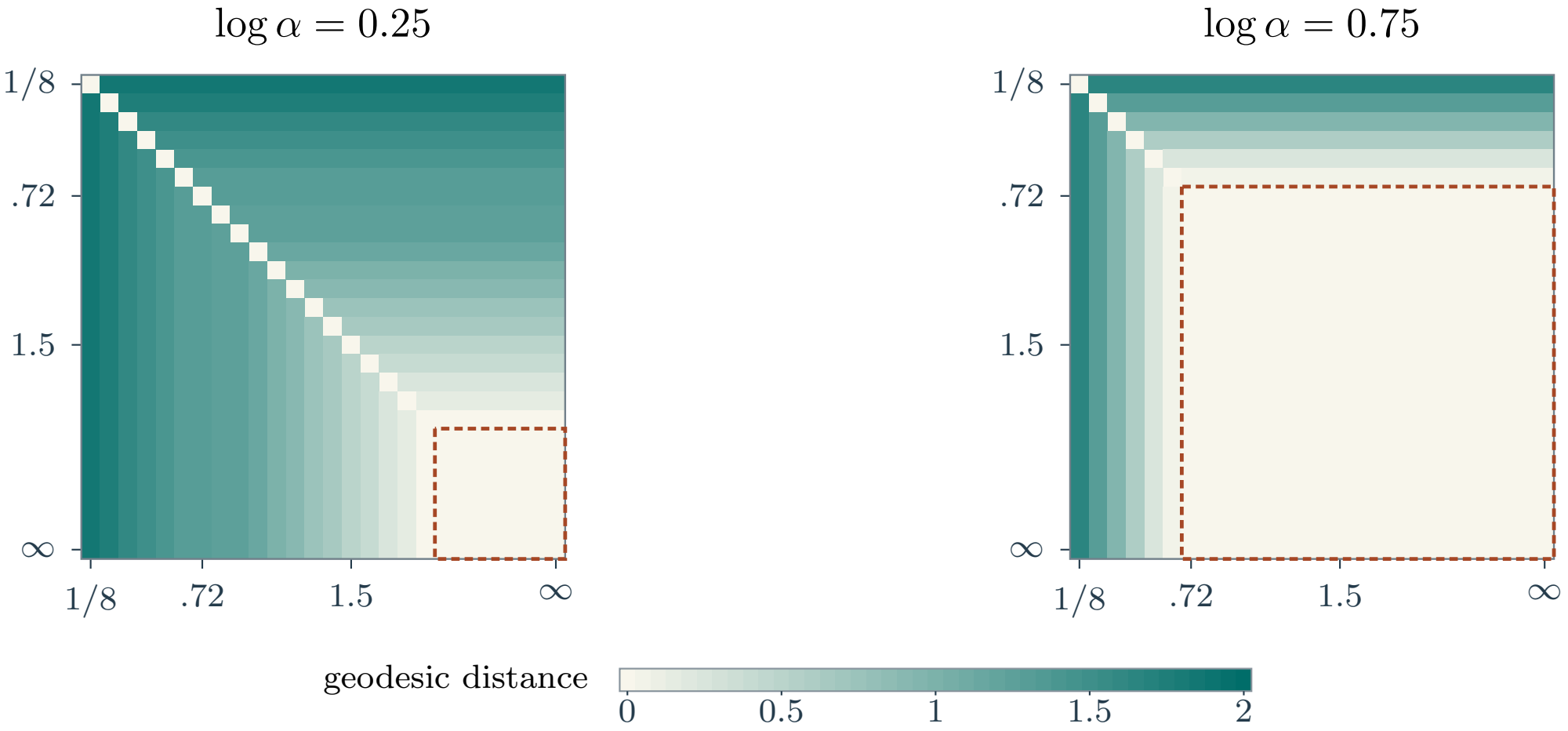
\caption{All geodesic distances at depth 32 under two choices of the power.
Both axes list the same 26 indices in increasing order, from left to right and from top to bottom. The outlined square contains the indices $a\ge C$ whose limiting mutual distances vanish. It contains 7 features on the left and 20 on the right. In the critical layer the observed pair already lies inside that square, while features with $a<K$ retain positive distances.}
\label{fig:seven-matrix}
\end{SsevenFigure}

Let $E_N=\max_{a<b}|D_N(a,b)-D_\infty(a,b)|$ and $R_N=-\alpha^{-N}\log D_N(1,\infty)$. Figure~\ref{fig:seven-matrix} shows which features merge. Table~\ref{tab:seven-matrix} measures the error across the entire matrix and, separately, the collapse of the observed pair. At the critical power, $R_N$ approaches $1-K$ even though some other distances remain of order one. Above the critical power, the largest of the 325 distances is already $1.58\times10^{-30}$ at depth eight.

\begin{SsevenTable}
\begin{tabular}{@{}llrrrrl@{}}
\toprule
Quantity & $\log\alpha$ & $N=8$ & $16$ & $32$ & $64$ & limit\\
\midrule
$E_N$ & $1/4$ & .2924 & .03264 & $6.10\times10^{-4}$ & $2.05\times10^{-7}$ & 0\\
        & $3/4$ & .00478 & $1.18\times10^{-5}$ & $7.27\times10^{-11}$ & $<10^{-13}$ & 0\\
        & $1$   & $1.58\times10^{-30}$ & $<10^{-300}$ & $<10^{-300}$ & $<10^{-300}$ & 0\\
\addlinespace
$R_N$ & $3/4$ & .296041 & .280342 & .280266 & .280266 & $1-K$\\
        & $1$   & .898019 & .985908 & .999742 & .99999991 & $1$\\
\bottomrule
\end{tabular}
\caption{Matrix error for \eqref{eq:bounded-hierarchy} and observed-pair decay
for \eqref{eq:bounded-distance-rate}. For $C=0$ the thresholds in the table
are evaluated from the maximum log distance.}\label{tab:seven-matrix}
\end{SsevenTable}

Small angular separations make a direct subtraction of hyperbolic cosines
ill-conditioned. We evaluated the half-angle formula in logarithmic coordinates, keeping $\log D_N$ after $D_N$ fell below floating-point range. As a check, we independently iterated the curvature in 80-decimal-digit arithmetic and used the polar cosine law in half-distance form for five pairs at nine depths in all three regimes. The largest absolute distance discrepancy over these 135 comparisons was $4.7\times10^{-15}$.

\SsevenPage
\subsection{Changing the switch frequency at fixed edge marginals}\label{sub:seven-switch} 

Consider the two equal-radius edges with $s_A=\sin(\pi/12)$ and $s_B=\sin(\pi/4)$, where $s_i$ is the sine of half the edge angle. Start with a fair edge choice and switch to the other edge independently with probability $p$ at each transition. Each edge then has probability $1/2$ at
every depth, for every $p$. Varying $p$ changes the lengths of the runs. We set $\eta=1$, $\tau=3/4$, and $\rho_0=\kappa_0=1$, and compare the gain assignments $(\xi_A,\xi_B)=(3/4,1/4),(1/4,3/4),(1/2,1/2)$.

Write $x=\log(\sqrt\kappa\rho)$, $Q_i(x)=e^{-x}\operatorname{arsinh}(s_i\sinh(e^x))$, and $F_i(x)=x+(1-\xi_i)(\tau-Q_i(x))$. For each of the nine probabilities $p\in\{0,1/64,1/32,1/16,1/8,1/4,1/2,3/4,1\}$, we simulated 96 independent schedules. After $B=1024$ initial layers, we measured $$
\widehat G_{B,N}=\frac{2(\ell_{B+N}-\ell_B)}{N},\qquad N=8192. $$ With random seed 14071 we reused each schedule across all three gain assignments. An independent estimate of the stationary drift $G(p)$ transports mass on a grid between the fixed points $\chi_B<\chi_A$ of $F_B,F_A$. A mass at $(x,i)$ first moves to $F_i(x)$, splits between the two adjacent grid points by linear interpolation, and then assigns probability $p$ to changing edge. The stationary mean of $2(\tau-Q_i(x))$ gives the drift. We used the fixed edge and alternating-edge solutions at $p=0$ and $1$. On the nine point sweep, doubling the number of grid intervals from 1000 to 2000 changed the estimates by at most $1.9\times10^{-7}$.

\begin{SsevenFigure}
\begin{minipage}[c]{.49\linewidth}\centering
\begin{tikzpicture}\begin{axis}[SsevenAxis,width=.99\linewidth,height=5.3cm,xmin=-.025,xmax=1.04,ymin=-.14,ymax=.23,xtick={0,.25,.5,.75,1},ytick={-.1,0,.1,.2},xlabel={switch probability $p$},ylabel={drift $G(p)$},legend style={at={(.98,.51)},anchor=east}]
\addplot[SsevenTeal,solid,thick] coordinates {(0,0) (0.015625,0.05365614417) (0.03125,0.0846573044) (0.0625,0.1198255676) (0.125,0.1526300555) (0.25,0.1785046516) (0.5,0.1964689589) (0.75,0.2037931781) (1,0.2078345265)};
\addlegendentry{$\xi_A>\xi_B$}
\addplot[SsevenTeal,only marks,mark=*,mark size=1.35pt,forget plot] coordinates {(0,0) (0.015625,0.05369381014) (0.03125,0.08432632667) (0.0625,0.1204197131) (0.125,0.1529225693) (0.25,0.1785835608) (0.5,0.1964000898) (0.75,0.2037905291) (1,0.2078345265)};
\addplot[SsevenCopper,dashed,thick] coordinates {(0,0) (0.015625,-0.04552688005) (0.03125,-0.0664529655) (0.0625,-0.08639648037) (0.125,-0.1011417413) (0.25,-0.1097605924) (0.5,-0.1140952336) (0.75,-0.1154942157) (1,-0.1161805957)};
\addlegendentry{$\xi_A<\xi_B$}
\addplot[SsevenCopper,only marks,mark=triangle*,mark size=1.35pt,forget plot] coordinates {(0,-2.13344184e-13) (0.015625,-0.04603413266) (0.03125,-0.06622530503) (0.0625,-0.08703482457) (0.125,-0.1009814769) (0.25,-0.1096354046) (0.5,-0.1142253135) (0.75,-0.1155124903) (1,-0.1161805957)};
\addplot[SsevenBlue,densely dotted,thick] coordinates {(0,0) (0.015625,-2.567390744e-16) (0.03125,-4.163336342e-16) (0.0625,3.885780586e-15) (0.125,1.283695372e-13) (0.25,1.311450948e-13) (0.5,7.022160631e-14) (0.75,3.799738302e-14) (1,0)};
\addlegendentry{$\xi_A=\xi_B$}
\addplot[SsevenBlue,only marks,mark=square*,mark size=1.35pt,forget plot] coordinates {(0,0) (0.015625,-0.0001353816423) (0.03125,5.608992105e-05) (0.0625,-4.840141001e-05) (0.125,1.656985868e-05) (0.25,-2.528548391e-05) (0.5,-1.079238663e-05) (0.75,3.080255205e-06) (1,0)};
\end{axis}\end{tikzpicture}
\end{minipage}\hfill
\begin{minipage}[c]{.49\linewidth}\centering
\begin{tikzpicture}\begin{axis}[SsevenAxis,width=.99\linewidth,height=5.3cm,xmin=1.6,xmax=12.45,ymin=0,ymax=5.45,xtick={2,4,6,8,10,12},ytick={0,1,2,3,4,5},xlabel={$k$ with $p=2^{-k}$},ylabel={$|G(p)|/p$}]
\addplot[SsevenTeal,solid,thick,mark=*,mark size=1.65pt] coordinates {(2,0.7140186066) (4,1.917209081) (6,3.433993227) (8,4.317263213) (10,4.618124412) (12,4.700319449)};
\addplot[SsevenCopper,dashed,thick,mark=triangle*,mark size=1.65pt] coordinates {(2,0.4390423697) (4,1.382343686) (6,2.913720323) (8,4.074680673) (10,4.543928284) (12,4.680728786)};
\addplot[SsevenBlue,densely dotted,thick] coordinates {(2,4.728401012) (12,4.728401012)};
\node[anchor=south east,font=\scriptsize,text=SsevenBlue] at (axis cs:11.9,4.75) {rare-switch limit};
\end{axis}\end{tikzpicture}
\end{minipage}
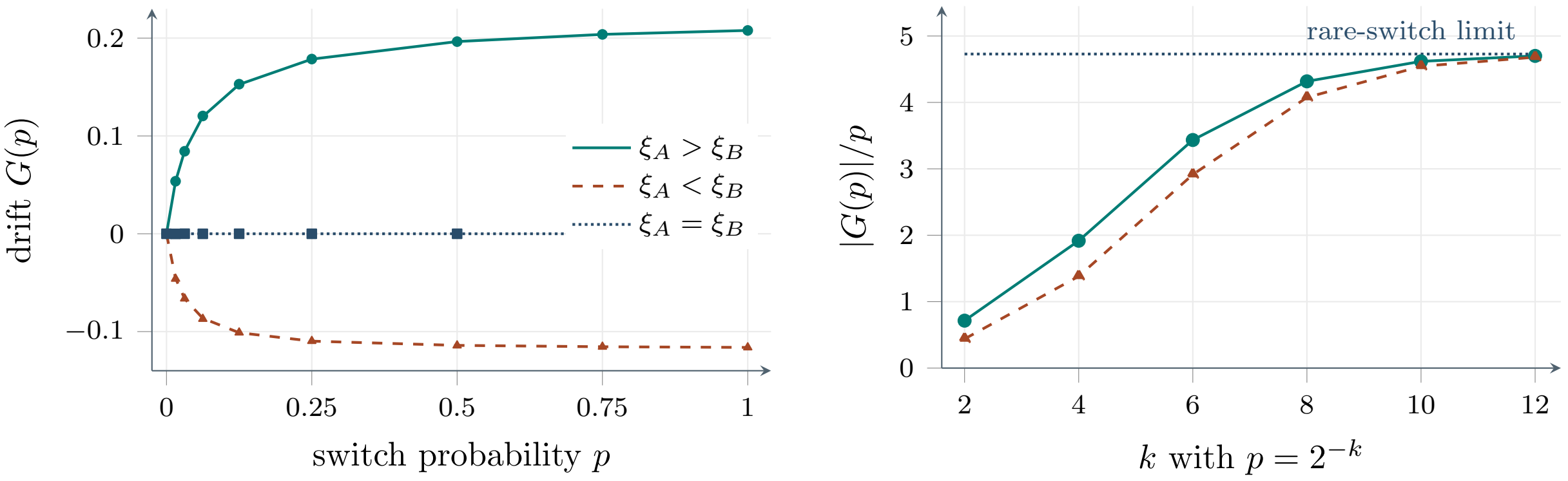
\caption{Left, the markers give mean log-curvature drift over 96 paths. Lines
join the independently computed stationary values. Positive drift corresponds
to the larger gain on the narrower edge. Right, the drift magnitude per switch
for the two unequal-gain assignments, computed on the finer grid. The dotted
line is the limiting magnitude derived below.}\label{fig:seven-switch}
\end{SsevenFigure}

Figure~\ref{fig:seven-switch} shows the effect of changing the order of
otherwise equally frequent observations. With the larger gain on edge $A$ and $p=1/16$, the
mean was $0.12042$ (Monte Carlo standard error $0.00034$).
At $p=1/2$ it rose to $0.19640$ ($0.00007$), and reversing the gains
gave $-0.11423$ ($0.00011$) at the same switch probability.
At $p=1$ the deterministic period formula \eqref{eq:six-gamma} gives
$0.207835$ and $-0.116181$. For equal gains,
$\ell_{B+N}-\ell_B=2(x_{B+N}-x_B)$, so bounded shape forces zero
asymptotic drift.

\paragraph{The rare-switch coefficient.}
For these gains, both maps contract $[\chi_B,\chi_A]$ with a common factor
$q<1$. A run has geometric length $L$ on $\{1,2,\ldots\}$, so
$\mathbb E[q^L]=pq/(1-(1-p)q)=O(p)$. Thus the expected distance from
the active fixed point at the end of a run is $O(p)$.
Put $w_i=(1-\xi_i)^{-1}$ and $d=\chi_A-\chi_B$. Each step satisfies
$\Delta\ell=w_i\Delta x$, so in stationarity a complete $A,B$ pair
of runs earns mean half-log increment $(w_A-w_B)d+O(p)$.
Since half the switches start a new $A$-run, there are asymptotically
$p/2$ such pairs per layer. Consequently
\[
 G(p)=p(w_A-w_B)d+O(p^2)\qquad(p\downarrow0).
\]
This gives a quantitative comparison to Theorem~\ref{thm:six-switch-count}.
Here $|w_A-w_B|d=4.72840$. At $p=2^{-12}$, the finer grid gives drift
magnitudes per switch of $4.70032$ and $4.68073$.

\SsevenPage
\subsection{Predicting curvature drift from digit prototypes}\label{sub:seven-digits}
The periodic formula in Proposition~\ref{prop:six-period} takes two angles
as input. To test its sensitivity to how those angles are measured, we used the
1797 handwritten digit images distributed with \texttt{load\_digits}. Each image
has $8\times8$ pixels.\footnote{E. Alpaydin and C. Kaynak,
\emph{Optical Recognition of Handwritten Digits}, UCI Machine Learning Repository (1998), \href{https://doi.org/10.24432/C50P49}{doi:10.24432/C50P49}. The \href{https://scikit-learn.org/stable/modules/generated/sklearn.datasets.load_digits.html}{scikit-learn distribution}
contains the UCI test partition.}
Within each class, we assigned the even-indexed images to calibration and the odd-indexed images to evaluation, counting from zero in the supplied order. This gave 901 calibration images and 896 evaluation images. Within each half, we averaged the 64-dimensional raw pixel vectors for each digit and normalized each class mean to unit length.

For every root digit and every unordered pair of other digits, the root and
each of its two neighbors define an edge. This gives $10\binom{9}{2}=360$ rooted triples. We called the narrower calibration edge $A$ and kept these edge identities on the evaluation half. For each triple we alternated $A,B$ and tested both unequal gain assignments from Section~\ref{sub:seven-switch}, giving 720 cases. We computed $\Gamma_{\rm cal}$ by solving $F_B(F_A(x))=x$ on the calibration prototypes and summing the two increments of $\ell$. The same calculation on the evaluation prototypes gives $\Gamma_{\rm eval}$. Since a period has two layers and $\log\kappa=2\ell$, each $\Gamma$ is also the predicted log-curvature drift per layer.

The independent forward pass used the evaluation vectors themselves. At each
layer we formed the unit-ball points $u=\tanh(z/2)\widehat u$ and
$v=\tanh(z/2)\widehat v$, where $z=\sqrt\kappa\rho$. The Poincar\'e
distance formula gives their normalized observation
\[
 Y=\frac1z\operatorname{arsinh}\!
  \frac{\lVert u-v\rVert}{\sqrt{(1-\lVert u\rVert^2)(1-\lVert v\rVert^2)}}.
\]
We updated $\ell$ and $\log\rho$ separately from their initial values of
zero, with $\eta=1$ and $\tau=3/4$.
At even depths we measured the last complete period through
$\widehat\Gamma_N=(\log\kappa_N-\log\kappa_{N-2})/2$.

\begin{SsevenFigure}
\begin{minipage}[c]{.455\linewidth}\centering
\begin{tikzpicture}[x=1cm,y=1cm,font=\scriptsize]
\node[anchor=south,font=\small] at (2.51,2.52) {Evaluation prototypes};
\fill[SsevenInk!6!white] (0.175,2.215) rectangle (0.350,2.390);
\fill[SsevenInk!62!white] (0.350,2.215) rectangle (0.525,2.390);
\fill[SsevenInk!82!white] (0.525,2.215) rectangle (0.700,2.390);
\fill[SsevenInk!89!white] (0.700,2.215) rectangle (0.875,2.390);
\fill[SsevenInk!77!white] (0.875,2.215) rectangle (1.050,2.390);
\fill[SsevenInk!30!white] (1.050,2.215) rectangle (1.225,2.390);
\fill[SsevenInk!25!white] (0.175,2.040) rectangle (0.350,2.215);
\fill[SsevenInk!91!white] (0.350,2.040) rectangle (0.525,2.215);
\fill[SsevenInk!74!white] (0.525,2.040) rectangle (0.700,2.215);
\fill[SsevenInk!50!white] (0.700,2.040) rectangle (0.875,2.215);
\fill[SsevenInk!38!white] (0.875,2.040) rectangle (1.050,2.215);
\fill[SsevenInk!15!white] (1.050,2.040) rectangle (1.225,2.215);
\fill[SsevenInk!35!white] (0.175,1.865) rectangle (0.350,2.040);
\fill[SsevenInk!90!white] (0.350,1.865) rectangle (0.525,2.040);
\fill[SsevenInk!34!white] (0.525,1.865) rectangle (0.700,2.040);
\fill[SsevenInk!12!white] (0.700,1.865) rectangle (0.875,2.040);
\fill[SsevenInk!2!white] (0.875,1.865) rectangle (1.050,2.040);
\fill[SsevenInk!33!white] (0.175,1.690) rectangle (0.350,1.865);
\fill[SsevenInk!91!white] (0.350,1.690) rectangle (0.525,1.865);
\fill[SsevenInk!77!white] (0.525,1.690) rectangle (0.700,1.865);
\fill[SsevenInk!58!white] (0.700,1.690) rectangle (0.875,1.865);
\fill[SsevenInk!25!white] (0.875,1.690) rectangle (1.050,1.865);
\fill[SsevenInk!2!white] (1.050,1.690) rectangle (1.225,1.865);
\fill[SsevenInk!12!white] (0.175,1.515) rectangle (0.350,1.690);
\fill[SsevenInk!49!white] (0.350,1.515) rectangle (0.525,1.690);
\fill[SsevenInk!52!white] (0.525,1.515) rectangle (0.700,1.690);
\fill[SsevenInk!56!white] (0.700,1.515) rectangle (0.875,1.690);
\fill[SsevenInk!48!white] (0.875,1.515) rectangle (1.050,1.690);
\fill[SsevenInk!11!white] (1.050,1.515) rectangle (1.225,1.690);
\fill[SsevenInk!1!white] (0.175,1.340) rectangle (0.350,1.515);
\fill[SsevenInk!8!white] (0.350,1.340) rectangle (0.525,1.515);
\fill[SsevenInk!22!white] (0.525,1.340) rectangle (0.700,1.515);
\fill[SsevenInk!46!white] (0.700,1.340) rectangle (0.875,1.515);
\fill[SsevenInk!50!white] (0.875,1.340) rectangle (1.050,1.515);
\fill[SsevenInk!15!white] (1.050,1.340) rectangle (1.225,1.515);
\fill[SsevenInk!5!white] (0.175,1.165) rectangle (0.350,1.340);
\fill[SsevenInk!36!white] (0.350,1.165) rectangle (0.525,1.340);
\fill[SsevenInk!52!white] (0.525,1.165) rectangle (0.700,1.340);
\fill[SsevenInk!67!white] (0.700,1.165) rectangle (0.875,1.340);
\fill[SsevenInk!45!white] (0.875,1.165) rectangle (1.050,1.340);
\fill[SsevenInk!10!white] (1.050,1.165) rectangle (1.225,1.340);
\fill[SsevenInk!6!white] (0.175,0.990) rectangle (0.350,1.165);
\fill[SsevenInk!64!white] (0.350,0.990) rectangle (0.525,1.165);
\fill[SsevenInk!91!white] (0.525,0.990) rectangle (0.700,1.165);
\fill[SsevenInk!58!white] (0.700,0.990) rectangle (0.875,1.165);
\fill[SsevenInk!17!white] (0.875,0.990) rectangle (1.050,1.165);
\fill[SsevenInk!2!white] (1.050,0.990) rectangle (1.225,1.165);
\draw[SsevenInk!45,line width=.4pt] (0.00,.99) rectangle (1.40,2.39);
\node at (0.70,.77) {root 5};
\fill[SsevenInk!25!white] (2.150,2.215) rectangle (2.325,2.390);
\fill[SsevenInk!82!white] (2.325,2.215) rectangle (2.500,2.390);
\fill[SsevenInk!68!white] (2.500,2.215) rectangle (2.675,2.390);
\fill[SsevenInk!16!white] (2.675,2.215) rectangle (2.850,2.390);
\fill[SsevenInk!6!white] (1.975,2.040) rectangle (2.150,2.215);
\fill[SsevenInk!78!white] (2.150,2.040) rectangle (2.325,2.215);
\fill[SsevenInk!83!white] (2.325,2.040) rectangle (2.500,2.215);
\fill[SsevenInk!71!white] (2.500,2.040) rectangle (2.675,2.215);
\fill[SsevenInk!69!white] (2.675,2.040) rectangle (2.850,2.215);
\fill[SsevenInk!5!white] (2.850,2.040) rectangle (3.025,2.215);
\fill[SsevenInk!22!white] (1.975,1.865) rectangle (2.150,2.040);
\fill[SsevenInk!90!white] (2.150,1.865) rectangle (2.325,2.040);
\fill[SsevenInk!33!white] (2.325,1.865) rectangle (2.500,2.040);
\fill[SsevenInk!15!white] (2.500,1.865) rectangle (2.675,2.040);
\fill[SsevenInk!77!white] (2.675,1.865) rectangle (2.850,2.040);
\fill[SsevenInk!21!white] (2.850,1.865) rectangle (3.025,2.040);
\fill[SsevenInk!32!white] (1.975,1.690) rectangle (2.150,1.865);
\fill[SsevenInk!81!white] (2.150,1.690) rectangle (2.325,1.865);
\fill[SsevenInk!15!white] (2.325,1.690) rectangle (2.500,1.865);
\fill[SsevenInk!1!white] (2.500,1.690) rectangle (2.675,1.865);
\fill[SsevenInk!58!white] (2.675,1.690) rectangle (2.850,1.865);
\fill[SsevenInk!40!white] (2.850,1.690) rectangle (3.025,1.865);
\fill[SsevenInk!37!white] (1.975,1.515) rectangle (2.150,1.690);
\fill[SsevenInk!74!white] (2.150,1.515) rectangle (2.325,1.690);
\fill[SsevenInk!6!white] (2.325,1.515) rectangle (2.500,1.690);
\fill[SsevenInk!55!white] (2.675,1.515) rectangle (2.850,1.690);
\fill[SsevenInk!45!white] (2.850,1.515) rectangle (3.025,1.690);
\fill[SsevenInk!21!white] (1.975,1.340) rectangle (2.150,1.515);
\fill[SsevenInk!84!white] (2.150,1.340) rectangle (2.325,1.515);
\fill[SsevenInk!10!white] (2.325,1.340) rectangle (2.500,1.515);
\fill[SsevenInk!8!white] (2.500,1.340) rectangle (2.675,1.515);
\fill[SsevenInk!70!white] (2.675,1.340) rectangle (2.850,1.515);
\fill[SsevenInk!38!white] (2.850,1.340) rectangle (3.025,1.515);
\fill[SsevenInk!4!white] (1.975,1.165) rectangle (2.150,1.340);
\fill[SsevenInk!81!white] (2.150,1.165) rectangle (2.325,1.340);
\fill[SsevenInk!63!white] (2.325,1.165) rectangle (2.500,1.340);
\fill[SsevenInk!64!white] (2.500,1.165) rectangle (2.675,1.340);
\fill[SsevenInk!83!white] (2.675,1.165) rectangle (2.850,1.340);
\fill[SsevenInk!17!white] (2.850,1.165) rectangle (3.025,1.340);
\fill[SsevenInk!25!white] (2.150,0.990) rectangle (2.325,1.165);
\fill[SsevenInk!83!white] (2.325,0.990) rectangle (2.500,1.165);
\fill[SsevenInk!83!white] (2.500,0.990) rectangle (2.675,1.165);
\fill[SsevenInk!36!white] (2.675,0.990) rectangle (2.850,1.165);
\fill[SsevenInk!2!white] (2.850,0.990) rectangle (3.025,1.165);
\draw[SsevenInk!45,line width=.4pt] (1.80,.99) rectangle (3.20,2.39);
\node at (2.50,.77) {digit 0 ($A$)};
\fill[SsevenInk!17!white] (3.950,2.215) rectangle (4.125,2.390);
\fill[SsevenInk!55!white] (4.125,2.215) rectangle (4.300,2.390);
\fill[SsevenInk!65!white] (4.300,2.215) rectangle (4.475,2.390);
\fill[SsevenInk!39!white] (4.475,2.215) rectangle (4.650,2.390);
\fill[SsevenInk!6!white] (4.650,2.215) rectangle (4.825,2.390);
\fill[SsevenInk!1!white] (3.775,2.040) rectangle (3.950,2.215);
\fill[SsevenInk!29!white] (3.950,2.040) rectangle (4.125,2.215);
\fill[SsevenInk!80!white] (4.125,2.040) rectangle (4.300,2.215);
\fill[SsevenInk!86!white] (4.300,2.040) rectangle (4.475,2.215);
\fill[SsevenInk!55!white] (4.475,2.040) rectangle (4.650,2.215);
\fill[SsevenInk!8!white] (4.650,2.040) rectangle (4.825,2.215);
\fill[SsevenInk!9!white] (3.775,1.865) rectangle (3.950,2.040);
\fill[SsevenInk!51!white] (3.950,1.865) rectangle (4.125,2.040);
\fill[SsevenInk!93!white] (4.125,1.865) rectangle (4.300,2.040);
\fill[SsevenInk!87!white] (4.300,1.865) rectangle (4.475,2.040);
\fill[SsevenInk!47!white] (4.475,1.865) rectangle (4.650,2.040);
\fill[SsevenInk!5!white] (4.650,1.865) rectangle (4.825,2.040);
\fill[SsevenInk!15!white] (3.775,1.690) rectangle (3.950,1.865);
\fill[SsevenInk!61!white] (3.950,1.690) rectangle (4.125,1.865);
\fill[SsevenInk!87!white] (4.125,1.690) rectangle (4.300,1.865);
\fill[SsevenInk!84!white] (4.300,1.690) rectangle (4.475,1.865);
\fill[SsevenInk!40!white] (4.475,1.690) rectangle (4.650,1.865);
\fill[SsevenInk!3!white] (4.650,1.690) rectangle (4.825,1.865);
\fill[SsevenInk!7!white] (3.775,1.515) rectangle (3.950,1.690);
\fill[SsevenInk!46!white] (3.950,1.515) rectangle (4.125,1.690);
\fill[SsevenInk!73!white] (4.125,1.515) rectangle (4.300,1.690);
\fill[SsevenInk!83!white] (4.300,1.515) rectangle (4.475,1.690);
\fill[SsevenInk!34!white] (4.475,1.515) rectangle (4.650,1.690);
\fill[SsevenInk!2!white] (4.650,1.515) rectangle (4.825,1.690);
\fill[SsevenInk!3!white] (3.775,1.340) rectangle (3.950,1.515);
\fill[SsevenInk!34!white] (3.950,1.340) rectangle (4.125,1.515);
\fill[SsevenInk!64!white] (4.125,1.340) rectangle (4.300,1.515);
\fill[SsevenInk!82!white] (4.300,1.340) rectangle (4.475,1.515);
\fill[SsevenInk!34!white] (4.475,1.340) rectangle (4.650,1.515);
\fill[SsevenInk!2!white] (4.650,1.340) rectangle (4.825,1.515);
\fill[SsevenInk!1!white] (3.775,1.165) rectangle (3.950,1.340);
\fill[SsevenInk!30!white] (3.950,1.165) rectangle (4.125,1.340);
\fill[SsevenInk!67!white] (4.125,1.165) rectangle (4.300,1.340);
\fill[SsevenInk!86!white] (4.300,1.165) rectangle (4.475,1.340);
\fill[SsevenInk!47!white] (4.475,1.165) rectangle (4.650,1.340);
\fill[SsevenInk!11!white] (4.650,1.165) rectangle (4.825,1.340);
\fill[SsevenInk!3!white] (4.825,1.165) rectangle (5.000,1.340);
\fill[SsevenInk!15!white] (3.950,0.990) rectangle (4.125,1.165);
\fill[SsevenInk!55!white] (4.125,0.990) rectangle (4.300,1.165);
\fill[SsevenInk!81!white] (4.300,0.990) rectangle (4.475,1.165);
\fill[SsevenInk!54!white] (4.475,0.990) rectangle (4.650,1.165);
\fill[SsevenInk!19!white] (4.650,0.990) rectangle (4.825,1.165);
\fill[SsevenInk!8!white] (4.825,0.990) rectangle (5.000,1.165);
\draw[SsevenInk!45,line width=.4pt] (3.60,.99) rectangle (5.00,2.39);
\node at (4.30,.77) {digit 1 ($B$)};
\node[font=\small] at (2.51,.21) {$s_A<s_B$ on calibration};
\node[font=\small,text=SsevenCopper] at (2.51,-.19) {$s_A>s_B$ on evaluation};
\end{tikzpicture}\end{minipage}\hfill
\begin{minipage}[c]{.535\linewidth}\centering
\begin{tikzpicture}\begin{axis}[SsevenAxis,width=.96\linewidth,height=5.9cm,axis equal image,xmin=-.09,xmax=.09,ymin=-.09,ymax=.09,xtick={-.08,-.04,0,.04,.08},ytick={-.08,-.04,0,.04,.08},xticklabels={-.08,-.04,0,.04,.08},yticklabels={-.08,-.04,0,.04,.08},xlabel={prediction from calibration},ylabel={measured drift at $N=256$}]
\addplot[SsevenInk!60,thin] coordinates {(-0.09,-0.09) (0.09,0.09)};
\addplot[SsevenInk!45,densely dotted] coordinates {(-0.09,0) (0.09,0)};
\addplot[SsevenInk!45,densely dotted] coordinates {(0,-0.09) (0,0.09)};
\addplot[SsevenTeal!77,only marks,mark=*,mark size=.69pt] coordinates {(0.01116975549,0.004860190008) (0.01921971771,0.01058204816) (0.02205229346,0.01551665893) (0.03042489753,0.01830646344) (0.02971781919,0.02338272473) (0.03385743556,0.02766619974) (0.0444511495,0.03683903428) (0.007716737055,0.005613323929) (0.01043566375,0.01045713913) (0.01848339321,0.01319676698) (0.01780310974,0.0181838777) (0.009557722423,0.009089391233) (0.02178754392,0.02239429307) (0.03200279908,0.03141739417) (0.00263755481,0.004737528243) (0.01045165782,0.007418319338) (0.009790703442,0.01230070815) (0.01756120444,0.01490279903) (0.01366303404,0.01642511592) (0.02360314709,0.02527136692) (0.007732279107,0.002630370323) (0.007078105233,0.007422867942) (0.02037796274,0.01991384142) (0.01091108208,0.01147329793) (0.02075429365,0.02016696758) (0.02870545844,0.02274582027) (0.003082999316,0.008750664023) (0.01264037488,0.01735818041) (0.02800209422,0.0278968943) (0.003726977851,0.003933250136) (0.01330843519,0.01238441541) (0.03212021702,0.03224155781) (0.04266169466,0.04153942134) (0.009440682762,0.008319820313) (0.04800773665,0.03967385515) (0.03718003254,0.0288262173) (0.04785406091,0.04149636596) (0.03034903754,0.02830502829) (0.02673457079,0.02313939769) (0.03813168487,0.03037624388) (0.07819123537,0.07796702769) (0.0337274894,0.02711671237) (0.00955919432,0.00980883496) (0.0159359333,0.01029807255) (0.01942544293,0.01524080898) (0.008692702943,0.008363850034) (0.02614123934,0.03394541947) (0.01274723534,0.01141994309) (0.009422966927,0.01146318348) (0.006143399269,0.0004705781239) (0.009509027703,0.005227824549) (0.0008370019474,0.001397645771) (0.03663499623,0.04496623621) (0.003070263366,0.001549863816) (0.01579647477,0.01195546395) (0.01928427245,0.01692840921) (0.008556924802,0.01000915591) (0.02628571228,0.0321607973) (0.012609376,0.0130842763) (0.003284128454,0.004748092134) (0.007001366567,0.001870947005) (0.04359928448,0.04551355964) (0.01037814562,0.006655288378) (0.04739814548,0.05103054026) (0.006359830003,0.003654758699) (0.03568644918,0.04334838069) (0.003917841544,0.002956449106) (0.04012037441,0.04676777882) (0.03543839571,0.03420780526) (0.04307496825,0.04361745596) (0.01103716535,0.01384386675) (0.0208299168,0.01989436865) (0.01066853758,0.007443278629) (0.01002568068,0.009154610884) (0.04771770303,0.04865767046) (0.01630903918,0.02004840981) (0.006762536852,0.008367470759) (0.04785928565,0.04971586386) (0.01355667633,0.01332227607) (0.02382597182,0.02604240905) (0.02450078252,0.02422648513) (0.01089261233,0.01287275037) (0.01803517237,0.01317180191) (0.0557505178,0.05951465027) (0.02067916178,0.0221254877) (0.03120008504,0.03522619222) (0.03189079046,0.03335807384) (0.004019925964,0.004358350831) (0.02526963781,0.02197030323) (0.03272048927,0.03475352606) (0.02215701423,0.0216823878) (0.02148780643,0.02348199605) (0.06054046034,0.06475102006) (0.02802406944,0.03491491516) (0.009757218177,0.01210063407) (0.01039951545,0.01037014639) (0.02502153104,0.02685583658) (0.035689942,0.04015152001) (0.00541326798,0.01225049679) (0.03638993529,0.03825675971) (0.006044951054,0.01051905133) (0.0296777442,0.02669822895) (0.01677591109,0.01754277239) (0.03439724059,0.03724866933) (0.0226913824,0.0229059528) (0.02045702026,0.02345667049) (0.0132909528,0.01175002167) (0.008921471188,0.01049444906) (0.0371638831,0.04415695455) (0.05408840848,0.05906398646) (0.01657880911,0.01850080042) (0.04084754565,0.04189890872) (0.003454442257,0.00553752223) (0.03090399481,0.03006830068) (0.007587305522,0.006768720882) (0.01919162335,0.02502016499) (0.03523451873,0.03914865685) (0.05974765919,0.06302501303) (0.01294668161,0.01268573096) (0.04930692925,0.05054129407) (0.02465294869,0.02575251572) (0.00245224,0.006082600563) (0.01756102102,0.01932044571) (0.04481029439,0.0482622604) (0.008947425591,0.01067865091) (0.03236661349,0.03428893733) (0.06269911607,0.07037870894) (0.08065960329,0.08615373499) (0.03475668517,0.03622402462) (0.01114731876,0.01245663156) (0.01552574323,0.01907343827) (0.03137335139,0.03293507565) (0.02266885766,0.02271882455) (0.0521871316,0.05769220687) (0.06975185317,0.07307588005) (0.02733789712,0.03242877314) (0.04379602833,0.04687320871) (0.01496286018,0.01292663901) (0.02392667678,0.02459148503) (0.02191460735,0.02485106141) (0.02555644508,0.02805233517) (0.02027382053,0.01572571383) (0.005307636652,0.006649177484) (0.01492246442,0.01203511045) (0.0086626404,0.01475063791) (0.04770566783,0.05158679866) (0.05162648769,0.0550337128) (0.02363661467,0.027814309) (0.003386577123,0.00835737045) (0.01824474422,0.01749328888) (0.008512102132,0.01199822118) (0.03336436324,0.0406656656) (0.003364263094,0.002929799701) (0.022202846,0.02166114492) (0.04378838608,0.04199147704) (0.02766275133,0.03211721932) (0.03803648761,0.03798271241) (0.01282547823,0.009565437081) (0.02584808797,0.02482988214) (0.04767018943,0.04535582393) (0.0313712609,0.03539004964) (0.04185881316,0.04131070326) (0.01635667614,0.01260460819) (0.01998727669,0.01885377016) (0.00503636854,0.009674565758) (0.01464122415,0.0151221076) (0.008937713231,0.01166846072) (0.01466207776,0.008843474586) (0.00505584736,0.0035223654) (0.02960086703,0.03134783784) (0.009416417868,0.005246182988) (0.01415242365,0.02177913537) (0.02408240724,0.02746069134) (0.002189049533,0.006369888898) (0.009612985181,0.0155914135) (0.007458442782,0.005608487806) (0.006033191048,0.002473999986) (0.0008951742279,0.006780309703) (0.02604117902,0.03162730403) (0.01881881854,0.01669931025) (0.009683708599,0.006018764123) (0.00738832218,0.0151653535) (0.005963456879,0.01191570248) (0.02611608166,0.02151677356) (0.01889193706,0.007087809159) (0.007358797307,0.008994074884) (0.009713338307,0.01212118911) (0.00827574318,0.00890752754) (0.02365269181,0.02466316814) (0.0164876925,0.01007545177) (0.0173542394,0.02153992457) (0.01587602345,0.01821702395) (0.008686377553,0.008580119909) (0.01584074897,0.01514120566) (0.008869684263,0.001043397943) (0.001391239029,0.00310324508) (0.00838064632,0.01254062743) (0.0342274624,0.03789165094) (0.02681543376,0.02267075214) (0.00695032687,0.009321968457) (0.03266620572,0.03439406445) (0.02528951854,0.01933515724) (0.02505962292,0.02422562073) (0.01786072507,0.009659794854) (0.006732849276,0.01403929533) (0.002710120743,0.0002233885078) (0.006848353556,0.01043680052) (0.02358119677,0.02460359751) (0.01284038761,0.008065506942) (0.005383313936,0.007263514383) (0.03324021805,0.03322970372) (0.01096255064,0.008735669327) (0.01760362711,0.02014611724) (0.004093169808,0.0102042437) (0.02065562649,0.02435930438) (0.01568856462,0.008296205917) (0.002643952336,0.007033743233) (0.03022503861,0.03297882988) (0.01379119259,0.008966960553) (0.01473673208,0.01990539287) (0.01630374777,0.01362255816) (0.02003280205,0.01883271707) (0.001433710354,0.003083389348) (0.0257365503,0.0219419057) (0.01810632924,0.01952959555) (0.01047408795,0.009330932462) (0.037539059,0.03341126395) (0.01782883407,0.01687046228) (0.008885919815,0.007907793794) (0.03550391466,0.03414127048) (0.005600310723,0.004139506092) (0.01849549627,0.01556138626) (0.0476008492,0.04226719158) (0.03129619861,0.02882881868) (0.02730996102,0.02528287113) (0.01657922514,0.01625034848) (0.01196763725,0.01252862577) (0.04550953547,0.04301559549) (0.01468031633,0.01217597861) (0.0292982186,0.02954879219) (0.03637291019,0.0349893942) (0.01995333474,0.01856683995) (0.02707680222,0.0259922378) (0.02609741377,0.02706608143) (0.02969768069,0.03010723849) (0.004748651446,0.004835601925) (0.05078549993,0.05097182191) (0.02723964588,0.02188114654) (0.01529396239,0.01536527485) (0.008450085783,0.008204790924) (0.009371450946,0.007199105079) (0.006014260795,0.004390424157) (0.04174061576,0.040434696) (0.01276879059,0.01422170816) (0.008297481295,0.01212392087) (0.006621948834,0.006934861872) (0.005710321397,0.007939464972) (0.009063374248,0.01078687476) (0.02505956624,0.02374304044) (0.02880810224,0.03041684985) (0.006773562793,0.003092826306) (0.002377841036,0.003747582356) (0.03230012669,0.03129387138) (0.02164034987,0.02288061658) (0.003277495339,0.00275935523) (0.03130497075,0.03238534215) (0.02260623124,0.02182061852) (0.03496267881,0.03547571491) (0.01908547065,0.01885825346) (0.002228844264,0.007599702323) (0.05635804584,0.05664968134) (0.03246558177,0.02711409826) (0.02148034482,0.02700778706) (0.03998792594,0.04618672233) (0.02405317911,0.02431788186) (0.02236614224,0.02617112919) (0.003844613797,0.0005370961566) (0.02268869051,0.02214329695) (0.007128551112,0.00472700575) (0.01676191081,0.01681352487) (0.02982276991,0.02451493535) (0.01463128784,0.02009460596) (0.01627390964,0.01827842972) (0.0356373419,0.04556108755) (0.01595838707,0.02225457517) (0.03201603418,0.04076199022) (0.02186945523,0.02768452736) (0.009153564029,0.01990042632) (0.01991143927,0.02373136242) (0.001253774001,0.002002129551) (0.01646868677,0.01923797595) (0.006845018574,0.007043928146) (0.005283555035,0.0001800302028) (0.01824783647,0.02558105735) (0.0148250583,0.02105997416) (0.00525959092,0.008786500567) (0.01856588487,0.02156100147) (0.003233231574,0.004180689018) (0.01272325331,0.01624183512) (0.02560279383,0.02392803611) (0.01513927206,0.01710053239) (0.005562635564,0.005000743578) (0.00656454065,0.002183659145) (0.009368283053,0.01186394693) (0.0220932713,0.01943168908) (0.0122746412,0.007229156423) (0.009560518182,0.00883464251) (0.01478698856,0.01056960161) (0.0281464936,0.0310752706) (0.03009605201,0.03601909792) (0.03179395196,0.03346477137) (0.0140361369,0.01821007961) (0.01967312515,0.01568857943) (0.005034777383,0.001675228032) (0.03870584736,0.04092187067) (0.01981750123,0.02632042043) (0.01566966035,0.008196036302) (0.021460293,0.02384066921) (0.004311092669,0.009060028238) (0.02995130555,0.02506016811) (0.04444870503,0.04284772777) (0.01449779754,0.02448821272) (0.02101289364,0.009926780402) (0.01611059246,0.02202309812) (0.03554991174,0.02689680802) (0.0611497476,0.07080255019) (0.02176887469,0.03176625219) (0.06299097798,0.06802159903) (0.04362495749,0.05129829773) (0.007876715857,0.01451788612) (0.03664028019,0.03531979373) (0.01524972741,0.01668335509) (0.05186655231,0.05369476546) (0.03837129577,0.03277068033) (0.02024551939,0.01754924558) (0.01347523367,0.0163452038) (0.01686682312,0.01428252915) (0.05366862067,0.05101721648) (0.034746478,0.03497029669) (-0.01068248527,-0.004765269469) (-0.0178165231,-0.01014119809) (-0.02022287215,-0.01458528942) (-0.02704042515,-0.01702281223) (-0.02648109473,-0.02132553009) (-0.02971445636,-0.02482897304) (-0.03755769703,-0.03196501872) (-0.007479123123,-0.005486556849) (-0.01000538316,-0.01002491146) (-0.01717216965,-0.0125152074) (-0.01658366155,-0.01691291611) (-0.009198419456,-0.008763558002) (-0.01998698063,-0.02049542065) (-0.02825531083,-0.0277972056) (-0.002609119499,-0.004646588434) (-0.01001804149,-0.007197563073) (-0.009409258584,-0.01170463884) (-0.0163815134,-0.01404453976) (-0.01293078817,-0.01537830875) (-0.02149591802,-0.02287159398) (-0.007492182715,-0.002602031621) (-0.006876418946,-0.007201260599) (-0.01880487975,-0.01840786383) (-0.01043867256,-0.01095186828) (-0.01910628365,-0.018607108) (-0.02567191498,-0.02080022075) (-0.003044000137,-0.008443837165) (-0.01200843954,-0.01618930939) (-0.02510845482,-0.02502173003) (-0.003670143189,-0.003869971664) (-0.01260987123,-0.01177713235) (-0.02836586091,-0.02845766683) (-0.03626912967,-0.03545243277) (-0.009083454445,-0.008041058365) (-0.04006057637,-0.03407514101) (-0.03223938285,-0.02575845757) (-0.03995371807,-0.0354091554) (-0.02698055732,-0.02534184467) (-0.02408841918,-0.02112307799) (-0.03295138037,-0.02698793456) (-0.05903674059,-0.05887550506) (-0.02961445347,-0.02438585592) (-0.009192760592,-0.009423460267) (-0.01494400099,-0.009874160795) (-0.01797227608,-0.01433106354) (-0.008388590869,-0.008081958267) (-0.0235636837,-0.0297227969) (-0.01210418821,-0.01090106187) (-0.009066714739,-0.01094020308) (-0.005990373359,-0.0004696582809) (-0.00914760308,-0.005116606889) (-0.0008340948694,-0.001389559831) (-0.03177031007,-0.0378512664) (-0.003031535672,-0.001539932619) (-0.01482131535,-0.01138775732) (-0.01785139962,-0.01581315365) (-0.008262083112,-0.009608022595) (-0.02368104003,-0.02834499502) (-0.01197983095,-0.0124074624) (-0.003239978738,-0.004656179162) (-0.006803270207,-0.001856486946) (-0.0368840869,-0.03823873727) (-0.009949051596,-0.006476033806) (-0.03957044285,-0.0420640834) (-0.006196204508,-0.003600069948) (-0.0310540231,-0.0366972718) (-0.003854988797,-0.002920511114) (-0.03436099385,-0.03912113497) (-0.03089761429,-0.0299575305) (-0.03653983562,-0.03692732181) (-0.0105611187,-0.01310352677) (-0.01917853294,-0.01838234951) (-0.01021921886,-0.007221873778) (-0.009627953247,-0.008821778052) (-0.03982286901,-0.04047273981) (-0.01528017731,-0.01851373109) (-0.006576673104,-0.008084742349) (-0.03995685383,-0.04124843412) (-0.01283179174,-0.01262165582) (-0.02167808426,-0.02349917604) (-0.0222355938,-0.02200964698) (-0.0104181862,-0.01221531079) (-0.01677550002,-0.01248649438) (-0.04529916922,-0.04775736685) (-0.01903720926,-0.0202560183) (-0.02761357747,-0.03072269363) (-0.02815369786,-0.02929065235) (-0.003953438036,-0.004280288275) (-0.02286198219,-0.02012583056) (-0.02883592363,-0.03040668548) (-0.02031065473,-0.01991425079) (-0.01974730874,-0.02142080203) (-0.04840421847,-0.05106295667) (-0.02512894689,-0.03052997118) (-0.009377760737,-0.01152281837) (-0.009969627103,-0.00994266678) (-0.02265605657,-0.02414928489) (-0.03107120504,-0.03440061882) (-0.005294541164,-0.01165860972) (-0.03160095708,-0.03299864965) (-0.005897302497,-0.01007945231) (-0.02640972678,-0.02402171037) (-0.01568458815,-0.01635352877) (-0.03009125224,-0.03225171547) (-0.02076367569,-0.02094568117) (-0.01885592397,-0.02137562038) (-0.012602839,-0.01120922133) (-0.008603721969,-0.01005767455) (-0.03218598947,-0.03730059248) (-0.04413844767,-0.04739750941) (-0.0155059177,-0.01717463991) (-0.0349678159,-0.03573994573) (-0.003405434159,-0.005412641271) (-0.02740570982,-0.02674689035) (-0.007355323901,-0.006583501673) (-0.01776806948,-0.02265317593) (-0.03071193841,-0.03364374188) (-0.04791400726,-0.05000222494) (-0.01228265709,-0.01204734745) (-0.04093874959,-0.04178434201) (-0.02235580342,-0.02325586236) (-0.002427340753,-0.005931605283) (-0.01635824688,-0.01787423625) (-0.0378257425,-0.04025772298) (-0.00863338727,-0.01023469921) (-0.02856980946,-0.0300596101) (-0.04978867931,-0.05450795503) (-0.06044934436,-0.0634858719) (-0.03038987006,-0.03150412251) (-0.01065332993,-0.01184280438) (-0.0145802414,-0.01766523833) (-0.02773503479,-0.02894748859) (-0.02073205618,-0.02077366744) (-0.04290155349,-0.04654648273) (-0.05407813241,-0.05605129201) (-0.02454076822,-0.0285646485) (-0.0370265218,-0.03920116976) (-0.01408055243,-0.01226252044) (-0.02176156912,-0.02230930862) (-0.02010692683,-0.02255319683) (-0.02313470128,-0.02516239075) (-0.01869845947,-0.01476155132) (-0.00519346657,-0.006470837928) (-0.01405196725,-0.01146257101) (-0.008363873585,-0.01390622468) (-0.03984992636,-0.04252526061) (-0.04255841764,-0.04484942085) (-0.02152124107,-0.02493165891) (-0.003339376126,-0.00807577633) (-0.01695678019,-0.01630509077) (-0.008220286497,-0.01142654759) (-0.0293074431,-0.03480137916) (-0.003319009972,-0.002895493614) (-0.02034913111,-0.01989634342) (-0.03708384784,-0.03579608225) (-0.0248383375,-0.02837196887) (-0.03287998982,-0.03284606903) (-0.01218663756,-0.009206763608) (-0.02337318454,-0.0225412708) (-0.03983898221,-0.03821945581) (-0.02779252678,-0.03090108207) (-0.03570483833,-0.03531193169) (-0.01533333087,-0.0119900898) (-0.01845435571,-0.0174855624) (-0.004933449553,-0.009301871077) (-0.01380225263,-0.01422975548) (-0.008619991162,-0.01113422112) (-0.01381904127,-0.008529686734) (-0.004951497116,-0.003471445667) (-0.02636517047,-0.0277500178) (-0.009061726475,-0.005134215996) (-0.01337078793,-0.01998354091) (-0.02189846219,-0.024662304) (-0.002169319374,-0.006205825887) (-0.009243255922,-0.01464214146) (-0.007234788925,-0.005481314516) (-0.005885948547,-0.0024489133) (-0.0008918581356,-0.006594714771) (-0.02349002084,-0.0279440948) (-0.01745039268,-0.01561483168) (-0.009308630466,-0.005871535312) (-0.007168795817,-0.0142680334) (-0.00581956035,-0.01135417587) (-0.02355097813,-0.01974342972) (-0.0175132633,-0.006884483436) (-0.007140068111,-0.008669408148) (-0.009337216182,-0.01154145886) (-0.00800104254,-0.008590165395) (-0.02152822187,-0.02236202141) (-0.01542733092,-0.009669711791) (-0.01618733195,-0.0197714991) (-0.01489349666,-0.01693497027) (-0.008383311737,-0.008284136721) (-0.01485767813,-0.01424034785) (-0.00855304772,-0.001038876673) (-0.001383275792,-0.003063941107) (-0.008099245974,-0.01192104655) (-0.02995739605,-0.0327293904) (-0.02412403099,-0.02071980406) (-0.006755595048,-0.008974929888) (-0.02875352511,-0.03008410107) (-0.02288126656,-0.01789683662) (-0.02268805609,-0.02200157869) (-0.01662331072,-0.009286192572) (-0.006548487175,-0.0132613168) (-0.002679988905,-0.0002231814397) (-0.006659361548,-0.01000429123) (-0.02149202021,-0.02233725367) (-0.01218894082,-0.00780364061) (-0.005265793887,-0.007051174873) (-0.02924715706,-0.02923606394) (-0.01048431038,-0.008429268322) (-0.01641036513,-0.01859864016) (-0.004024947746,-0.009790435895) (-0.01903620371,-0.02213585216) (-0.01472741925,-0.008019414825) (-0.002615306576,-0.006834452173) (-0.02689014957,-0.02904196339) (-0.01304316306,-0.008644434151) (-0.01389181923,-0.01839338209) (-0.01527927505,-0.01290046283) (-0.01849317378,-0.01746744587) (-0.001425255081,-0.003044583344) (-0.02328192156,-0.02013314678) (-0.01683963318,-0.01806515265) (-0.01004063697,-0.008985830917) (-0.03249317156,-0.02935711317) (-0.01661029668,-0.01577562713) (-0.0085760993,-0.007661323797) (-0.03095892778,-0.02991859384) (-0.0054747509,-0.004070539784) (-0.01717488894,-0.01461662862) (-0.03979039009,-0.03599675503) (-0.02770320937,-0.02575560464) (-0.02456060271,-0.02290837863) (-0.01551052907,-0.01522271492) (-0.01140481365,-0.01191360469) (-0.03832148766,-0.03653711569) (-0.01385122651,-0.01160013622) (-0.02612724824,-0.02632827536) (-0.03162726848,-0.03057441662) (-0.01844291476,-0.01725156775) (-0.02436267107,-0.02347990018) (-0.02356761424,-0.0243518971) (-0.02646175778,-0.02678364167) (-0.004658911864,-0.004742461198) (-0.04196618153,-0.04208861104) (-0.02449429871,-0.02007526732) (-0.01438100658,-0.01444408928) (-0.008163294648,-0.007934136247) (-0.009020078853,-0.006989843488) (-0.005867469579,-0.004311656106) (-0.03561874687,-0.03466138965) (-0.01212287776,-0.01342491396) (-0.00802077666,-0.01154261225) (-0.006445154208,-0.006741207892) (-0.005578400384,-0.007686599163) (-0.008735214333,-0.01032506871) (-0.02272706716,-0.02163803585) (-0.02572476201,-0.0269994479) (-0.006588685622,-0.003053744417) (-0.002354593949,-0.003690139793) (-0.02851790487,-0.02772895982) (-0.01985054895,-0.0208888353) (-0.003233501737,-0.002728079709) (-0.02774040073,-0.02858135162) (-0.020660598,-0.02000145941) (-0.03057029743,-0.03095795161) (-0.01767900797,-0.01748330043) (-0.002208406001,-0.007367354116) (-0.0457143468,-0.04590025619) (-0.02864661945,-0.02440001228) (-0.01971578631,-0.02427745333) (-0.03426371141,-0.0387132862) (-0.02185892741,-0.022076599) (-0.02045696648,-0.02359296167) (-0.003784068578,-0.0005358984778) (-0.02072640974,-0.02026983374) (-0.006923045357,-0.004635751395) (-0.01566683277,-0.01571151662) (-0.02652041468,-0.02223884659) (-0.01378641245,-0.01853418347) (-0.01523552928,-0.0169780617) (-0.03101680708,-0.03827231479) (-0.01495862242,-0.0203567599) (-0.02823563857,-0.03482508864) (-0.02003526915,-0.02480853979) (-0.008815462068,-0.01836884856) (-0.01838293528,-0.02159196883) (-0.001247230332,-0.001985491848) (-0.01540852765,-0.01780681026) (-0.006654506613,-0.006842296647) (-0.005169211101,-0.0001798946309) (-0.01695597662,-0.02311216669) (-0.01396052073,-0.01935665596) (-0.005146395693,-0.008474935044) (-0.01723020998,-0.01978067218) (-0.003190248582,-0.004109142104) (-0.01208181933,-0.01521110879) (-0.02312885109,-0.02175462538) (-0.01423878678,-0.0159604937) (-0.005436174019,-0.0048982848) (-0.006388968911,-0.002163882281) (-0.009015673162,-0.01130406399) (-0.02022558924,-0.01797262789) (-0.01167502892,-0.007016938067) (-0.009194347028,-0.008520992568) (-0.01392982482,-0.01012391057) (-0.02518181741,-0.02750025636) (-0.0267570121,-0.03134491251) (-0.02809220143,-0.02938998372) (-0.01326142078,-0.01692811888) (-0.01817797349,-0.01472311151) (-0.004931646222,-0.001663638933) (-0.03331845623,-0.03494617452) (-0.01831587668,-0.0237393617) (-0.01470871504,-0.007925423496) (-0.01971119248,-0.02170176473) (-0.004235242376,-0.008731630345) (-0.02662206651,-0.02268678238) (-0.0374925135,-0.03634243079) (-0.01367857313,-0.02223962671) (-0.01932175412,-0.009532681259) (-0.01510578273,-0.02018611867) (-0.03095859718,-0.02418230693) (-0.04874312626,-0.05469832519) (-0.01995108954,-0.02804025368) (-0.04990958415,-0.05301722645) (-0.03690403301,-0.04225397434) (-0.007625075145,-0.01368554526) (-0.0318030016,-0.03081455377) (-0.01434578681,-0.01561056032) (-0.04266303262,-0.04390668062) (-0.03310099341,-0.02885375394) (-0.01867080555,-0.01635571719) (-0.01275610302,-0.01529999759) (-0.0157684578,-0.01348828553) (-0.0438778607,-0.04209537542) (-0.03034701614,-0.03052172846)};
\addplot[SsevenCopper,only marks,mark=triangle*,mark size=1.28pt] coordinates {(0.001553560999,-0.004079897928) (0.0006359224352,-0.004650431013) (0.0001312091839,-0.001580843383) (0.003035074481,-0.001072379487) (0.004251203231,-0.0001428540012) (0.0006180792726,-0.001650350506) (0.00026581289,-0.002911121917) (6.807900418e-05,-0.008999669334) (0.00225774352,-0.002869759235) (0.0009635056283,-0.002474522832) (0.001289111277,-0.0003993798259) (0.001798722151,-0.0006471657297) (0.0008909449538,-0.0009732035559) (0.0001476401978,-0.003735641742) (0.001039129307,-0.004693557845) (0.001551945031,-0.001681954745) (0.0002966217268,-0.003653323288) (0.006869153018,-0.001503197549) (0.005885015126,-0.0006164334459) (0.0007111417318,-0.007118426103) (0.001525981417,-0.002252958668) (-0.001543814538,0.004148979414) (-0.0006342477678,0.00474191768) (-0.0001311373343,0.001591349439) (-0.002997272459,0.001077185717) (-0.004177452812,0.000142938878) (-0.0006165035413,0.001661681625) (-0.0002655209887,0.002946578537) (-6.805976315e-05,0.009349103405) (-0.002236761901,0.002904425447) (-0.0009596651064,0.002500257221) (-0.001282242156,0.0004000439739) (-0.001785329161,0.0006489158622) (-0.0008876638506,0.00097715107) (-0.0001475497958,0.00379440911) (-0.00103466856,0.004786728103) (-0.001541931531,0.001693882273) (-0.0002962540497,0.003710058842) (-0.006677152053,0.001512717451) (-0.005743869624,0.0006180228943) (-0.0007090495198,0.007335093753) (-0.001516475265,0.002273945242)};
\end{axis}\end{tikzpicture}
\end{minipage}
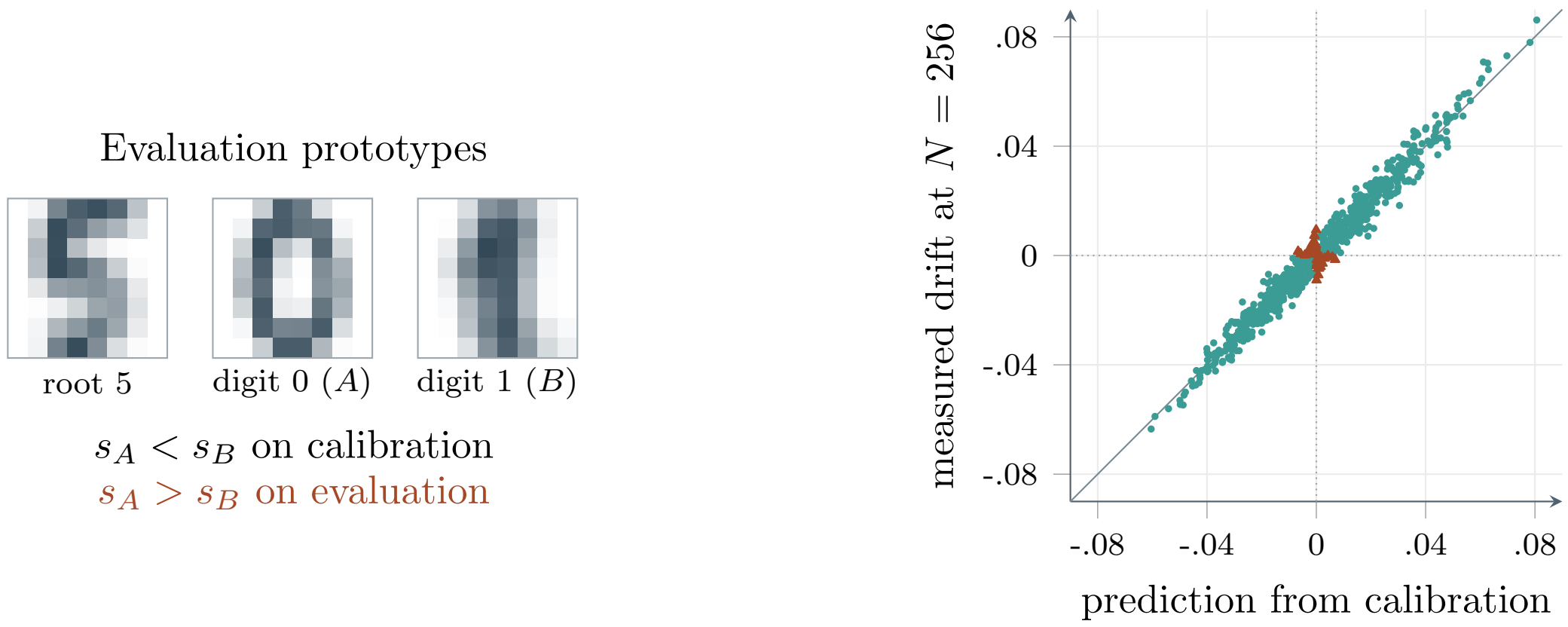
\caption{Left, the evaluation prototypes for a triple whose edge order reverses.
For root 5 with neighbors 0 and 1, the half-angle sines were
$(0.29816,0.29835)$ on calibration and $(0.30999,0.28474)$ on evaluation.
Right, each mark is one triple and gain assignment. The diagonal denotes exact
prediction. Triangles mark the 42 cases in which the order reversed.}
\label{fig:seven-digits}
\end{SsevenFigure}

\begin{SsevenTable}
\begin{tabular}{@{}rrrrr@{}}
\toprule
&\multicolumn{2}{c}{Evaluation-angle prediction}&\multicolumn{2}{c}{Calibration-angle prediction}\\
\cmidrule(lr){2-3}\cmidrule(l){4-5}
Depth $N$& mean abs. error & matching signs & mean abs. error & matching signs\\
\midrule
32  & .008220 & 642/720 & .008322 & 640/720\\
64  & .000107 & 720/720 & .003023 & 678/720\\
128 & $1.90\times10^{-8}$ & 720/720 & .003019 & 678/720\\
256 & $9.96\times10^{-16}$ & 720/720 & .003019 & 678/720\\
\bottomrule
\end{tabular}
\caption{Absolute errors and sign agreement against the measured two-layer drift
$\widehat\Gamma_N$, over all 720 cases. Both predictions use a fixed-point
solve independent of the forward pass.}\label{tab:seven-digits}
\end{SsevenTable}

By depth 64, the evaluation angles gave the correct sign in every case
(Table~\ref{tab:seven-digits}). The calibration angles gave the correct sign
in 678 cases. All 42 discrepancies trace to the 21 triples where the angle
ordering changed, and each of these triples had a calibration angle gap below
$2.04^\circ$. Figure~\ref{fig:seven-digits} illustrates one such reversal.
With the larger gain on edge $A$, the calibration prediction is
$+0.000068$, while the measured drift is $-0.009000$. The 720 cases share the same ten prototypes in each half, so the reported
sign fraction describes this particular split. Increasing depth eliminates
the transient error on the evaluation geometry, while the angle differences
between samples persist.
\smallskip
\noindent\textit{Reproducibility.} The accompanying \texttt{section7\_numerics.py}
recreates the tables and exports the distances, individual trajectory rates,
and prototype predictions. The plotting script regenerates all four TikZ figures
from these outputs and the distributed digit images.
\endgroup
\SsevenFinish

\section{Conclusions}\label{sec:conclusions}

The curvature needed to maintain a prescribed separation depends on how
quickly the feature directions align as well as on how far the features
move from the basepoint. For a pair with mean tangent radius $\rho_n$
and half-angle sine $s_n>0$, these effects enter through the corrected
radius $R_n=\rho_n/(1+\log(1/s_n))$. If $R_n$ has a finite exponential rate and the normalized tangent separations have a Ces\'aro mean, Theorem~\ref{thm:rate} gives the curvature exponent exactly. When the rate of $R_n$ lies in the interval in \eqref{eq:rate}, the curvature radius $1/\sqrt{\kappa_n}$ tracks $R_n$ on the exponential scale. The endpoints can still have different depth dependence. For a constant dilation, $\sqrt{\kappa_n}\rho_n$ is of order $n^{-1/2}$ at the lower endpoint and of order $n$ at the upper endpoint.

At the critical power in Section~\ref{sec:power}, the observed pair merges even as other pairs retain positive geodesic separation. The limiting distances on this family form an ultrametric after features at zero distance are identified. When the observation also controls a feature weight, the lengths of successive runs determine how quickly
curvature changes. Under the hypotheses of Theorem~\ref{thm:six-switch-count}, alternating two edges with unequal gains gives exponential growth or decay of curvature magnitude, while doubling the run lengths gives a power law. On the digit split, 21 of 360 triples reversed their angular ordering between calibration and evaluation. Those triples accounted for all 42 errors among the 720 predictions of the drift sign.

Several direction as a future work arise:

\paragraph{Which pairs determine a shared curvature?}
The pooled example in Section~\ref{sec:coupled} uses two fixed angles
and a common radius. A natural extension is to update from
$Y_n^{\rm pool}=\sum_{e\in E}w_eY_{e,n}$, where each $Y_{e,n}$
is a normalized pair distance, $w_e\ge0$, and $\sum_e w_e=1$.
Consider two populations of unit-radius features whose half-angle sines
satisfy $-\log s_{j,n}\sim a_j\alpha_j^n$, with $a_j>0$ and
$1<\alpha_1<\alpha_2$. For which weights and targets does each
population retain a positive limiting distance? Such a criterion would
make it possible to choose observed pairs according to the distances
one wants the layer to preserve.

\paragraph{Fluctuations when switches are rare.}
For the symmetric two edge selector with switch probability $p$,
Section~\ref{sub:seven-switch} gives the leading term of the stationary
log-curvature drift $G(p)$ as $p\downarrow0$. For fixed $p$,
central limit theorems for additive observables of iterated random
functions provide a starting point for analyzing finite-depth errors
\cite{wu-woodroofe}. A more delicate regime lets $p=p_N$ decrease
with depth. How large are the fluctuations of
$\log(\kappa_N/\kappa_0)-NG(p_N)$ when $Np_N\to\infty$, and what
distribution remains when $Np_N\to\lambda\in(0,\infty)$? In the
latter regime the number of switches stays of order one in probability,
so relaxation from the initial state can contribute on the same scale
as the switches themselves.

\paragraph{Testing the law in a trained network.}
A WordNet link-prediction experiment could compare fixed curvature,
trainable layerwise curvature, and distance feedback at matched encoder
width, with a common tangent length unit and fixed decoder temperature.
A set of edges would be held out from both training and feedback. Using
the curvature scale estimated from the observed edges and the radii and
angles of held-out pairs in shallow layers, one could predict which of
those pairs merge deeper in the network. Link ranking would measure
whether preserving their separations helps the task. Repeating the
measurement across edge samples and arithmetic precisions would help
distinguish uncertainty in small angles from the coordinate errors
documented for hyperbolic representations \cite{mishne-stability}.

\bibliographystyle{plain}
\bibliography{references}

\end{document}